\documentclass[12pt]{article}
\usepackage{graphicx}

\usepackage{xcolor}
\usepackage{xr}
\usepackage{newtxtext,newtxmath}
\usepackage{graphicx}
\usepackage{caption}
\DeclareCaptionFont{singlespaced}{\linespread{1.0}\selectfont}
\usepackage[letterpaper,margin=1in]{geometry}
\usepackage{amsmath,bm}
\usepackage{siunitx}
\usepackage{amssymb}

\usepackage{amsthm}
\theoremstyle{plain}
\newtheorem{proposition}{Proposition}
\theoremstyle{definition}
\newtheorem{assumption}{Assumption}

\usepackage{array}
\usepackage{booktabs}
\usepackage{algorithm}
\usepackage{algpseudocode}
\usepackage{longtable}
\usepackage{tikz}
\newcommand{\capYes}{\tikz[baseline=-0.55ex]{\fill (0,0) circle (0.46ex);}}
\newcommand{\capPart}{\tikz[baseline=-0.55ex]{\draw[line width=0.35pt] (0,0) circle (0.46ex);
  \fill (0,-0.46ex) arc (-90:90:0.46ex) -- cycle;}}
\newcommand{\capNo}{\tikz[baseline=-0.55ex]{\draw[line width=0.35pt] (0,0) circle (0.46ex);}}

\usetikzlibrary{arrows.meta,positioning,calc}

\IfFileExists{../intro_inks.png}
	{}
	{}

\graphicspath{{./}{newplots/}{../}}

\renewenvironment{abstract}
	{\quotation}
	{\endquotation}

\date{}

\makeatletter
\renewcommand{\fnum@figure}{\textbf{Figure \thefigure}}
\renewcommand{\fnum@table}{\textbf{Table \thetable}}
\makeatother

\IfFileExists{scicite.sty}
	{\usepackage{scicite}}
	{\makeatletter\def\@currname{scicite}\def\@currext{sty}\input{newplots/science_template/scicite.sty}\makeatother}
\usepackage{url}

\def\scititle{The Teachable Robot: Tactile process memory and structure transfer expertise via a sense of success}
\title{\bfseries \boldmath
\scititle\\[0.35em]
\large }
\author
{K\"ubra Karacan$^{1,2,3}$, Lingyun Chen$^{1,2,3}$, and Sami Haddadin$^{3,\ast}$ \\
\\
\normalsize{$^{1}$MIRMI, Technical University of Munich (TUM),}\\
\normalsize{Hessstrasse 134, Munich, 80797, Germany}\\
\normalsize{$^{2}$Chair of Robotics and Systems Intelligence,
TUM}\\
\normalsize{Hessstrasse 134, Munich, 80797, Germany}
\\
\normalsize{$^{3}$Mohamed Bin Zayed University of Artificial Intelligence}\\
\normalsize{Masdar City, Abu Dhabi, United Arab Emirates}\\
\normalsize{$^\ast$ E-mail: sami.haddadin@mbzuai.ac.ae } 
}

\begin{document}

\maketitle
\begin{abstract}
\bfseries \boldmath
Industrial societies risk losing the physical expertise of their skilled workers as they retire. Robots could keep this expertise alive and teach skills to humans like books are sources of knowledge, but how an expert can store a physical process in a machine remains an open problem. Most robot learning systems tie contact-rich behavior to one policy or task instance, so a new instance calls for more data or fine-tuning. They also leave out the expert's craft accumulated over decades: the felt sense that contact is made, a feature found, or a part seated. No current system lets an expert deploy this sense into a robot. We propose that reusable physical expertise needs an explicit representation of the process, namely its interaction regimes, the transitions between them, and the tactile history that times each transition. The \emph{Teachable Robot} realizes this idea. Its basic operations let it move, make contact, search, and act. The expert guides it through a process on one teaching specimen, in a small set of recorded demonstrations per basic operation, and marks what success feels like. The robot keeps this felt success as the tactile event that ends each basic operation. A planner sets the process structure. A deterministic execution layer runs the basic operations and passes from one to the next when the tactile process memory recognizes completion. A new instance of a known process therefore needs no retraining. We define success as unit acceptance in production: the complete process, within tolerance, ended by the robot itself without intervention, retry, or reset. Under this definition, one model per process, a fixed process graph with one completion detector per event, succeeded in 92\% of 125 trials on 16 specimens of six contact-rich processes. Teaching took \SI{7.4}{\minute} of robot recordings per basic operation on average. Three fine-tuned frontier vision-language-action models, scored against the same criterion, seated no plug in 60 trials. Engineered interaction capabilities thus become reusable across the tested specimens when their progression is governed by taught physical completion evidence. Teaching a robot what success feels like closes the loop between the expert and the deployed robot.
\end{abstract}

\section*{Introduction}
Industrial societies are at risk of losing physical expertise as experienced workers retire and the skilled workforce shrinks \cite{manyika2017future,oecd2019skills}. Their embodied knowledge, built up in manufacturing, maintenance, construction, healthcare, and other hands-on work, may disappear with them. Passing this knowledge on resembles teaching an apprentice: the expert shows the task, lets the apprentice try, and then corrects by feel until the apprentice understands what a successful outcome feels like. Instructions and geometric task descriptions cannot fully capture this knowledge \cite{polanyi1966tacit}, as it lies in how a worker makes contact, reads resistance, controls force and compliance, and changes what they do as the interaction unfolds. A robot that an expert could teach in the same way, by guiding it through the task and marking what success feels like, would let this expertise be deployed directly into the machine (Fig.~\ref{fig:hero}). To build such a teachable robot, we need to know what the reusable physical units of expertise are, how these units are assembled, and what stays the same when a worker applies the same expertise to a different object or along a different path.

{
\begin{figure}[t]
\centering
\includegraphics[width=\textwidth]{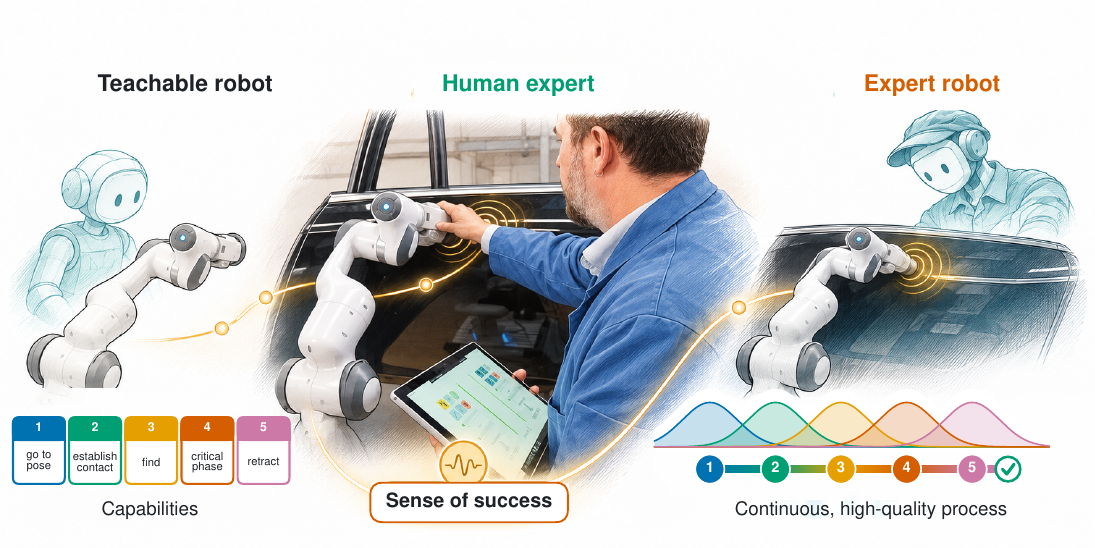}
\caption{\textbf{The Teachable Robot.} How can a robot acquire the expertise of a human craftsman? Through kinesthetic teaching, the human expert physically guides the robot through a task, allowing it to experience the intricate interplay of motion, force and contact. Tactile process memory and structure enable the robot to develop a sense of success, transforming an inexperienced learner into a skilled practitioner.}
\label{fig:hero}
\end{figure}}

Contemporary robots are the natural place to store this expertise, and recent advances in Physical AI make it realistic \cite{nmi2026physicalai,thakur2025physicalai,gaba2026generativephysicalai}. Imitation learning, reinforcement learning, diffusion policies, and vision--language--action (VLA) models have greatly widened the range of behaviors a robot can learn from demonstration \cite{brohan2023rt2,kim2024openvla,chi2023diffusionpolicy,zhao2023act,fu2024mobilealoha,octo2024,black2024pi0,ude2025challenges, intelligence2025pi05,barreiros2026lbm,firoozi2025foundation,xiao2025robotlearning}, and large multi-robot datasets support this progress \cite{walke2023bridgedata,oxe2023,khazatsky2024droid,agibot2025}. These systems do carry some process structure: language prompts and large-scale pretraining supply semantic and behavioral structure, and fine-tuning adapts it to a particular robot, task, and object. However, it remains open how much of the underlying \emph{physical} expertise carries over when the object changes. Fine-tuning can improve performance on the demonstrated connector, geometry, tolerance, or workspace, but success on one instance does not show that the learned interaction is still valid for another object of the same process. If every such change needs new demonstrations, the cost of preserving expertise grows limitless with the number of object variants.

The skill policies themselves are not the missing piece. A process-centric taxonomy can synthesize a tactile skill from a formal process specification and learn its parameters \cite{johannsmeier25taxonomy}. In that taxonomy, one policy serves one skill class, and its parameters are relearned for each object instance. A cylinder, a key, and an Ethernet plug therefore each get their own tuned insertion skill. A robotics expert can also program such a skill directly, with the same tuning per instance. Production cannot afford this relearning, since the object variants are many and keep changing. The missing piece is the manufacturing expert's craft: the knowledge of when one basic operation has physically ended, the next may begin, what makes it successful and high quality. This knowledge holds across the objects of a process. The sense of a successful outcome enters current systems only indirectly, through demonstrations that a model fits or thresholds that an engineer tunes. No current system allows the expert to deploy that sense of success into the robot as the successful flow from one basic operation to the next.

Deciding what should happen and executing it reliably are different problems. This distinction matters for real life applications such as industry and healthcare. A decision may be probabilistic. Execution on a workpiece or a patient cannot be. The physical action therefore belongs to a deterministic runtime of motion, force, and safety limits, and the intelligence above it selects which capability runs and when. The Teachable Robot follows this division. Its basic operations execute deterministically through one force--impedance law for contact--soft motion. The expert's craft, taught as the sense of success, decides when authority passes from one basic operation to the next.

\begin{figure*}[p]
\centering
\includegraphics[width=\textwidth,height=\textheight,keepaspectratio]
{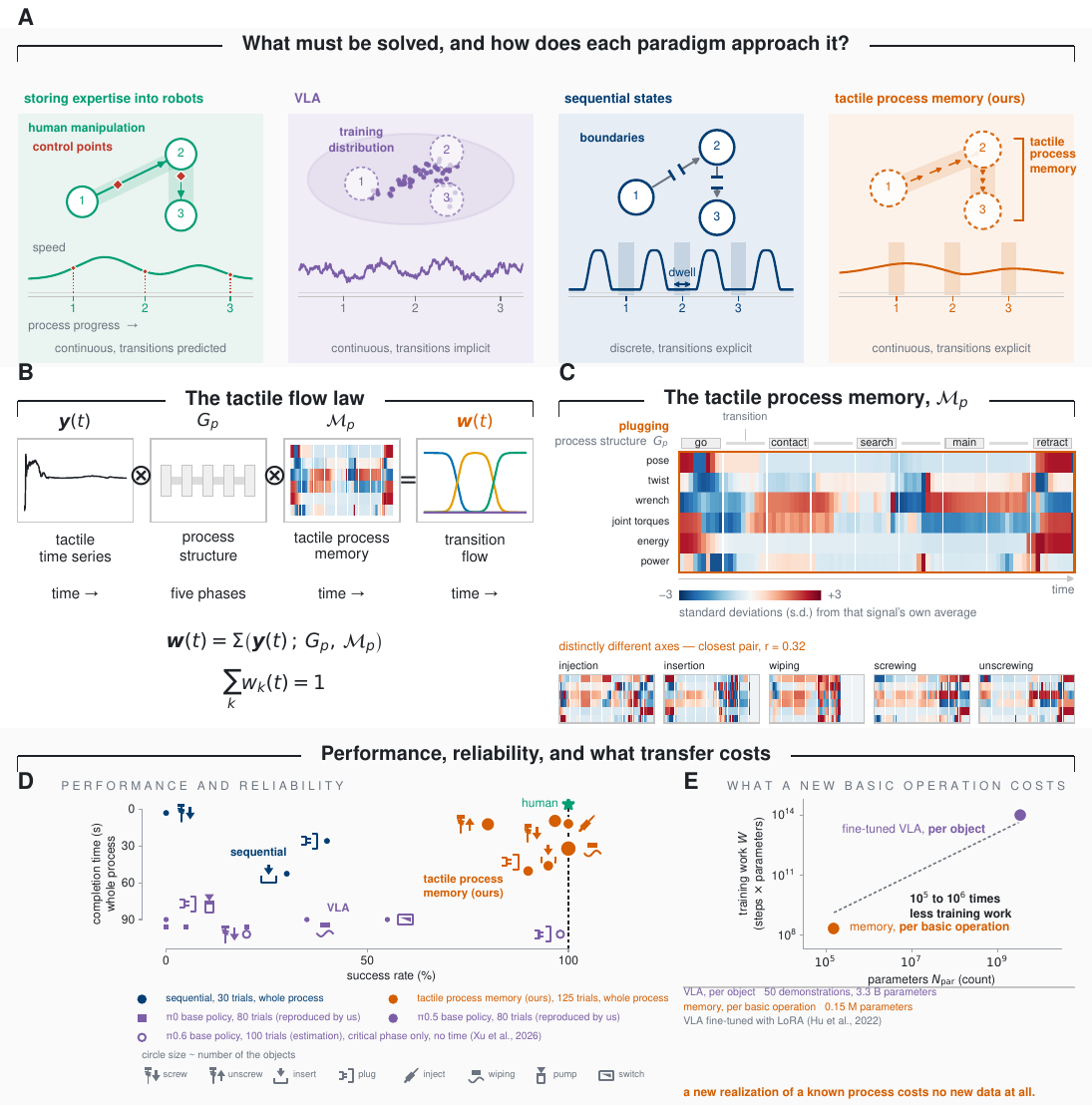}
\caption{\textbf{Physical expertise as tactile process memory.} Storing human expertise in robots (inspired by \cite{Johansson2009}), end-to-end VLA policies, sequential state machines, and the Teachable Robot differ in how they pass from one basic operation to the next (A). In the Teachable Robot, the tactile interaction $\bm{y}(t)$, the process structure $G_p$, and the process memory $\mathcal{M}_p$ set the transition-flow weights $\bm{w}(t)$ (B). There is one weight per Basic Operations, BO, with $\sum_k w_{k,t}=1$. The process memory of plugging is plotted over normalized progress, each channel in standard deviations from its mean (C). It differs from the memories of the five other processes; the closest pair correlates at $r=0.32$. Success rate and completion time are compared for a human, sequential switching, tactile process memory execution (this work), frontier models $\pi_0$ and $\pi_{0.5}$ (reproduced by us), and $\pi_{0.6}$ (from \cite{xu2026pi06}) (D). Marker shape indicates the process and circle size the number of objects. Training work, gradient steps $\times$ parameters, against the parameter count of a VLA fine-tuned per object with LoRA \cite{hu2022lora} and of the tactile memory of one basic operation (E).}
\label{fig:intro_framework}
\end{figure*}

The problem we address lies between two familiar cases: fixed automation, which repeats one process on identical parts, and generalist robotics, which aims at many different tasks. In between, one process must be carried out on parts that vary in geometry and pose, a case known as variational automation \cite{chen2026gap}. Today, skilled workers do this work by hand, as fixed automation cannot handle the variation and generalist robots cannot yet do it reliably. We ask which unit of physical expertise transfers and how an expert hands it over: what a person must teach once and where the robot can reuse it (Fig.~\ref{fig:intro_framework}). A robot that reuses taught expertise across the instances of a process is also a step toward the generalist case.

Much of contact-rich expertise lies in the transition between two basic operations. This transition is what a person must teach once. Human manipulation is a sequence of action phases separated by contact events, and these events are the subgoals of the task (Fig. \ref{fig:intro_framework}A). Tactile signals mark the moment a subgoal is reached, such as the instant the fingers touch the object or the object lifts off. As this sensory feedback takes about \SI{100}{\milli\second} to reach the brain, the brain does not wait for it: it predicts when the current phase will end, launches the next phase in time, and uses the tactile event only to confirm or correct that prediction. The transition between phases is therefore continuous and predicted \cite{Johansson2009}. We take this as the model of what a manufacturing expert hands over when teaching a robot a process. The expert hands over the sequence of basic operations and the felt event that ends each one, not a trajectory, a model, or a dataset. An end-to-end VLA policy produces a continuous stream of actions in which the transition is hidden in the training distribution, so the policy works on a new object only if that object lies within the distribution. A sequential state machine makes the transition explicit but abrupt, as it switches when the robot crosses a position, force, or time threshold set for a particular object. The Teachable Robot keeps the transition both explicit and continuous: the measured interaction, read against a process memory, shows when the current basic operation is complete, and authority then passes to the next.

A trajectory cannot be the unit of transfer. A trajectory that plugs one connector can fail when alignment, friction, geometry, or tolerances change, even though the task is still plugging. The reverse also holds, since the robot can be in almost the same pose while making contact, searching for the target, or starting to engage it. The physical identity of a manipulation therefore cannot be read from a trajectory or a single configuration. Transfer needs a quantity that stays stable from one object to the next.

Larger behavioral datasets do not supply the physical variables needed to understand contact either. Passive observation gives images, language, and action sequences, but it often leaves out the contact events, the evolution of force, the changes of object state, the task phases, and the success signals that robot learning needs for grounding \cite{karcini2026beyond}. Multimodal datasets have started to add force and tactile streams for contact-rich tasks \cite{ren2025kitchen,sliwowski2025reassemble,jiang2025kaiwu}, multimodal latent-state models combine vision, force, and robot state into one representation \cite{Bartyzel2024DeepMDP}, tactile sensing fused with vision has improved dexterous manipulation \cite{mao2024tactilevision}, and tactile-language-action models bring touch into the policy itself \cite{hao2025tla}. For contact-rich imitation learning, the quality of the demonstrations and the choice of sensors remain decisive \cite{tsuji2026contactrich}. A more basic question comes first. Which measured quantities carry the identity and the progress of a process? More video demonstrations do not answer this question. A camera records motion, not the contact forces, moments, and mechanical work of the interaction.

The units must also combine into a complete process. Flexible competence can come from a reusable set of primitives and rules for combining them, rather than from a collection of complete solutions \cite{eberle2025algorithmic,lippl2026primitives}. A primitive is genuine only if it is reused in more than one task family; otherwise it is a memorized fragment \cite{momennejad2026compositional,momennejad2026grammar}. In robotics, task and motion planning and computation-graph software architectures compose modular skills. Multi-agent coding systems now generate such graphs from a library of perception, planning, and control skills and then refine the structure and parameters of the graph in simulation \cite{chen2026gap}. In these graphs, conditions set for the task trigger a transition between skills, such as reaching an insertion depth at a given force. Contact-rich manipulation, however, imposes additional physical requirements on both the primitives and their composition. A primitive should be defined by the mechanical constraint under which it operates rather than by the object on which it acts, as only then can it be reused across objects. Equally, composition must be physically admissible, such that authority passes between primitives without disrupting the robot–environment interaction they jointly produce. No existing method meets both requirements for contact-rich manipulation.

Defining primitives and their composition through physical interaction has direct implications for how manipulation processes are represented. Position and orientation describe where the interaction takes place, while the wrench evolution captures the instantaneous mechanical response of the environment. Both depend strongly on object geometry and on the particular contact mechanics. Mechanical power, in contrast, couples motion and force through the instantaneous exchange of mechanical energy. Accumulated work records how this exchange has progressed, and the temporal ordering of interaction regimes records how the system reached its present state. Together, these quantities allow a manipulation process to be characterized through the evolution of its physical interaction rather than through a particular configuration.

Building on tactile memory and continuous policy blending \cite{Karacan2026TactileMemory}, this work investigates what makes a robot teachable for a physical process and what allows the resulting knowledge to transfer across specimens. Our previous study showed that learned completion detection can replace hand-tuned switching thresholds in a process whose basic operations and order are given \cite{Karacan2026TactileMemory}. It left open a systematic account of what knowledge is transferred, which regularities of physical interaction support its reuse, and how transferred execution should be evaluated under a strict criterion requiring the robot to complete the process autonomously and meet production quality standards. Here the expert teaches both the process structure and its completion events, the taught completion knowledge is reused unchanged on untaught specimens under a factory-level definition of success, and the recorded interaction histories group by process rather than by specimen. We formulate teachability as the acquisition of process structure and physical completion knowledge by a robot already equipped with the required motion and force capabilities. Through demonstrations and annotations of the recorded interaction, the expert identifies the events that mark successful progression between basic operations. Transferability is the ability to reuse this taught knowledge on previously untaught specimens without retraining. Our central hypothesis is that the completion events of a process form a symbolic structure that stays the same across its specimens. This structure is a finite automaton: its states are the basic operations, and each completion event moves the process from one state to the next. In human manipulation, contact events play the same role as control points between action phases (Fig.~\ref{fig:intro_framework}A) \cite{Johansson2009}. The continuous interaction between two events varies with object geometry, trajectory, force magnitude, and duration, but each completion event retains a recognizable signature in the interaction history. We investigate this hypothesis by keeping the learned completion detectors and basic-operation parameters fixed across specimens, and by examining the organization of the recorded interaction histories. The tactile-memory execution mechanism provides a computational realization of this framework. Together, the formulation and experiments connect what an expert must teach, what a robot must be able to sense and execute, and which elements of physical expertise remain reusable across instances of a process.

We call this reproducible, process-level organization of the interaction histories \emph{tactile process structures}. A further hypothesis is that this organization amounts to a topology of tactile interaction. By topology we mean a neighborhood structure preserved across instances, not the geometry of one particular low-dimensional embedding. The evidence has three levels of strength. The direct result is operational: a completion detector taught on one specimen recognizes the same physical event on the other specimens of its process. The statistical result is that the recorded interaction histories of a process share a reproducible organization across those specimens, providing a possible explanation for why such reuse is possible. The existence of an invariant organization independent of any particular realization remains the hypothesis that these results support but do not establish.

\begin{figure}
\centering
\includegraphics[width=0.8\textwidth,height=\textheight,keepaspectratio]{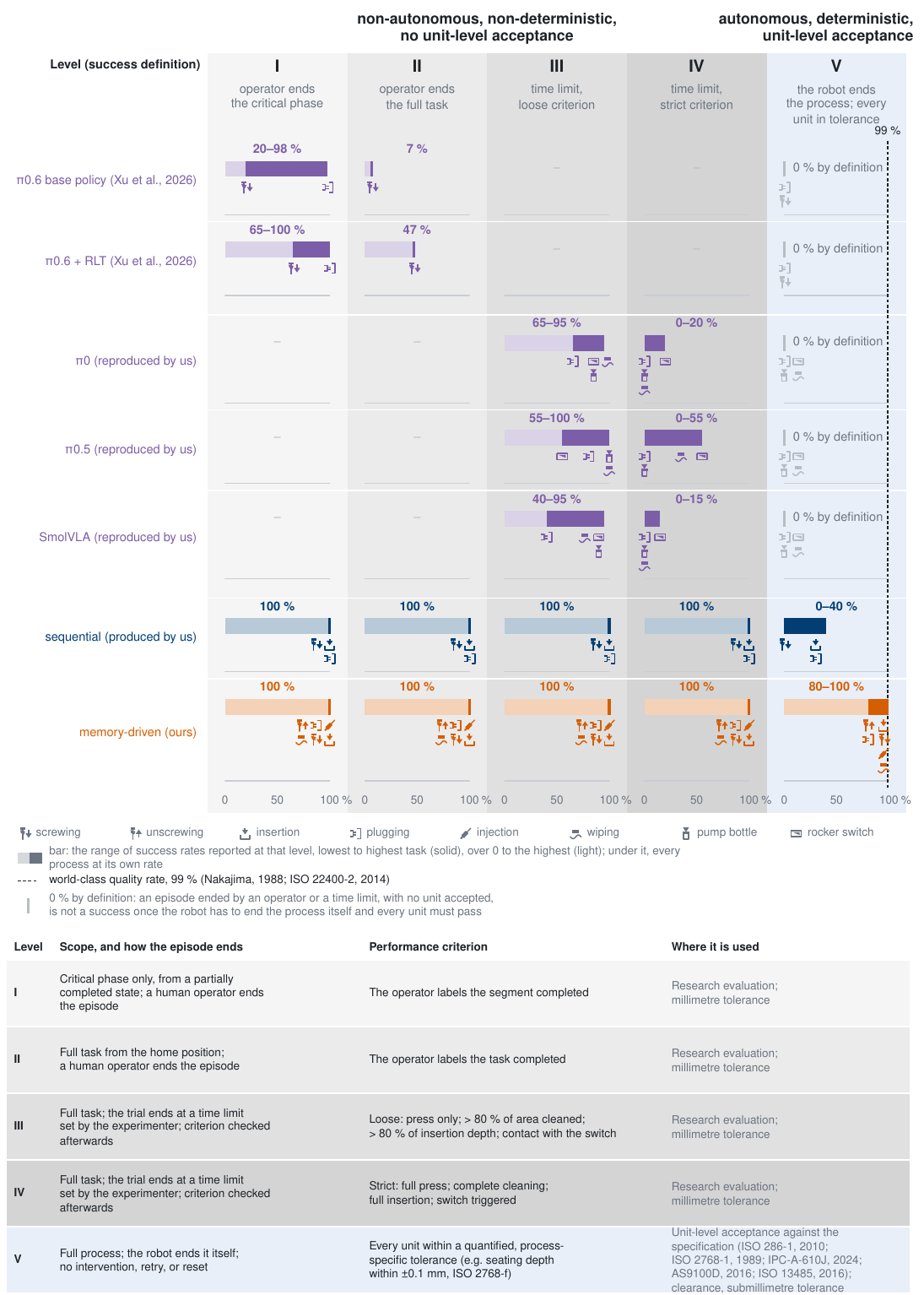}
\caption{\textbf{Success rate depends on the success definition.} Each row is a method and each column a success level, from least to most strict as the table defines them; bars span the lowest to the highest rate across processes, and markers are the processes. At levels I and II an operator labels the outcome, at levels III and IV a time limit ends the trial and a loose or a strict criterion is checked afterwards, and at level V the robot ends the process itself and every unit must lie within tolerance, as unit-level acceptance in production requires \cite{iso286_1,iso2768_1,ipca610,as9100d,iso13485}. A grey mark at 0\% marks a rate that is zero by definition, as an episode ended by an operator or a time limit accepts no unit. The dashed line marks the world-class quality rate of 99\% \cite{nakajima1988tpm,iso22400_2}. The $\pi_{0.6}$ rates are published \cite{xu2026pi06}; we reproduced $\pi_0$, $\pi_{0.5}$, and SmolVLA ourselves and measured the sequential-switching and tactile process memory rates on our benchmark.}
\label{fig:success_definition}
\end{figure}

Before we can test this hypothesis, we must say what counts as success, as reported performance depends on that definition. When VLA policies are fine-tuned with reinforcement learning, a human operator may label the end of each episode as success or failure or may decide when the phases change. The evaluation may also cover only the critical phase of a task, that is, the basic operation between search and retraction in which the task-specific work is done, started from a partly completed state \cite{xu2026pi06}. Rates obtained in this way measure something different from completing a full process in production, where the robot must recognize completion itself and no operator signal, retry, or reset is available. We therefore order success rates by how strict their definition is (Fig.~\ref{fig:success_definition}). At level I, an operator ends and labels the critical phase alone, and at level II, an operator ends and labels the full task. At level III, a time limit ends the full task and a loose criterion is checked afterwards, such as a press only, more than 80\% of the area cleaned, or more than 80\% of the insertion depth. At level IV, the same is checked against a strict criterion, such as a full press, complete cleaning, or full insertion. Level V is the factory-level definition: the robot ends the complete process itself, and every unit must meet a quantified tolerance, as in unit-level acceptance in production \cite{iso286_1,iso2768_1,ipca610,as9100d,iso13485}. Under definitions I to IV, an operator or a time limit ends each episode, which in actual production would stop the line. At level V, production demands still more, since a world-class line has a quality rate of 99\% \cite{nakajima1988tpm}, the benchmark for first-pass yield defined in ISO~22400-2 \cite{iso22400_2}.

Testing the hypothesis also needs a system that performs compositionally complex contact manipulation while keeping the robot--environment interaction as one uninterrupted physical history. Here, we present the Teachable Robot, a robot that an expert teaches directly and that stores the taught expertise as a process structure and a tactile process memory. The robot already knows how to move, make contact, search, and act, i.e., it is a Tactile Robot \cite{kirschner2025}. Its controllers are pre-configured skill templates: motion and wrench generators whose stiffness and force setpoints are set once per basic operation, not per object. They may be autonomously synthesized from a process taxonomy \cite{johannsmeier25taxonomy} or programmed by a robotics expert. The expert guides it through the process on one teaching specimen, which fixes the sequence of basic operations, and marks in a small set of recorded demonstrations per basic operation what success feels like (Table~S3). The robot keeps this felt success as the completion condition of that basic operation. It rests on three principles. First, manipulation knowledge belongs to a physical process, not to an individual object. Expert demonstrations define reusable basic operations (BOs), each specified by its entry and completion conditions and by the force--motion constraint it acts under. \emph{Establish contact} is thus the same basic operation on different objects, and the library has one entry per physical regime. Second, physical composition is continuous. Neighboring BOs may overlap while their total authority stays at one, so the transition is part of the physical interaction and not a break between two separately executed states. Unified force--impedance control provides a common execution interface in which the torque command combines the BO outputs. The blended impedance of two overlapping BOs has one equilibrium, weighted by their stiffnesses. Its energy-regulated extension is passive at the interaction port under the stated assumptions. Third, progress is set by physical interaction, not by fixed time or geometry. A process graph $G_p$ states which BO transitions are allowed without saying when they happen, whereas a tactile process memory $\mathcal{M}_p$ stores how successful interaction of the process evolves. The tactile flow law combines both with the measured tactile interaction $\bm{y}(t)$ into the transition-flow weights $\bm{w}(t)$, one weight per BO (Fig.~\ref{fig:intro_framework}B)
\begin{align}
\bm{w}(t)= \Sigma \left(\bm{y}(t);G_p,\mathcal{M}_p\right), \qquad \sum_k w_{k,t}=1.
\end{align}
The memory of plugging, plotted over normalized process progress with each channel in standard deviations from its own mean, changes at the boundaries between moving, making contact, searching, plugging, and retracting (Fig.~\ref{fig:intro_framework}C). The memories of the six processes studied here differ from one another, and the closest pair correlates at $r=0.32$.
\begin{figure*}
\centering
\includegraphics[width=\textwidth,height=\textheight,keepaspectratio]
{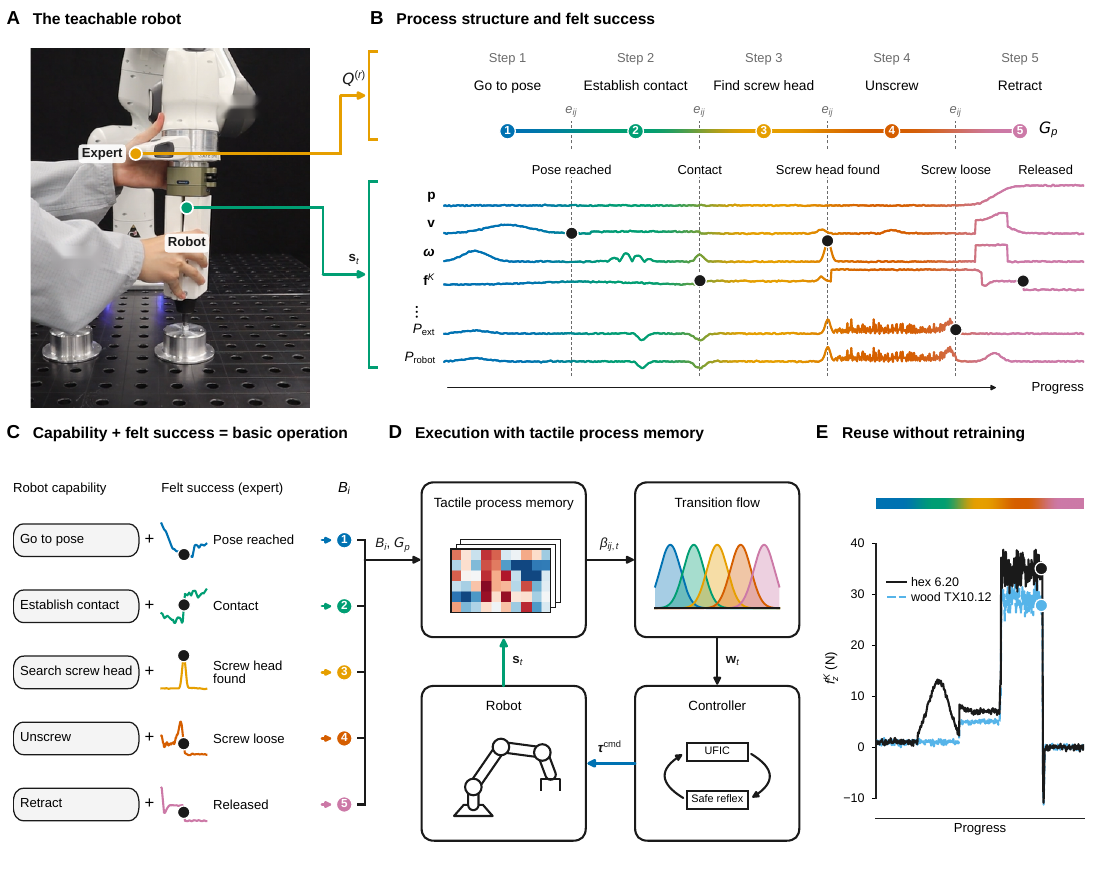}
\caption{\textbf{What a person teaches the robot once.} An expert guides the robot through unscrewing a hex screw while the robot measures the interaction $\bm{s}_t$ (A). The demonstration divides into five steps, which form the process graph $G_p$; the interaction channels mark the physical event that ends each step (B). A robot capability, combined with the success the expert feels, forms a basic operation $B_i$ (C). At run time, the tactile process memory turns $\bm{s}_t$ into boundary evidence $\beta_{ij,t}$ (D). The transition flow turns this evidence into authority weights $\bm{w}_t$, and the controller moves the robot. The same model loosens hex and wood screws, although their force histories differ (E).}
\label{fig:teachable_robot}
\end{figure*}

In practice, a person teaches a process by demonstrating it. Unscrewing serves as the template example here (Fig.~\ref{fig:teachable_robot}), the other five processes are taught in the same steps. An expert guides the robot through the process while the robot measures the interaction (Fig.~\ref{fig:teachable_robot}A). The demonstration falls into five steps, which become the BOs and the allowed transitions of the process graph. The interaction channels record how each step physically ends. The robot reaches the pose, contact appears, it finds the screw head, the screw comes loose, and it retracts (Fig.~\ref{fig:teachable_robot}B). Each robot capability, tied to the tactile signature of its own completion, forms a BO (Fig.~\ref{fig:teachable_robot}C). This signature is the success the expert feels. A planner, in this work a person, arranges the BOs into a process graph. During execution, the tactile process memory turns the measured interaction into boundary evidence, the transition flow turns this evidence into authority weights, and the controller moves the robot (Fig.~\ref{fig:teachable_robot}D). The same model loosens hex and wood screws, whose force histories differ in size and timing, as the detector reads progress from the force history itself (Fig.~\ref{fig:teachable_robot}E). We retrain nothing for a new specimen of a known process.

The fundamental discovery in our work is that engineered interaction capabilities become reusable across the tested specimens of a process when their progression is governed by physical completion evidence taught by human expert. The completion event of each basic operation recurs on every specimen. A detector taught on the demonstrations of one teaching specimen recognizes it by touch on the other specimens of its process, which it has not seen. The measured interaction histories group by process rather than by specimen. This organization mirrors the phase structure of human manipulation that motivated the design, but the experiments establish it for robot executions; we do not compare human and robot interaction quantitatively. Physical completion events can therefore drive the progress of reusable basic operations, and a robot that recognizes these events by touch needs no retraining for a new specimen of that process. The claim holds for six processes and 16 specimens on one robot under a factory-level success criterion. The fine-tuned frontier end-to-end policies we reproduced did not reach this criterion on plugging or wiping. Replacing the taught detectors with position thresholds dropped success to 0\% - 40\% per process. This closes the loop between the expert and the deployed robot: the expert teaches once what success feels like, and the robot reuses it on every new object of that process. We make three contributions. First, we formulate contact-rich expertise as five elements: basic operations defined by physical constraint and executed through one force--impedance interface, an explicit process graph, a tactile process memory taught by an expert, a continuous transition flow between basic operations, and deterministic reuse of the result on new specimens without retraining. Transfer between instances then rests on keeping the structure of interaction regimes and timing their transitions from tactile process history. The process graph $G_p$ specifies which basic operations and transitions are admissible. The learned temporal detectors of each basic operation convert the recent measurement history into completion evidence. These detectors advance the robot from one basic operation to the next. Second, we evaluate this formulation under the factory-level definition of success on six contact-rich processes (plugging, insertion, screwing, unscrewing, wiping, and needle injection) and 16 specimens, with one model per process: a fixed process graph with one learned detector per completion event, not one shared network. Third, we show why this reuse is possible, what it costs, and what it delivers: 115 of 125 trials succeeded at the factory level, at 1.18 to 8.91 successful pieces per minute depending on the process, taught from \SI{7.4}{\minute} of robot recordings per basic operation on average. Three fine-tuned frontier VLA models seated no plug in 60 trials and took longer per attempt (Fig.~\ref{fig:intro_framework}D). Replacing tactile process memory with position thresholds cut success from 92\% to 0 to 40\%. Fitting the memory of one BO took five to six orders of magnitude less training work than fine-tuning a VLA policy to one object (Fig.~\ref{fig:intro_framework}E). The recorded interaction histories grouped by process, with process explaining 54\% of their variance and specimen within process 4\%; this regularity is what a memory shared across specimens relies on. The descriptor analysis behind this result is an offline comparison of the recorded executions; the robot does not require any of it during execution.

\section*{Results}
\label{sec:results}

A robot taught a process once by a human expert succeeded in 115 of 125 trials on the benchmark specimens under the factory-level definition of success. Removing tactile process memory and the continuous transition flow cut success to 0-40\% per process. The fine-tuned frontier end-to-end policies did not reach the factory-level criterion. Teaching took 7.4 min of robot recordings per basic operation on average, and the recorded interaction histories grouped by process.

\subsection*{System Overview}
\label{sec:setup}

\begin{figure}[p]
\centering
\includegraphics[width=\textwidth,height=0.8\textheight,keepaspectratio]{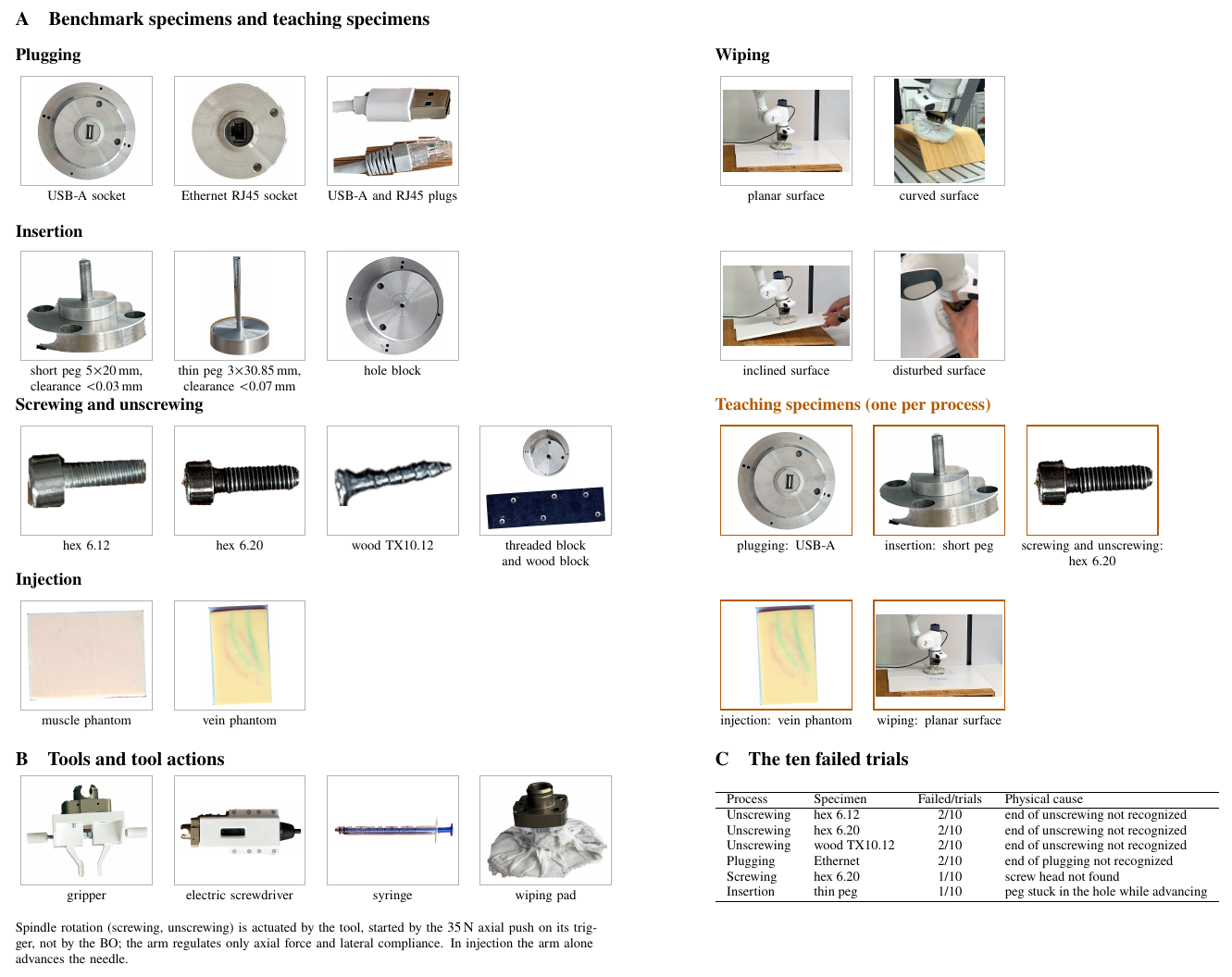}
\caption{\textbf{Industrial-grade benchmark specimens, teaching specimens, tool actions, and failed trials.} The 16 benchmark specimens are grouped by process with their dimensions and tolerances, and the five teaching specimens, one per process, are shown separately (A). The tools are a gripper, an electric screwdriver, a syringe, and a wiping pad (B); the screwdriver is push-to-trigger, so pressing it onto the screw starts spindle rotation while the arm regulates the engagement force, and in injection the arm alone advances the needle. The ten failed trials are listed by process and specimen with their physical cause (C).}
\label{fig:benchmark_specimens}
\end{figure}

\paragraph{Tasks.} The benchmark covers six contact-rich processes: plugging, insertion, screwing, unscrewing, surface wiping, and, as a process from another domain, needle injection. They were run on 16 specimens that differ in geometry, material, manufacturing tolerance, connector type, and surface condition. For each process, one model was taught and then run unchanged on every specimen of that process. A model consists of the process graph $G_p$, its basic operations (BOs) with their tactile memory encoders and completion readouts, one detector per completion event, and the process memory $\mathcal{M}_p$. It is a fixed process configuration, not one shared network. Nothing in it was retrained, re-tuned, or fine-tuned between specimens. Teaching used one specimen per process, in every case one of the benchmark specimens: the USB-A socket, the short peg, the hex 6.20 screw for both screwing and unscrewing, the vein phantom, and the planar surface (Fig.~\ref{fig:benchmark_specimens}A; Table~S5). The remaining benchmark specimens were not used for teaching, so the trials on them are the transfer trials. Spindle rotation is actuated by the tool while the arm regulates the engagement force; in injection the arm alone advances the needle into the target (Fig.~\ref{fig:benchmark_specimens}B). Every trial was scored against a factory-level, process-specific criterion that requires the complete process from approach to its end condition, finished by the robot's own completion detection with no human intervention, retry, or reset. The ten failed trials fall on six specimens (Fig.~\ref{fig:benchmark_specimens}C; Table~S6).

\begin{figure}
\centering
\includegraphics[width=\textwidth,height=0.76\textheight,keepaspectratio]
{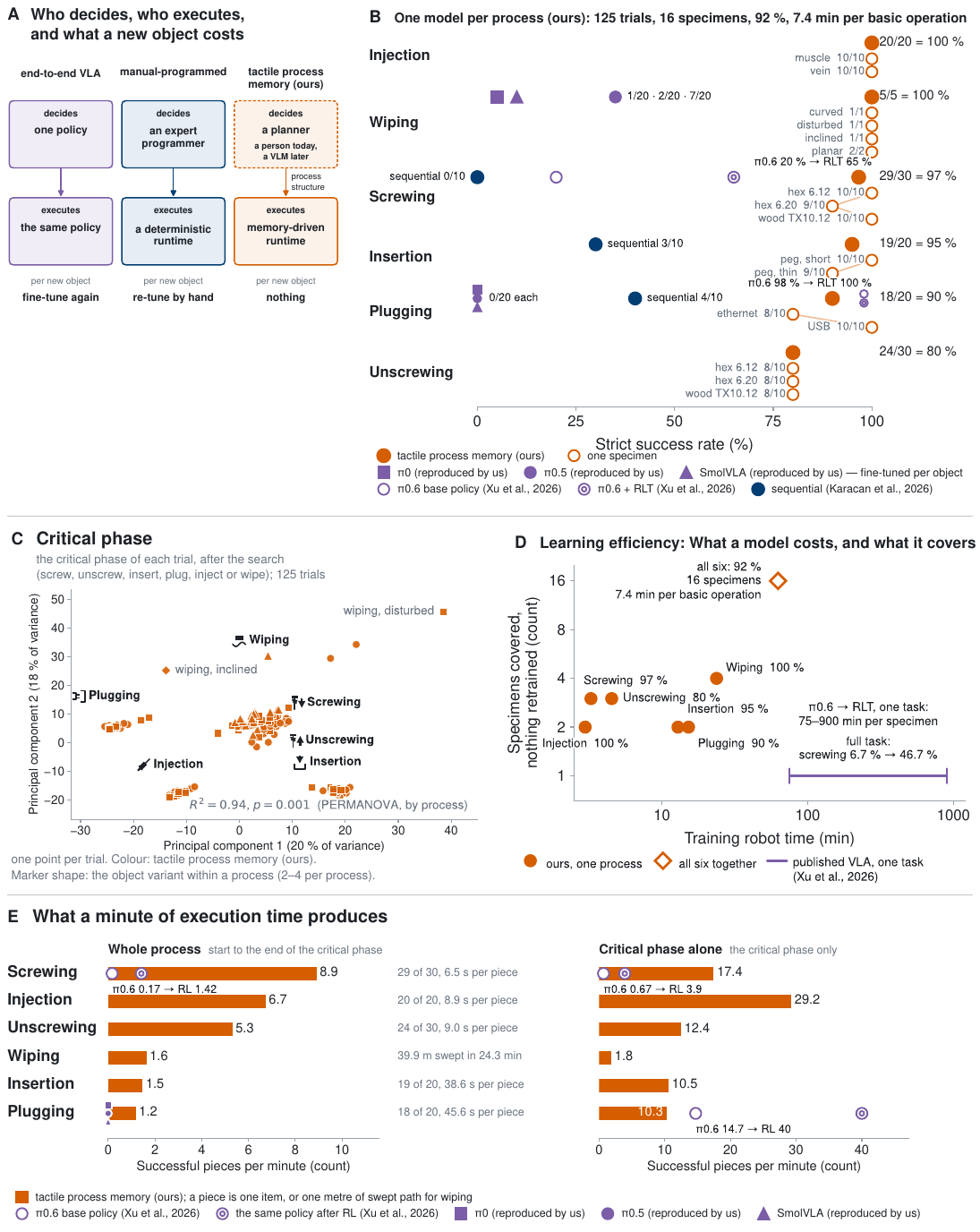}
\caption{\textbf{One model per process: reliability, structure, data cost, and output.} An end-to-end VLA, a manually programmed cell, and the Teachable Robot differ in who decides, who executes, and what a new object costs (A). A new object requires fine-tuning for the VLA and manual re-tuning for the programmed cell. The Teachable Robot keeps the same model. The factory-level success rate per process (filled markers) and per specimen (open markers) covers 125 trials on 16 specimens (B). Purple marks the VLA policies we reproduced (20 trials each) and $\pi_{0.6}$ before and after Reinforcement Learning Token, RLT \cite{xu2026pi06}; dark blue marks sequential switching \cite{Karacan2026TactileMemory}. In the principal-component projection of the critical-phase descriptor, each point is one trial, and the trials group by process (PERMANOVA by process, $R^2=0.94$, $P=0.001$) (C). Training robot time against the number of specimens covered without retraining (D): per process, for all six processes together, and for a published VLA on one task. Successful pieces per minute of execution time (E).}
\label{fig:summary}
\end{figure}

\paragraph{Compared methods.} The compared approaches differ in who decides what should happen and who executes it (Fig.~\ref{fig:summary}A). In an end-to-end VLA, one policy decides and also produces the motor command. Adapting it to a new object therefore fine-tunes decision and execution together. A manually programmed cell separates the two: an expert programmer decides and a deterministic runtime executes. The runtime has to be re-tuned by hand for each new part. The Teachable Robot keeps this separation and stores the adaptation in memory. A planner selects the process and hands over its structure; here the planner was a person, using the interface a vision--language model would use. The Teachable Robot executes this structure deterministically and adapts to the object by reading tactile evidence against the process memory. A new specimen of a known process therefore needs no retraining.

We ran two comparisons on the same robot. The first is an ablation, sequential (hard) switching based on physical cues, which keeps the BOs, the force--impedance interface, the specimens, and the start poses but hands control to the next BO the moment the robot crosses a position threshold. This removes tactile process memory and the continuous transition flow together \cite{Karacan2026TactileMemory}. The second is an end-to-end benchmark with three VLA backbones, $\pi_0$ \cite{black2024pi0}, $\pi_{0.5}$ \cite{intelligence2025pi05}, and SmolVLA \cite{shukor2025smolvla}, which we fine-tuned per task and evaluated ourselves. Published results for $\pi_{0.6}$ before and after reinforcement learning with RLT \cite{xu2026pi06} are given for reference.

\paragraph{Success definitions and metrics.} The Teachable Robot and the ablation were scored at level~V of the success definitions above. The VLA policies do not detect task completion, so each of their trials ended at a \SI{90}{\second} time limit and was scored afterwards at levels~III and~IV, against a loose and a strict process-specific criterion. Again, no human intervention, retry, or reset was allowed. The published $\pi_{0.6}$ rates correspond to levels~I and~II. Success rates are given with 95\% Wilson intervals. Completion time runs from approach to the robot's own completion detection. Training robot time is the length of the recordings used to train the detectors. Throughput is the number of successful pieces per minute of execution time. Training work is the number of gradient steps times the number of parameters each step evaluates. Process organization is tested by PERMANOVA on the recorded interaction histories.

\paragraph{Published benchmarks.} The benchmarks differ in the fit of the mating parts, in who decides completion, and in what a new object costs (Table~\ref{tab:benchmark_classes}). Published insertion benchmarks mate parts with 0.5 to \SI{2}{\milli\metre} of clearance \cite{tang2023industreal,johannsmeier2026pakt}. A clearance of \SI{0.05}{\milli\metre} has been reached with a reach policy trained per hole shape and success labelled by an operator \cite{meng2026reachinsert}. Completion is decided by an operator \cite{xu2026pi06,meng2026reachinsert}, by a learned classifier \cite{johannsmeier2026pakt}, or by a depth and force threshold set for the task \cite{chen2026gap}. Here the pegs have clearances below 0.03 and \SI{0.07}{\milli\metre}, and the connectors and screws complete by mechanical retention. The robot's own taught detector decides completion, and the same model runs on every specimen.

\begin{table}[p]
\centering
\small
\caption{\textbf{Fit, success definition, and cost of a new object in contact-rich benchmarks.} Fit is the diametral clearance of the mating parts; retained parts complete by a latch or by seating. Level refers to the success definitions of Fig.~\ref{fig:success_definition}.}
\label{tab:benchmark_classes}
\vspace{3pt}
\setlength{\tabcolsep}{3pt}
\renewcommand{\arraystretch}{1.2}
\begin{tabular}{@{}
>{\raggedright\arraybackslash}p{2.4cm}
>{\raggedright\arraybackslash}p{2.6cm}
>{\raggedright\arraybackslash}p{2.5cm}
>{\raggedright\arraybackslash}p{2.6cm}
>{\raggedright\arraybackslash}p{2.3cm}
>{\raggedright\arraybackslash}p{2.0cm}
@{}}
\toprule
\textbf{Study} & \textbf{Tasks} & \textbf{Fit} & \textbf{Success definition} & \textbf{New object} & \textbf{Success} \\
\midrule
IndustReal \cite{tang2023industreal} & peg, gear, connector insertion & clearance \SIrange{0.5}{0.6}{\milli\metre} & full insertion, level~III & policy per part family, trained in simulation & 77\% pegs, 93\% gears, 85\% connectors \\
PAKT \cite{johannsmeier2026pakt} & peg, RAM, fixture, busbar insertion & clearance \SI{2}{\milli\metre} (peg) & learned success classifier, level~II & reinforcement learning per task & 98 to 100\% \\
Meng et al.\ \cite{meng2026reachinsert} & peg insertion, five hole shapes & clearance 1.5, 0.25, \SI{0.05}{\milli\metre} & operator label, level~I & reach policy per hole shape & 67\% at \SI{0.05}{\milli\metre} \\
GaP \cite{chen2026gap} & USB-C insertion & retained & depth $>$\SI{6}{\milli\metre} at \SI{30}{\newton}, level~IV & graph generated and refined per task & 93\% \\
$\pi_{0.6}$ with RLT \cite{xu2026pi06} & Ethernet insertion, screw installation & retained & operator label, levels~I and~II & fine-tuning and reinforcement learning per task & 47\% screw (full task) \\
\midrule
\textbf{Teachable Robot} (this work) & plugging, peg insertion, screwing, unscrewing, injection, wiping & clearance $<$\SI{0.03}{\milli\metre} and $<$\SI{0.07}{\milli\metre} (pegs); retained (connectors, screws) & robot-ended, within tolerance, no intervention, level~V & same model, no change (16 specimens) & 92\% of 125 trials \\
\bottomrule
\end{tabular}
\end{table}

\subsection*{Transfer to new objects without retraining}
\label{sec:q1}

One model per process ran on every specimen of that process without retraining. Across the six processes, the Teachable Robot succeeded in 115 of 125 trials (92\%; 95\% Wilson interval 86--96\%) under the factory-level criterion (Fig.~\ref{fig:summary}B). Injection succeeded in all 20 trials, 10 each on muscle and vein specimens. Wiping succeeded in all five trials, on planar, curved, inclined, and disturbed surfaces. The trials together produced \SI{39.9}{\metre} of toolpath in the critical phase and an estimated 258 stain-directed cleaning loops (240 to 269 across detection thresholds). Screwing succeeded in 29 of 30 trials (10/10 on hex~6.12, 9/10 on hex~6.20, and 10/10 on wood TX10.12 screws), insertion in 19 of 20 (10/10 with the short peg and 9/10 with the thin peg), and plugging in 18 of 20 (10/10 for USB and 8/10 for Ethernet). Unscrewing was the least reliable process, at 24 of 30 trials (80\%).

The ten failures were not concentrated on one specimen. No specimen fell below 8 of 10. Unscrewing failed twice on each of its three specimens, whereas in screwing, insertion, and plugging all failures fell on one specimen per process (hex~6.20, the thin peg, and Ethernet). Wiping had five trials, so its interval is wide (57 to 100\%). As its output is spread along the path, we also report it as toolpath per unit time (Teaching time and throughput).

\subsection*{The role of tactile process memory and continuous transition flow}
\label{sec:q2}

Replacing tactile process memory and the transition flow with position-threshold switching cut success sharply. Sequential switching based on physical cues used the same BOs, controller, specimens, and start poses. Its thresholds had been tuned for each process until one execution succeeded. Even so, it succeeded in only 0 of 10 screwing, 3 of 10 insertion, and 4 of 10 plugging trials, whereas the Teachable Robot succeeded in 29 of 30, 19 of 20, and 18 of 20 (Fig.~\ref{fig:summary}B). A position threshold set on one object does not mark the same physical event on another object. However, the tactile process memory taught by the human expert recognizes that event on every specimen.

The window of recent history matters where completion builds up over time. We compared both detector types offline on teaching recordings of contact, find socket, and plug. For each basic operation, a fifth of the executions were set aside for testing only; the models were fitted on the rest with the training procedure of S15 (Table~S7). On plugging, the windowed BiLSTM triggered within \SI{74}{\milli\second} of the annotated completion against \SI{371}{\milli\second} for an instantaneous multilayer perceptron and raised 2.5 false first triggers per minute against 5.7, although the perceptron had the higher sample $F_1$ (0.74 against 0.68). On contact, which is a single force spike, a prespecified force cue with a calibrated threshold was enough to recognize the contact establishment. On find socket all models were weak at this budget. The window therefore pays off for engagement-type completions such as plugging, where the evidence accumulates over the last part of the motion. It is not needed for sharp events. This comparison concerns the completion readout within one process; transfer across specimen is established by the benchmark, with the taught detectors.

\subsection*{Dependence on the definition of success}
\label{sec:q3}

The gap between the methods widened as the definition of success became stricter. Surprisingly, under the strict criterion, none of the three fine-tuned VLA policies seated a plug, with 0 of 20 trials each and 0 of 60 in total (95\% interval 0--6\%). On wiping, $\pi_0$ succeeded in 1 of 20 trials, SmolVLA in 2 of 20, and $\pi_{0.5}$ in 7 of 20 (35\%). We also compared with published results for $\pi_{0.6}$, fine-tuned per task and then improved by reinforcement learning with RLT \cite{xu2026pi06}. As published rates depend on the success definition behind them, we report them together with that definition. Xu et al.\ report two settings: the critical phase alone, that is, the insertion or rotation segment started from a partly completed task, and the full task from the home position. In both, a human operator labels the end of each episode as success or failure. For screw installation over the full task, the base policy succeeded in about 7\% of attempts, and RLT raised this to about 47\%. In the critical phase alone, success rose from 20\% to 65\%. The Teachable Robot reached 97\% over the entire screwing process without fine-tuning or reinforcement learning. On Ethernet insertion, $\pi_{0.6}$ reached about 98\% in the critical phase and about 100\% after RLT, whereas the Teachable Robot reached 90\% for the whole plugging process. That published result, however, was obtained on a single object, at the data cost reported below (Teaching time and throughput).

The published $\pi_{0.6}$ screwing rates fall from the critical-phase to the full-task setting. The policies we reproduced show the same dependence between the loose and the strict criterion. Under the loose criterion they succeeded in 40\% to 80\% of plugging trials, 95 to 100\% of wiping and pump-bottle trials, and 55\% to 90\% of rocker-switch trials, whereas under the strict criterion they succeeded in none of the plugging and pump-bottle trials, 5\% to 35\% of wiping trials, and 15\% to 55\% of rocker-switch trials. We could not evaluate any end-to-end policy under the factory-level definition, as none of them ends the process itself. Under that definition, the Teachable Robot succeeded in 80\% to 100\% of trials per process and sequential switching in 0\% to 40\%. At this level, a 99\% quality rate applies and every failed unit means rework or downtime, so a process that succeeds in 80\% of trials falls well short. With 10 to 30 trials per process, however, no method can show a 99\% success rate. This is a comparison between complete systems, so it does not isolate tactile process memory as the cause of the difference.

\subsection*{Teaching time and throughput}
\label{sec:q4}

Teaching a process took minutes of training robot time, and a new specimen of a taught process took none. Each basic operation was taught from between 0.7 and \SI{31.2}{\minute} of recordings, \SI{7.4}{\minute} on average over the ten detectors of Table~S3. The basic operations shared by all processes, namely moving to a pose, making contact, and retracting, were trained once. A complete process is the sum of its basic operations: plugging needed \SI{18.5}{\minute}, namely \SI{0.7}{\minute} for contact, \SI{9.9}{\minute} for the socket search, and \SI{7.9}{\minute} for plugging. This covered both connectors without retraining. The other processes needed between 1.8 and \SI{34.8}{\minute} each and covered two to four specimens. Wiping had its own alignment detector, taught on the planar surface (Fig.~\ref{fig:summary}D). In comparison, the published $\pi_{0.6}$ result needed between 75 and \SI{900}{\minute} of robot time to train a single task, comprising 1--10~h of teleoperated demonstrations for fine-tuning and \SI{15}{\minute} to 5~h of reinforcement-learning data \cite{xu2026pi06}.

Training work, the number of gradient steps times the number of parameters each step evaluates, shows the same gap. Fine-tuning a 3.3-billion-parameter VLA to one object with 50 demonstrations over 30\,000 steps comes to $9.9\times10^{13}$. A tactile memory model for one BO has $1.5\times10^{5}$ parameters and needs $7.5\times10^{7}$ to $6\times10^{8}$, which is $1.7\times10^{5}$ to $1.3\times10^{6}$ times less. Parameter-efficient fine-tuning such as LoRA \cite{hu2022lora} reduces the number of trained parameters but does not change this comparison, as every step still evaluates the full model. The step count of the memory is an estimate. These costs are paid once per BO; a new specimen of a known process needs no new data.

The mean completion time per trial, from approach to the robot's own completion detection and without retraction, was \SI{6.51}{\second} for screwing, \SI{8.91}{\second} for injection, \SI{9.03}{\second} for unscrewing, \SI{38.59}{\second} for insertion, and \SI{45.61}{\second} for plugging. Per minute of execution time, the Teachable Robot completed 8.91 screws, 6.73 injections, 5.32 unscrewed screws, 1.48 insertions, and 1.18 plugs (Fig.~\ref{fig:summary}E). It wiped \SI{1.64}{\metre} of toolpath per minute, or \SI{39.9}{\metre} in \SI{24.3}{\minute}. Counting only the critical phase, \SI{3.3}{\second} per screwing attempt and \SI{5.2}{\second} per plugging attempt, the same successes correspond to 17.4 screws and 10.3 plugs per minute. Most of the remaining time went into search. Finding the hole, the socket, or the screw head uses no camera. The robot explores around the taught target position under a bounded contact force, and the search ends when the tactile detector of the search BO reports that the feature has been found. This tactile search accounts for most of the difference between critical-phase and whole-process time.

In the critical phase, the published $\pi_{0.6}$ completed about 0.67 screws per minute (3.9 after RLT) and about 14.7 Ethernet insertions per minute (40 after RLT). Over the full screw-installation task, it completed about 0.17 screws per minute (1.42 after RLT) \cite{xu2026pi06}. $\pi_0$, $\pi_{0.5}$, and SmolVLA completed no plug.

\subsection*{Process organization of the interaction histories}
\label{sec:q5}

The recorded interaction histories were organized by process: process accounted for most of their variation, specimen for little. We represented the critical-phase records of all 125 trials, failed ones included, by eight interaction channels. These were resampled to 120 points per channel and standardized across trials. The first two principal components explain 38\% of the descriptor variance (Fig.~\ref{fig:summary}C). PERMANOVA on Euclidean distances in this plane gives $R^2=0.94$ and $P=0.001$ for process labels, with 999 permutations. We also asked, within one process, how much a change of specimen moves the recorded history compared with a change of process, with a nested PERMANOVA on the full descriptor of the five endpoint-directed processes (120 trials on 12 specimens) \cite{anderson2001permanova,mcardle2001variance}. Process accounted for 54\% of the variance, specimen within process for 4\%, and repeated trials on the same specimen for the remaining 42\% ($P<0.001$ for both effects, 9999 permutations). A change of specimen therefore moved the history about one tenth as much as a change of process. The process effect remained significant when tested against the variation between specimens rather than between trials (pseudo-$F=22.4$, $P<0.001$). Within each of these processes, specimen explained 8\% to 10\% of the variance between trials. We left wiping out of the nested test as we ran each of its four surface conditions only once or twice. A different connector, screw, peg, or tissue therefore changed the recorded history far less than a different process did. This is what a shared memory needs. This analysis was computed offline on the recorded histories. The detectors do not rely on this eight-channel descriptor during execution.

\section*{Discussion}
\label{sec:discussion}

Engineered interaction capabilities became reusable across the tested specimens once their progression was governed by taught physical completion evidence, with no retraining of the execution model between specimens. One model per process, taught once, succeeded in 92\% of 125 trials on 16 specimens. Teaching a basic operation took \SI{7.4}{\minute} of robot recordings on average. The models produced more finished work per unit of robot time than the end-to-end policies in our comparison. Moreover, the interaction histories recorded during execution grouped by process: process accounted for 54\% of their variance and specimen within process for 4\%. This grouping is what a memory shared across specimens requires, as the interaction with a different connector, screw, or peg evolves within the structure its process already contains.

Each existing representation captures a different aspect of manipulation (Table~\ref{tab:representations}). Trajectories describe motion, controllers say how force and motion are regulated, learned policies and latent states predict actions or states, and manipulation taxonomies sort tasks by meaning \cite{ijspeert2013dmp,paraschos2013promp,khatib1987operational,raibert1981hybrid,mason1981compliance,hogan1985impedance,brohan2023rt2,kim2024openvla,octo2024,johannsmeier25taxonomy}. Tactile process structures, in contrast, represent the evolution of physical interaction over time, so that different geometric instances are related by their interaction histories rather than by matching trajectories. In VLA systems, task structure comes from language and pretraining and is specialized by fine-tuning. The unit of reusable physical knowledge is not represented explicitly. Better performance on one instance also does not show which contact regimes, transition conditions, or interaction histories carry over unchanged to another object of the same process.

Earlier work already described contact-rich manipulation by its physical constraints and regimes. Task-frame formalisms specified contact-rich operations by the constraints they act under rather than by object identity \cite{bruyninckx1996specification}, tactile studies identified the quantities that reveal a change of physical regime \cite{srinivasan1995tactile,howe1993dynamic,cutkosky1989grasp}, and compliance analyses explained how passive mechanical adaptation makes assembly possible \cite{whitney1982quasistatic}. Process-monitoring approaches represented assembly as a sequence of physically distinct states \cite{hovland1998hidden,konidaris2018skills}, and learned representations can recover related structure from data \cite{florence2019self,ho2016generative}. Explicit multilevel organization has kept its advantage over end-to-end learning in demanding tactile manipulation \cite{voigt21a}, and recent surveys sort force- and tactile-aware learning systems by where contact information enters the policy \cite{shan2026tfart}. Each of these lines supplies one element of the Teachable Robot: basic operations defined by physical constraint, the sequence of physical states, the quantities that mark the end of a regime, and the force--impedance execution. The Teachable Robot adds a taught memory of completion and a continuous transition between basic operations, and runs the result on new objects of the process without changing a parameter.
\begin{table}[p]
\centering
\footnotesize
\caption{\textbf{Tactile process memory and structure complement existing representations of robotic manipulation.} Most existing representations encode motion, control laws, action policies, or semantic process categories. Tactile process structures represent how the physical interaction evolves over time, so that we can compare executions with different geometry through their interaction histories.}
\label{tab:representations}

\vspace{3pt}
\setlength{\tabcolsep}{3pt}
\renewcommand{\arraystretch}{1.25}

\begin{tabular}{@{}
>{\raggedright\arraybackslash}p{2.3cm}
>{\raggedright\arraybackslash}p{2.7cm}
>{\raggedright\arraybackslash}p{3.3cm}
>{\centering\arraybackslash}p{1.55cm}
>{\centering\arraybackslash}p{1.65cm}
>{\centering\arraybackslash}p{1.65cm}
>{\raggedright\arraybackslash}p{2.1cm}
@{}}
\toprule

\textbf{Representation} &
\textbf{Primary question} &
\textbf{How it is obtained} &
\multicolumn{1}{c}{\shortstack{\textbf{Physical}\\\textbf{interaction}}} &
\multicolumn{1}{c}{\shortstack{\textbf{Process}\\\textbf{evolution}}} &
\multicolumn{1}{c}{\shortstack{\textbf{Future}\\\textbf{interaction}}} &
\multicolumn{1}{@{}l@{}}{\shortstack[l]{\textbf{Primary}\\\textbf{abstraction}}}
\\

\midrule

Trajectory
\newline
{\footnotesize \cite{ijspeert2013dmp,paraschos2013promp,khatib1987operational}}
&
Where should the robot move?
&
Demonstrated or planned path
&
\capNo
&
\capNo
&
\capNo
&
Motion
\\

Controller
\newline
{\footnotesize \cite{raibert1981hybrid,mason1981compliance,hogan1985impedance,Karacan2022,Karacan2023,Karacan2023CDC,Karacan2024Programming,Karacan2024VisuoTactile}}
&
How should force and motion be regulated?
&
Tuned by an engineer
&
\capYes
&
\capPart
&
\capNo
&
Control law
\\

Policy / latent-state learning
\newline
{\footnotesize \cite{brohan2023rt2,kim2024openvla,chi2023diffusionpolicy,zhao2023act,fu2024mobilealoha,octo2024,Bartyzel2024DeepMDP}}
&
What action or latent state should be predicted?
&
Learned from demonstration data; fine-tuned per object
&
\capPart
&
\capPart
&
\capPart
&
Action or learned state
\\

Manipulation taxonomy
\newline
{\footnotesize \cite{johannsmeier25taxonomy}}
&
Which physical process is being performed?
&
Specified by an expert; parameters learned per object
&
\capPart
&
\capPart
&
\capNo
&
Semantic process category
\\

\midrule

\textbf{Tactile process memory and structure}
\newline
{\footnotesize this work}
&
\textbf{How does physical interaction evolve?}
&
\textbf{Taught once; completion events marked by the expert, learned per basic operation, reused across specimens}
&
\capYes
&
\capYes
&
\capYes
&
\textbf{Physical interaction history}
\\

\bottomrule
\end{tabular}

\vspace{3pt}

{\footnotesize
\capYes~primary explicit representation
\quad
\capPart~available implicitly or in some formulations
\quad
\capNo~not the represented quantity
}

\end{table}

The observed organization was not built into the process definition. The descriptors excluded process identity, object labels, BO identity, controller state, detector evidence, scheduler state, and transition weights, so the neighborhoods come from the measured interaction histories alone. The BO graph says which BO may follow, whereas the tactile process structure describes how the robot--environment interaction actually unfolds.

The retained quantities offer a physical explanation for this organization. Position, orientation, force, and moment are indispensable for control but depend strongly on object geometry and on the particular contact. Mechanical power,
$P_{\mathrm{mech}}=\bm{f}^{\mathrm{T}}\bm{v}+\bm{\mu}^{\mathrm{T}}\bm{\omega},$
couples motion and interaction. Here $\bm{f}$ and $\bm{\mu}$ are the force and moment at the tool, and $\bm{v}$ and $\bm{\omega}$ its linear and angular velocity, all in $\mathbb{R}^{3}$. Power describes the instantaneous exchange of mechanical work, and accumulated work keeps track of how far that exchange has progressed. Velocity, the robot-side power, and the order of contact regimes tell apart histories that pass through similar pose--wrench states. The processes differ in how force, moment, velocity, acceleration, energy, and force reaction power evolve with respect to each other over the course of an execution. The measured result is that the histories of one process cluster together across its specimens and apart from the other processes. Whether it is a topology of tactile interaction that holds across specimens beyond those we evaluated remains a hypothesis, which the present analysis supports but does not establish yet.

Imitation learning, reinforcement learning, diffusion policies, multimodal latent-state models, and VLA systems mainly optimize action generation or state representation. Frontier models increasingly interpret tactile observations \cite{hao2025tla,mao2024tactilevision}, yet interpreting contact does not by itself provide mechanically grounded process structure, safe continuous transition flow, or reliable physical reuse across objects without retraining. Tactile process structures store the measured forces, moments, velocities, and power over the course of an execution. Two executions can then be compared even when their trajectories and objects differ. A policy can take the sequence of basic operations and their completion events from them instead of learning them from task- and object-specific data.

Two executions with different motions but nearly the same interaction evolution may add little information about the process, whereas executions with similar trajectories but different force, power, or interaction progression may encode different physical experience. Coverage of the physical interaction structure may therefore measure dataset diversity for contact-rich manipulation better than trajectory diversity does. Tactile process structures thus offer a criterion for deciding which demonstrations add new process information.

A success rate is tied to the definition of success behind it, and a comparison across studies must state that definition. Industrial production specifies acceptance for each part and assembly, not as a task-level rate. Tolerance systems such as ISO~286 and ISO~2768 set the dimensional requirements \cite{iso286_1,iso2768_1}. IPC-A-610 sets acceptance criteria for electronic assemblies by product class; its most stringent class covers high-reliability products \cite{ipca610}. Aerospace and medical-device manufacturers work under quality-management standards that require product conformity to be verified and recorded \cite{as9100d,iso13485}. In the reinforcement-learning fine-tuning of $\pi_{0.6}$, a human operator labels the end of each episode as success or failure. This binary signal is both the reward and the end of the episode. The same operator decides when control passes from the base policy to the reinforcement-learning policy for the critical phase \cite{xu2026pi06}. The reported success rates, completion times, and throughput run up to this operator signal. The authors name automating these signals, for example through reward models and progress prediction, as future work. The factory-level criterion used here puts these elements into one definition: a trial succeeds only if the complete process reaches its process-specific completion condition, the robot itself ends the process, and no intervention, retry, or reset occurs. Under this definition, the VLA policies we evaluated seated no plug, although the differences in definition limit the comparison with published rates. The robot ends the process itself. Each BO recognizes its own completion from its tactile signature (Stages~2 and~4). The transition flow passes authority to the next BO on that evidence, and the process ends when the last BO completes (Stage~5).

Graph-structured policies (GaP) generated by coding agents make a related separation between structure and execution. In GaP, agents compose perception, planning, and control nodes from a skill library into a directed computation graph. They refine its structure and parameters in simulation to raise a weighted combination of success rate and throughput, and then pass the graph to an interpreter on the robot \cite{chen2026gap}. USB-C cable insertion is the one benchmark of that study that needs force sensing. On this task, the generated graph succeeded in 121 of 130 trials at about \SI{30}{\second} per insertion, where an insertion was confirmed when the depth exceeded \SI{6}{\milli\metre} at \SI{30}{\newton}. The authors note that reliability and execution time are still below industrial requirements, which they put at 500 units per hour, or \SI{7}{\second} per unit. Over the full cycle, the Teachable Robot needed on average \SI{6.51}{\second} per screw, \SI{38.59}{\second} per insertion, and \SI{45.61}{\second} per plug. The process graph of the Teachable Robot plays the role of such a computation graph. A coding agent of this kind is a candidate for the planner. GaP shares two of the five elements, the explicit process structure and the deterministic execution. It differs in the other three. Its nodes are perception, planning, and control modules, not basic operations defined by physical constraint through one force--impedance interface. Its transitions are decided by depth and force conditions set for the task, not by taught tactile evidence. Its nodes switch discretely instead of blending. Its graph was also refined per task in simulation, whereas the process memory of the Teachable Robot stayed unchanged across specimens.

\begin{figure}[t]
\centering
\includegraphics[width=\linewidth]{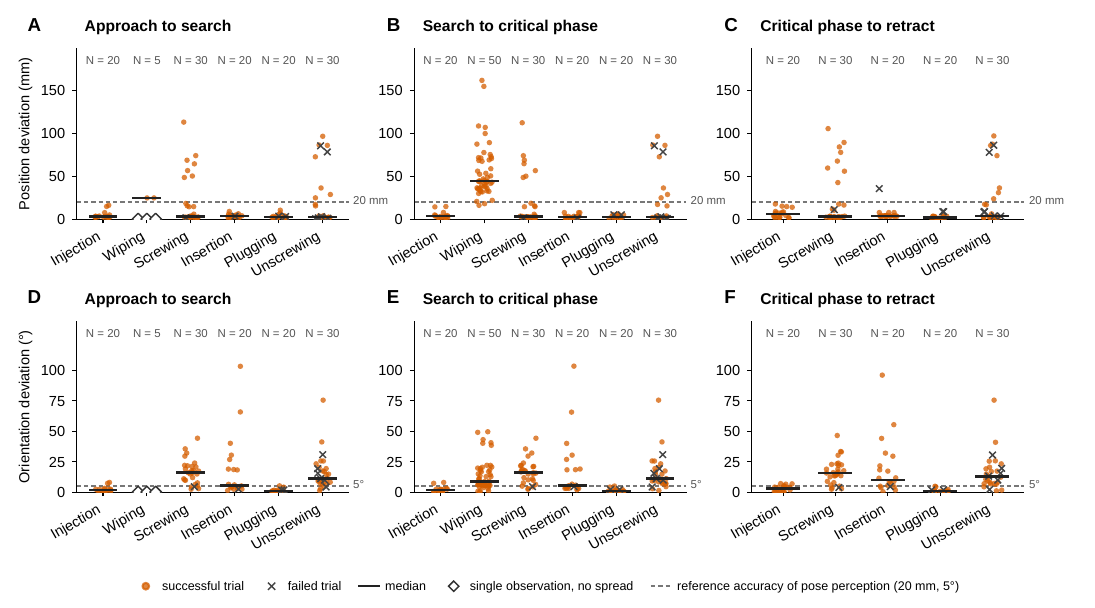}
\caption{\textbf{Observed transition pose variability.} Position (A to C) and orientation (D to F) of the robot at the three phase transitions of the 125 benchmark trials, as deviations from the mean pose of each process--specimen group. Dots denote successful trials, crosses failed trials, and black bars medians; hollow diamonds at the baseline mark single observations, whose spread cannot be estimated. The insertion orientation deviations are rotations about the symmetric peg axis. In wiping, search (follow contour) and critical phase (follow path) alternate within one execution, so its dots (B, E) are the 50 search-to-critical-phase transitions of the wiping recordings, centered per recording; they are repetitions within one execution, not independent trials, and include the planned motion across the surface. Dashed lines mark reference accuracies of pose perception: \SI{20}{\milli\metre}, the position error that a household-object pose benchmark treats as sufficient for grasping \cite{tyree2022hope}, and \SI{5}{\degree}, the rotation bound of the strict category-level pose metric (\SI{5}{\degree}, \SI{5}{\centi\metre}) \cite{Wang_2019_CVPR}. The deviations are observed; pose-perturbation ranges were not prescribed.}
\label{fig:transition_pose}
\end{figure}

This work has three main limitations. The first is its scope. The experiments cover six processes and 16 specimens on one 7-DoF robot, which is the benchmark system worldwide~\cite{haddadin2024franka}, so the reuse we report is reuse across these tested specimens. Whether the same tactile process organization holds across robot embodiments, highly dynamic contacts, deformable objects, or other tactile sensors is unknown. The regime-normalized histories also make comparison easier, but they may hide timing information that matters in highly dynamic manipulation. The second is that experts authored the process structure. We, as experts, defined the BOs, interaction channels, and interaction events, and we acted as the planner. Whether a vision--language model or a multi-agent coding system can supply process structures of the same quality remains to be shown. The expert also marked the sense of success on the recordings by hand. Placing these marks automatically, from the force and energy changes that the detectors learn to recognize, is the next step toward a teaching pipeline that needs no manual annotation. The third is the evaluation. Each trial started from a random pose and approached a random pose near the region of interest, while the specimen itself stayed in one placement except for the wood-screw block. The results therefore show transfer across specimens and poses; we did not vary the placement of the specimen systematically. Two processes did vary the target relative to the robot. The wood-screw trials used a different screw position on the block in each trial, with the stored goal updated accordingly. The plugging and insertion trials began their spiral search at a different lateral offset from the socket or hole in each trial, which the search absorbed. The measured variability of the pose at which each phase began (Fig.~\ref{fig:transition_pose}) was \SIrange{2}{7}{\milli\metre} root mean square within specimen, and \SIrange{63}{68}{\milli\metre} for the wood screw across its six holes (S13). It was observed, not prescribed. In wiping, search (follow contour) and critical phase (follow path) alternate within one execution. On the disturbed surface the poses at these transitions spread by \SIrange{59}{65}{\milli\metre} and \SI{19}{\degree} root mean square around their mean, which includes the planned motion across the surface. The detector training recordings varied start pose and target location. The ablation removes tactile process memory and the transition flow together. We did not test the two remaining combinations, as neither is a usable runtime. Continuous blending timed by position thresholds inherits thresholds that performed poorly even on the specimen they were tuned for. Instant switching timed by the learned completion evidence changes the commanded torque discontinuously while contact persists, which produces the chattering the transition flow exists to avoid. Sequential switching is therefore the baseline. The offline comparison of instantaneous and windowed detectors (S15) shows that the history window helps for completions that build up gradually, such as plugging. It does not show that every completion needs a window. We evaluated wiping in only five trials across four surface conditions. Unscrewing, the least reliable process at 80\%, failed at the same rate on each of its specimens, which points to a limitation of its process model. The comparison with $\pi_{0.6}$ relies on published results from a different platform and protocol; a shared physical evaluation under identical conditions \cite{huang2026vlareplica} would make such comparisons direct, provided the success definition is shared as well.

The next step is to let the tactile process memory shape the controller within a basic operation, not only the transition between basic operations. Online localization could estimate where the current interaction lies relative to earlier successful executions. Forecasting could give an expected continuation, and deviations from it could produce process-level prediction errors for recovery or adaptation. Learned models could replace or augment the engineered descriptors, boundary detectors, or retrieval metrics, while the physical process quantities stay as an explicit supervisory or evaluative structure.

The novelty of the Teachable Robot is not the process structure alone and not adaptation without parameter changes alone. It is the joint combination of five elements: basic operations defined by their physical constraints and executed through one force--impedance interface; an explicit process structure that fixes which transitions are allowed; a tactile process memory, taught by an expert, that decides when each transition begins; a continuous transition flow that passes authority between basic operations without breaking contact; and deterministic reuse of the result across specimens, poses, and geometries without retraining. Each element exists on its own. Task-frame basic operations \cite{bruyninckx1996specification}, process models as state sequences \cite{hovland1998hidden,konidaris2018skills}, tactile regime cues \cite{srinivasan1995tactile,howe1993dynamic}, structure--execution separation \cite{chen2026gap}, and, in our own earlier work, tactile memory for continuous blending within one process \cite{Karacan2026TactileMemory} are all known. This work combines all five and shows that the combination makes the taught completion evidence reusable across 16 specimens under a factory-level criterion. This combination embeds the manufacturing expert's craft, the sense of when an operation is complete, into the robot itself. It closes the loop between the expert and the deployed robot. A robot taught a process once ran it on new specimens without retraining. The taught completion event recurred on each specimen, and the recorded histories grouped by process. We hypothesize that this grouping holds for every specimen of a process, beyond those we tested. The next step is to test this hypothesis.

\section*{Materials and Methods}
\label{sec:methods}
\begin{figure}
\centering
\includegraphics[width=\textwidth,height=0.83\textheight,keepaspectratio]
{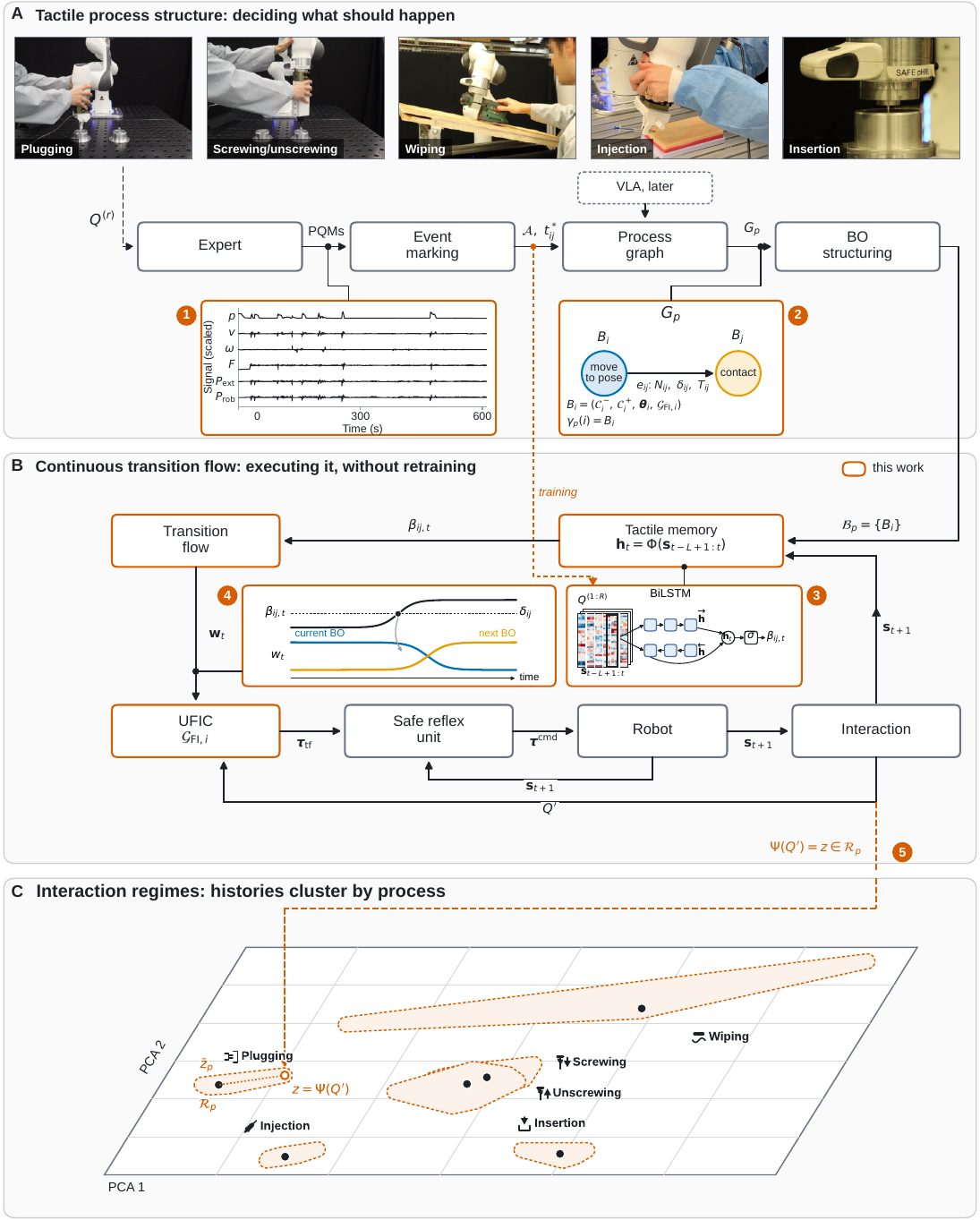}
\caption{\textbf{Construction of the Teachable Robot.} Orange outlines mark the contributions of this work. To build the tactile process structure (A), we annotate the demonstration $Q^{\mathrm{demo}}$ (1) with event times. From these we derive the process graph $G_p$ (2) and the BO set $\mathcal{B}_p$. The graph fixes which orderings are admissible, not when transitions happen. In the continuous transition flow (B), tactile process memory converts the recent interaction into boundary evidence $\beta_{ij,t}$ (3). Once its moving average $\bar{\beta}_{ij,t}$ exceeds the threshold $\delta_{ij}$, the authority weights $\bm{w}_t$ pass from the current BO to the next (4). All BOs act through the unified force--impedance controller (UFIC). Each execution maps into the region $\mathcal{R}_p$ of its process in principal-component space (C, 5).}
\label{fig:construction}
\end{figure}

\label{sec:method_overview}

\subsection*{Problem statement}
\label{sec:problem_statement}

A process $p$, plugging or screwing for example, is a class of contact-rich tasks. Its instances are the specimens $o\in\mathcal{O}_p$, which differ in geometry, material, tolerance, and surface condition. We assume that all specimens of a process share the physical events that end each phase (contact, feature found, seated, complete), whereas the time, position, and force at which these events occur differ from specimen to specimen. Given the process graph $G_p$ and demonstrations of its BOs, we want a process controller $\pi_p$ that executes every specimen of $p$ without retraining, recognizes on its own when the process is complete, and keeps the interaction with the passive environment. The process controller $\pi_p$ maps the measured interaction and its recent history to the commanded joint torque. It consists of the process graph $G_p$, the tactile process memory $\mathcal{M}_p$, and the controllers of the basic operations, and they remain the same among the specimens. Its performance is the factory-level success rate
\begin{align}
\mathcal{J}(\pi_p)
=
\mathbb{E}_{o\sim\mathcal{O}_p}
\left[
\mathbb{I}\left[\text{execution of } o \text{ meets the level-V criterion}\right]
\right] \in[0,1],
\label{eq:objective}
\end{align}
where $\mathbb{E}_{o\sim\mathcal{O}_p}[\cdot]$ is the expectation over specimens drawn from $\mathcal{O}_p$ and $\mathbb{I}[\cdot]$ the indicator function, one when the condition holds and zero otherwise. We report $\mathcal{J}$ together with throughput.

Each stage of the construction rests on one design choice, made against an alternative and tested by one result (Table~\ref{tab:design}).

\begin{table}
\centering
\small
\caption{\textbf{Design choices and the results that test them.}}
\label{tab:design}
\vspace{3pt}
\setlength{\tabcolsep}{3pt}
\renewcommand{\arraystretch}{1.2}
\begin{tabular}{@{}
>{\raggedright\arraybackslash}p{2.6cm}
>{\raggedright\arraybackslash}p{4.4cm}
>{\raggedright\arraybackslash}p{4.4cm}
>{\raggedright\arraybackslash}p{2.6cm}
@{}}
\toprule
\textbf{Stage} & \textbf{Choice} & \textbf{Reason over the alternative} & \textbf{Tested in}\\
\midrule
1. Measuring interaction & Record motion, wrench, power, and energy as one time series & Completion is a mechanical event; images record it only indirectly, so search and completion need no camera & Transfer; Process organization\\
2. Reusable basic operations & BOs defined by the constraint they act under; a graph fixes order, not timing & Timing varies with the specimen and order does not; a BO is taught once and reused wherever it appears & Transfer; Teaching time\\
3. Common interface & One force--impedance law for all BOs & Blending within one controller family keeps the interaction port passive across BO boundaries & Stage~5 analysis\\
4. Tactile process memory & Each BO learns to recognize its own completion & Position, force, or time thresholds set for one specimen do not mark the same event on another & Tactile process memory ablation\\
5. Transition flow & Authority passes continuously, with weights summing to one & Instant switching changes the commanded torque discontinuously while contact persists & Tactile process memory ablation\\
6. Process descriptor & Each execution is mapped to a descriptor of its interaction history & Tests whether interaction histories group by process & Process organization\\
\bottomrule
\end{tabular}
\end{table}

\begin{algorithm}
\caption{Memory-driven execution of process $p$}
\label{alg:runtime}
\begin{algorithmic}[1]
\Require process graph $G_p$, BO set $\mathcal{B}_p$ with tactile memory encoders and completion readouts, start BO $B_1$; $\bm{e}_1\in\mathbb{R}^{N_p}$ is the first unit vector
\State $i\gets 1$, $\bm{w}_t\gets\bm{e}_1$
\While{$B_i$ is not terminal or its completion is not confirmed}
  \State read interaction sample $\bm{s}_t$ and form the window $\bm{S}_t$ \Comment{Eq.~\ref{eq:state_history_window}}
  \State encode $\bm{h}_t$; boundary evidence for edges $(B_i,B_j)\in E_p$ \Comment{Eqs.~\ref{eq:tactile_memory_overview}, \ref{eq:boundary_probability}}
  \If{a boundary event $(B_i,B_j)$ is confirmed} \Comment{Eq.~\ref{eq:transition_event}}
    \State start the transition flow from $B_i$ to $B_j$; $i\gets j$ when it completes \Comment{Eqs.~\ref{eq:neighbor_weights}, \ref{eq:transition_completion}}
  \EndIf
  \State command $\bm{\tau}_{\mathrm{robot}}=\bm{J}^{\mathrm{T}}(\bm{f}_{\mathrm{tf}}+\bm{f}_{\mathrm{g}})+\bm{\tau}_{\mathrm{null}}$ \Comment{Eqs.~\ref{eq:commanded_torque}, \ref{eq:transition_flow_wrench}}
  \State record $\bm{s}_t$ in $Q^{(r)}$
\EndWhile
\State set the commanded torque to zero; map $Q^{(r)}$ to its descriptor $\bm{z}^{(r)}$ \Comment{Stage~6}
\end{algorithmic}
\end{algorithm}

\subsection*{Construction overview}

The Teachable Robot treats contact-rich manipulation as one continuous physical interaction, organized by a process structure that can be reused (Fig.~\ref{fig:construction}). It has five parts. Interaction channels record the interaction between robot and environment as a time series. A process graph of Basic Operations (BOs) organizes the manipulation. Tactile process memory estimates progress from the recent history. Transition-flow scheduling passes command authority between neighboring BOs. A unified force--impedance controller \cite{Schindlbeck2015,haddadin2024ijrr} executes every BO on the physical robot.

The construction has six stages. Stage~1 makes the physical interaction measurable. Stage~2 defines the basic operations on these measurements, and Stage~3 gives them one common controller. Stage~4 teaches each basic operation to recognize its own completion. Stage~5 executes a process as a continuous flow, and Stage~6 abstracts the recorded interaction into a process structure. Stages~1 and~3 are fixed once for the robot. Stages~2 and~4 belong to the basic operation: it is defined and taught once, and it carries its encoder and completion readout into every process that contains it. The process graph $G_p$, which orders the basic operations, is defined per process, as are Stages~5 and~6. A new process therefore reuses the basic operations in the library, and the expert only defines its graph $G_p$. A basic operation that is not yet in the library is added through Stages~2 to~4.
 
Let $p$ be a process and $r$ one execution of it. The full interaction history of execution $r$ is
\begin{align}
Q^{(r)}
=
\left\{
\bm{s}^{(r)}_{t}
\right\}_{t=1}^{T_r},
\label{eq:execution_record}
\end{align}
where $\bm{s}^{(r)}_{t}\in\mathbb{R}^{n_{\mathrm{c}}}$ is the interaction sample at time $t$, $n_{\mathrm{c}}$ the number of channels, and $T_r$ the number of samples. Every process records the same $n_{\mathrm{c}}=36$ channels (Stage~1). The index $t$ counts the samples of the \SI{1}{\kilo\hertz} stream; inside an integral, $t$ denotes the corresponding continuous time.
 
An expert demonstration $Q^{\mathrm{demo}}$ defines the reusable process representation
\begin{align}
\left(
\mathcal{B}_{p},
G_{p}
\right)
=
\mathcal{A}
\left(
Q^{\mathrm{demo}}
\right),
\label{eq:process_construction}
\end{align}
where $\mathcal{A}$ denotes the annotation and process-construction mapping, $\mathcal{B}_{p}$ is the set of BOs associated with process $p$, and $G_{p}$ fixes the admissible order of these BOs.
 
During execution, the recent physical interaction over a tactile process memory horizon of $L$ samples is represented by
\begin{align}
\bm{S}_{t}
=
\left[
\bm{s}_{t-L+1},
\ldots,
\bm{s}_{t}
\right],
\label{eq:state_history_window}
\end{align}
and encoded as
\begin{align}
\bm{h}_{t}
=
\Phi
\left(
\bm{S}_{t}
\right)
=
\Phi
\left(
\bm{s}_{t-L+1:t}
\right),
\label{eq:tactile_memory_overview}
\end{align}
where $\bm{S}_{t}\in\mathbb{R}^{36\times L}$ stacks the $L$ most recent interaction samples as columns and $\Phi$ denotes the temporal interaction encoder. The encoder is recurrent with hidden width $n_{\mathrm{h}}$, so $\bm{h}_{t}\in\mathbb{R}^{2n_{\mathrm{h}}}$ (Stage~4).
 
The transition-flow scheduler $\Sigma$ maps the current interaction and its tactile process memory encoding to command-authority weights, restricted to the transitions that the process structure admits
\begin{align}
\bm{w}_{t}
=
\Sigma
\left(
\bm{s}_{t},
\bm{h}_{t};
\mathcal{B}_{p},
G_{p}
\right),
\label{eq:transition_flow_unification}
\end{align}
with
\begin{align}
\bm{w}_{t}
=
\left[
w_{1}(t),
\ldots,
w_{N_p}(t)
\right]^{\mathrm{T}},
\label{eq:transition_weight_vector}
\end{align}
where $N_p$ is the number of BOs of process $p$. The vector $\bm{w}_t\in[0,1]^{N_p}$ holds one command-authority weight $w_{k,t}$ per BO. The weights sum to one and are nonzero only for the BOs in the current transition. Eq.~\ref{eq:transition_flow_unification} is the tactile flow law $\bm{w}(t)=\Sigma(\bm{y}(t);G_p,\mathcal{M}_p)$. The interaction $\bm{y}(t)$ consists of the interaction sample $\bm{s}_t$ and the memory state $\bm{h}_t$ (Eq.~\ref{eq:tactile_memory_overview}). The tactile process memory $\mathcal{M}_p=\{(\Phi_i,\bm{\theta}^{\mathrm{ro}}_{ij},b_{ij})\}$ consists of the encoders and completion readouts that the BOs in $\mathcal{B}_p$ carry.
 
The interaction history of an execution is recorded independently of the scheduler. A completed execution is mapped to its process descriptor,
\begin{align}
\bm{z}^{(r)}
=
\Psi
\left(
Q^{(r)}
\right),
\label{eq:process_descriptor}
\end{align}
where $\Psi$ denotes the transformation from the continuous interaction history to the tactile process descriptor $\bm{z}^{(r)}\in\mathbb{R}^{2}$. The descriptor gives the coordinates of the execution in the principal-component plane of its process (Stage~6).

\subsection*{Robot--environment model and assumptions}
\label{sec:problem_formulation}
 
Let the manipulator have configuration $\bm{q}\in\mathbb{R}^{n}$ and rigid-body dynamics
\begin{align}
\bm{M}
\left(
\bm{q}
\right)
\ddot{\bm{q}}
+
\bm{C}
\left(
\bm{q},
\dot{\bm{q}}
\right)
\dot{\bm{q}}
+
\bm{g}
\left(
\bm{q}
\right)
=
\bm{\tau}_\mathrm{robot}
+
\bm{J}^{\mathrm{T}}
\left(
\bm{q}
\right)
\bm{f}_{\mathrm{ext}},
\label{eq:joint_dynamics}
\end{align}
where $n=7$ for the manipulator used here, $\bm{M}(\bm{q})\in\mathbb{R}^{n\times n}$ is the joint-space inertia matrix, $\bm{C}(\bm{q},\dot{\bm{q}})\in\mathbb{R}^{n\times n}$ the Coriolis and centrifugal matrix, and $\bm{g}(\bm{q})\in\mathbb{R}^{n}$ the gravity torque. The vector $\bm{\tau}_\mathrm{robot}\in\mathbb{R}^{n}$ is the commanded joint torque, $\bm{J}(\bm{q})\in\mathbb{R}^{6\times n}$ the end-effector Jacobian, and $\bm{f}_{\mathrm{ext}}\in\mathbb{R}^{6}$ the wrench applied by the environment. The Cartesian robot dynamics becomes
\begin{align}
\bm{M}_{\mathrm{C}}(\bm{q})
\ddot{\bm{x}}
+
\bm{C}_{\mathrm{C}}(\bm{q},\dot{\bm{q}})
\dot{\bm{x}}
+
\bm{f}_{\mathrm{g}}
=
\bm{f}_{\mathrm{robot}}
+
\bm{f}_{\mathrm{ext}},
\label{eq:cartesian_dynamics}
\end{align}
where $\bm{x}\in\mathbb{R}^{6}$ is the end-effector pose, $\dot{\bm{x}}\in\mathbb{R}^{6}$ is the twist,  $\bm{M}_{\mathrm{C}}(\bm{q})$, $\bm{C}_{\mathrm{C}}(\bm{q},\dot{\bm{q}})\in\mathbb{R}^{6\times6}$ are the Cartesian inertia and Coriolis matrices, $\bm{f}_{\mathrm{g}}\in\mathbb{R}^{6}$ is the gravity wrench, $\bm{f}_{\mathrm{robot}}\in\mathbb{R}^{6}$ is the wrench applied by the robot, and $\dot{\bm{M}}_{\mathrm{C}}-2\bm{C}_{\mathrm{C}}$ is skew-symmetric. All Cartesian quantities, $\bm{x}$, $\dot{\bm{x}}$, $\bm{f}_{\mathrm{ext}}$, $\bm{f}_{\mathrm{robot}}$, and the controller wrenches of Stage~3, are expressed in the robot base frame, and $\bm{J}(\bm{q})$ is the geometric Jacobian in that frame. The robot wrench compensates gravity and adds the control wrench $\bm{f}_{\mathrm{ctrl}}\in\mathbb{R}^{6}$ of the unified force-impedance controller
\begin{align}
\bm{f}_{\mathrm{robot}}
=
\bm{f}_{\mathrm{ctrl}}
+
\bm{f}_{\mathrm{g}}.
\label{eq:robot_wrench}
\end{align}
 
A contact-rich process is a finite sequence of interaction regimes whose boundaries are set by physical events, not by elapsed time. These boundaries are not known in advance. The instantaneous state alone does not identify them reliably, since the same pose and wrench occur at different points of a process. The construction therefore provides four things: a set of basic operations that can be reused across processes, a rule for deciding when a basic operation has physically completed, a way of handing command authority from one basic operation to the next without interrupting contact, and an energy tank that accounts for the power that reference changes, stiffness changes, and transitions inject.
 
The analysis rests on the following assumptions.
 
\begin{assumption}[Torque-controlled, gravity-compensated manipulator]
\label{as:plant}
The robot accepts joint-torque commands at a fixed rate, gravity is compensated, and $\bm{f}_{\mathrm{ext}}$ is available as an estimate from joint-torque measurement. The robot is operated in a singularity-free subset of the workspace.
\end{assumption}
 
\begin{assumption}[Passive environment]
\label{as:environment}
The environment is passive with respect to the port
$\left(\dot{\bm{x}},-\bm{f}_{\mathrm{ext}}\right)$: it stores or dissipates the energy supplied to it and does not generate energy. This admits rigid, elastic, and frictional contact, and excludes actuated environments.
\end{assumption}
 
\begin{assumption}[Bounded, piecewise-continuous references]
\label{as:references}
For the passivity model, the references and gains are bounded and piecewise differentiable, with the stiffness $\bm{K}_{\mathrm{C},i}\in\mathbb{R}^{6\times6}$, $\bm{K}_{\mathrm{C},i}\succeq0$, and damping $\bm{D}_{\mathrm{C},i}\in\mathbb{R}^{6\times6}$, $\bm{D}_{\mathrm{C},i}\succ0$, of BO $B_i$. Finite updates of reference, stiffness, and transition weights are admitted only when their storage increments are covered by the energy account in S5.
\end{assumption}
 
\begin{assumption}[Structurally admissible process]
\label{as:graph}
Each BO has an admissible successor or a terminal completion condition. The wiping graph permits repeated transitions between alignment and path motion.
\end{assumption}
 
\begin{assumption}[Event observability]
\label{as:observability}
For each admissible transition, completion is reflected in the recent evolution of the measured interaction stream over a horizon of at most $L$ samples. This is an assumption of sensor sufficiency. Where it fails, no readout of the window recovers the event.
\end{assumption}
 
Assumptions~\ref{as:plant}--\ref{as:references} are the standard premises of impedance-controlled interaction, and Assumption~\ref{as:graph} is a property of the process graph. Assumption~\ref{as:observability} is empirical, so the experiments test it.
 
A controller reads a wrench every millisecond, and the wrench alone does not tell it whether the tool approaches a surface, searches for a feature, or is already engaged. Stages~2, 4, and~5 supply that knowledge. Since the interaction channels record motion, wrench, power, and energy continuously through basic operations and transitions, the execution record keeps how the physical interaction developed as well as what the robot did. Every basic operation returns a joint-torque command through the same force--impedance interface. Neighboring basic operations can therefore be evaluated together and their outputs blended, so one regime passes into the next without breaking contact.

\subsection*{Stage 1: Measuring physical interaction}
\label{sec:stage_measurement}
 
Every later stage reads the same measured stream. A basic operation is defined by the physical constraints it acts under, the recent history tells the robot how far it has come, and recorded executions reveal the process structure. All three need the interaction between robot and environment as one continuous time series, measured as it happens and not reconstructed later from controller state. Stage~1 fixes what is measured, at what rate, and in which frame. No later stage changes this.
 
\subsubsection*{Physical interaction time series}
\label{sec:pqm}
 
Process quality metrics (PQMs) rate how well a process is performed, for example whether a plug is fully seated \cite{kirschner2025}. They are defined at the level of the process, and most of them are hard to formalize as functions of quantities a robot can measure. A manufacturing expert does not state them as equations either, but recognizes by feel when an operation has succeeded. We therefore take the expert's sense of success as the measurement of the PQM and the robot's own signals as its surrogate. The robot records its pose, twist, contact wrench, and joint torques, together with model-based quantities such as kinetic energy, potential energy, and power. The expert marks in these recordings where each basic operation has succeeded, and the tactile process memory learns to recognize this judgment from the surrogate signals (Stage~4). The process flow thus reaches the PQM through the expert's sense of success, without an explicit mathematical form of the PQM. Every process records the same 36-channel interaction sample, in the order
\begin{align}
\bm{s}_t
=
\big[
\bm{p},
\bm{\eta},
\bm{v},
\bm{\omega},
\bm{f}^{K},
\bm{\mu}^{K},
P_{\mathrm{react}},
P_{\mathrm{ext}},
P_{\mathrm{robot}},
\bm{\tau}^{\mathrm{meas}},
E_{\mathrm{KE}},
E_{\mathrm{PE}},
\dot{E}_{\mathrm{PE}},
\bm{\epsilon}^{\mathrm{task}},
\|\bm{\epsilon}^{\mathrm{task}}\|_2
\big]
\in
\mathbb{R}^{36},
\label{eq:interaction_state}
\end{align}
where \(\bm{p}\in\mathbb{R}^{3}\) is the Cartesian position, \(\bm{\eta}\in\mathbb{R}^{4}\) the orientation unit quaternion, and \(\bm{v},\bm{\omega}\in\mathbb{R}^{3}\) the linear and angular parts of the base-frame twist \(\dot{\bm{x}}=[\bm{v};\bm{\omega}]\). The vectors \(\bm{f}^{K},\bm{\mu}^{K}\in\mathbb{R}^{3}\) are the force and moment in the tool frame $K$, estimated by the robot. Stacked, they form the external wrench $\bm{f}^{K}_{\mathrm{ext}}=[\bm{f}^{K};\bm{\mu}^{K}]\in\mathbb{R}^{6}$ in the tool frame, and $\bm{f}_{\mathrm{ext}}$ is the same wrench in the base frame. The scalars \(P_{\mathrm{react}}\), \(P_{\mathrm{ext}}\), and \(P_{\mathrm{robot}}\) are the interaction, external, and robot-side powers. The vector \(\bm{\tau}^{\mathrm{meas}}\in\mathbb{R}^{n}\) is the measured joint torque. The scalars \(E_{\mathrm{KE}}\), \(E_{\mathrm{PE}}\), and \(\dot{E}_{\mathrm{PE}}\) are the kinetic energy, the gravitational potential energy of the tool, and its rate. The vector \(\bm{\epsilon}^{\mathrm{task}}\in\mathbb{R}^{3}\) is the task-relative position error, followed by its norm. In unscrewing and in surface finishing processes such as wiping, the release of the tool shows as a sign change in the energy balance rather than in any single force or motion channel; the external and robot-side powers carry this balance.
 
This vector is recorded at \SI{1}{\kilo\hertz}, together with the joint positions and velocities, the commanded torques, the process state, the transition weights, and the boundary evidence of every admissible transition.
 
The force reaction power $P_{\mathrm{react}}$ is the reaction power to the environment. It is computed online from the desired twist and the external wrench
\begin{align}
P_{\mathrm{react}}
=\dot{\bm{x}}_{d}^{\mathrm{T}}
\bm{f}_{\mathrm{ext}},
\label{eq:interaction_power}
\end{align}
where \(\dot{\bm{x}}_{d}\in\mathbb{R}^{6}\) is the desired twist, the weighted sum $\dot{\bm{x}}_{d}=\sum_k w_{k,t}\,\dot{\bm{x}}_{d,k}$ of the BO references of Stage~3 with the weights of Stage~5, which equals the reference of the active BO outside transitions. The robot kinetic energy $E_{\mathrm{KE}}$ is 
\begin{align}
E_{\mathrm{KE}}
&=
\frac{1}{2} \dot{\bm{x}}^{\mathrm{T}} \bm{M}_{\mathrm{C}}(\bm{q}) \dot{\bm{x}}.
\label{eq:kinetic_energy}
\end{align}
It is the kinetic energy of the arm and tool associated with the motion of the tool frame, and it measures the effort of the robot.

The gravitational potential energy of the tool attached at the end effector $E_{\mathrm{PE}}$ is
\begin{align}
E_{\mathrm{PE}}
&=-m_{\mathrm{tool}}\,\bm{g}_{0}^{\mathrm{T}}\bm{p},
\label{eq:process_energy_channels}
\end{align}
where $m_{\mathrm{tool}}$ is the tool mass, $\bm{p}$ the tool position of Eq.~\ref{eq:interaction_state}, and $\bm{g}_{0}\in\mathbb{R}^{3}$ the gravitational acceleration, so that $\dot{E}_{\mathrm{PE}}=-m_{\mathrm{tool}}\,\bm{g}_{0}^{\mathrm{T}}\bm{v}$. It is the potential energy of the tool alone, since the controller compensates the gravity of the arm, and it reflects the height of the tool relative to the workpiece. The linear acceleration magnitude is
\begin{align}
\dot{v}_{\mathrm{lin}}
=
\left\|
\dot{\bm{v}}
\right\|_2.
\label{eq:acceleration_magnitude}
\end{align}
The acceleration magnitude is not recorded. Stage~6 obtains it offline by differentiating \(\bm{v}\), so it enters the descriptor but not the online scheduler.
The external power $P_{\mathrm{ext}}$ is the external wrench times twist, and the robot-side power $P_{\mathrm{robot}}$ is the commanded joint torque $\bm{\tau}_{\mathrm{robot}}$ times the joint velocity $\dot{\bm{q}}$
\begin{align}
P_{\mathrm{ext}}&=\dot{\bm{x}}^{\mathrm{T}}\bm{f}_{\mathrm{ext}},
&
P_{\mathrm{robot}}&=\dot{\bm{q}}^{\mathrm{T}}\bm{\tau}_{\mathrm{robot}}.
\label{eq:diagnostic_power}
\end{align}
 
\subsection*{Stage 2: Defining reusable basic operations}
\label{sec:stage_vocabulary}
 
A basic operation can be reused only if it is defined by the physical constraint it acts under, not by the object it acts on. \emph{Establish contact} is the same basic operation on a screw head and on a vein phantom. The bolt size is a parameter, not a basic operation. Stage~2 therefore defines each BO by its entry and completion conditions, its force--motion policy, and its tool-frame constraints. It defines the process graph as the admissible order of these BOs. The graph says which orders are physically possible, not when a transition happens. Fixing transition times here would tie the BOs to one object, so Stages~4 and~5 decide the timing.

\subsubsection*{Process graphs and Basic Operations}
\label{sec:process_representation}
 
The process graph fixes the order of a manipulation's interaction regimes, not the times at which they switch. For process $p$,
\begin{align}
G_{p}
=
\left(
V_{p},
E_{p}
\right),
\qquad
V_{p}
=
\left\{
B_{1},
\ldots,
B_{N_p}
\right\},
\qquad
E_{p}
\subseteq
V_{p}\times V_{p}.
\label{eq:process_graph}
\end{align}
 
Each $B_i\in V_p$ is a BO, and each directed edge $(B_i,B_j)\in E_p$ is an admissible transition from $B_i$ to $B_j$. The process structure is the BO set, the graph, and the completion evidence of each edge; together they say which regime may follow the current one.
 
We define a BO as
\begin{align}
B_{i}
=
\left(
\mathcal{C}_{i}^{-},
\mathcal{C}_{i}^{+},
\bm{\theta}_{i},
\mathcal{G}_{\mathrm{FI},i}
\right),
\label{eq:BO_contract}
\end{align}
where $\mathcal{C}_{i}^{-}$ contains admissible entry conditions, $\mathcal{C}_{i}^{+}$ contains physical completion conditions, $\bm{\theta}_{i}$ specifies the desired force--motion behavior, and $\mathcal{G}_{\mathrm{FI},i}$ denotes the unified force--impedance realization of BO $B_i$. This definition makes a basic operation a module. It states what the rest of the system needs to use the basic operation: when it may be entered, when it has finished, which force--motion behavior it asks for, and through which control law it acts. It says nothing about the process the basic operation appears in. A basic operation can therefore sit in several graphs unchanged. The library grows with the number of physical regimes, not with the number of processes. A graph can be rearranged, extended, or cut without touching its BOs, as no BO refers to the one before or after it.
 
We parameterize the BO policy as
\begin{align}
\bm{\theta}_{i}
=
\left(
\bm{x}_{d,i},
\bm{k}_{\mathrm{cmd},i},
\bm{f}_{d,i}
\right),
\label{eq:BO_policy}
\end{align}
where $\bm{x}_{d,i}\in\mathbb{R}^{6}$ is the desired Cartesian pose, $\bm{k}_{\mathrm{cmd},i}\in\mathbb{R}^{6}_{\geq0}$ contains the six stiffness entries supplied to the Cartesian impedance controller, and $\bm{f}_{d,i}\in\mathbb{R}^{6}$ is the desired interaction wrench.
 
BO $B_i$ generates the desired joint-torque command $\bm{\tau}_{B_i}\in\mathbb{R}^{n}$
\begin{align}
\bm{\tau}_{B_i}
=
\mathcal{G}_{\mathrm{FI},i}
\left(
\bm{s}_{t},
\bm{q},\dot{\bm{q}},
\bm{\theta}_{i}
\right).
\label{eq:BO_output}
\end{align}
 
The BO library holds the reusable regimes: approach a rough target, establish contact, find the feature the task needs, produce the task-specific interaction, and retract. The search BOs find sockets, holes, screw heads, and local surface features; the critical-phase BOs are plugging, insertion, screwing, unscrewing, injection, and wiping.
 
A process is assembled by giving these BOs the task-frame constraints, force references, stiffness settings, local adaptation rules, and completion evidence that the physical goal requires. The endpoint-directed processes set target poses, stiffness entries, and local wrench references for search and engagement. Wiping uses contact moments to reorient the tool during alignment and camera observations to update the planner's target and stain map. Every BO acts through the energy-regulated impedance and force controller of Stage~3 and S5 \cite{Karacan2022,Karacan2023,Karacan2023CDC,Karacan2024Programming,Karacan2024VisuoTactile}.
 
Tactile process memory decides when a regime has ended, by reading the recent interaction history and producing the boundary evidence of each edge. Once a boundary event is confirmed, the transition flow blends the outgoing and incoming BO commands inside one uninterrupted interaction history \cite{Karacan2026TactileMemory}.
 
The \emph{tactile process structure} is defined after execution, from how the descriptors \(\{\bm{z}^{(r)}\}\) produced by \(\Psi\) group in descriptor space. It is a structure found in the measured histories, not a copy of \(G_p\). Process labels, BO identities, scheduler states, transition weights, detector outputs, and success annotations are removed before clustering.

\subsubsection*{Realization template for Basic Operations}
\label{sec:BO_template}
 
In this study, every BO is built from the same two generators and one stiffness vector, which act on the common controller of Stage~3; BOs differ only in how they set them. For BO $B_i$ these are a motion generator, a wrench generator, and the stiffness vector $\bm{k}_{\mathrm{cmd},i}$ of Eq.~\ref{eq:BO_policy}
\begin{align}
\bm{x}_{d,i}
&=
\Gamma_{i}
\left(
\bm{s}_{t},
t-t_{i}^{0}
\right),
&
\bm{f}^{K}_{d,i}
&=
\Lambda_{i}
\left(
\bm{s}_{t},
t-t_{i}^{0}
\right),
\label{eq:BO_generators}
\end{align}
where $\Gamma_{i}$ and $\Lambda_{i}$ return the pose reference $\bm{x}_{d,i}$ and the tool-frame wrench reference $\bm{f}^{K}_{d,i}$, whose base-frame image $\bm{f}_{d,i}$ enters Eq.~\ref{eq:force_law}, and $t_{i}^{0}$ is the activation time of $B_i$. The policy $\bm{\theta}_i$ of Eq.~\ref{eq:BO_policy} collects the two generator outputs and the stiffness vector.
 
The stiffness vector sets the stiff and compliant direction-dependent behavior; the wrench reference acts along the directions with zero stiffness, and such a direction can still be damped. The motion generator sets or refreshes the reference: approach interpolates between poses, plugging holds its engagement reference, and screwing, unscrewing, and injection take the reference from the measured pose at every control step.

A BO is defined by what it does to the physical interaction, not by the robot that performs it. Its content is a motion reference, a wrench reference, the directions in which it is stiff, and the physical event that ends it. None of these depends on the kinematics or dynamics of a particular robot. Only their realization is robot-specific. Here a unified force--impedance controller executes them on a torque-controlled Franka Research Robot, the de facto standard platform in robotics research \cite{haddadin2024franka}. Other realizations are possible. A position-controlled robot with a wrist force--torque sensor could realize the same BOs through admittance control. A learned policy or a motion primitive could replace the interpolating motion generator. A tactile skin could replace the wrench at the tool as the input of the detector. In each case the BO, its completion event, and its place in the process graph stay the same.

Each BO has a detector trained on its demonstrations, whose boundary evidence says that the contact interaction is complete. The detector reads the recent interaction history and estimates whether the taught event has occurred (Eq.~\ref{eq:boundary_probability}). A physical guard restricts when this evidence may be accepted
\begin{align}
\mathcal{C}_{ij}^{+}
:
\quad
\underbrace{
\max_{t'\leq t}
\mathcal{P}_{i}
\left(
\bm{s}_{t'}
\right)
\geq
\gamma_{i}
}_{\text{confirmed physical precondition}}
\;\wedge\;
\underbrace{
\bar{\beta}_{ij,t}
\geq
\delta_{ij}
}_{\text{trained boundary evidence}},
\label{eq:BO_completion_gated}
\end{align}
where $\mathcal{P}_i$ is a scalar guard function of the interaction sample and $\gamma_i$ its scalar threshold. The evidence $\bar\beta_{ij,t}\in(0,1)$ is the trained detector's averaged boundary evidence for the transition from $B_i$ to $B_j$ (Eq.~\ref{eq:smoothed_boundary}, Stage~4), and $\delta_{ij}\in(0,1)$ its acceptance level. Once accepted, the event is confirmed and the handover is scheduled. The completion set of $B_i$ collects these conditions over its outgoing edges, $\mathcal{C}_{i}^{+}=\{\mathcal{C}_{ij}^{+}:(B_i,B_j)\in E_p\}$. For the kinematic BOs approach and retract, the condition is the physical guard alone (S6.1, S6.8).

\subsubsection*{Shared phase structure}

The five endpoint-directed processes share one phase sequence: approach, establish contact, search or align, critical phase, retract, and then the commanded torque is set to zero. A phase lasts until its exit condition holds, and each accepted exit starts a torque blend into the next phase (Stage~5). The processes differ in what happens inside each phase and in the evidence that ends it. Exit evidence is of two kinds: kinematic (arrival within the approach tolerance, completed retraction travel) and taught tactile events (contact, feature found, seated, critical phase complete; Stage~4). The feature-found event has a physical basis in the potential energy of the tool. Under axial preload, a successful search ends when the tool drops into the feature, so the rate of change of the potential energy of Eq.~\ref{eq:process_energy_channels} peaks at that moment. This rate is one channel of the interaction sample (Stage~1). The search detector reads it together with the force and moment history, so every search exits on the trained evidence of Eq.~\ref{eq:BO_completion_gated} and no single-channel threshold ends a phase. In screwing and unscrewing the arm holds the axial engagement while the tool turns the spindle, started by the push-to-trigger switch at the \SI{35}{\newton} axial push. In injection the same axial engagement advances the needle.

\subsubsection*{Stain-guided wiping} 
Wiping combines tactile execution with a camera that sees the stains. The camera, calibrated to the robot base, estimates the local surface normal and curvature and detects stains on a grid of cells over the surface. Each cell holds a stain belief with intensity, confidence, area, and number of cleaning passes. Follow contour aligns the tool with the surface through force and moment feedback. Follow path executes the planner's action, a circular cleaning motion in the current cell or a move toward another cell. The two BOs alternate whenever the surface orientation changes. The planner cleans an active stain in the current cell first, otherwise moves toward the highest-ranked stain, otherwise continues the coverage. After each cleaning motion the effect is estimated from contact force and duration, and the belief is updated. A stain that reaches its attempt limit is set aside with its belief kept. It is taken up again if the camera sees it again. Wiping ends when the coverage threshold is met and no stain belief is above the cleanliness threshold. A visited cell does not count as clean by itself (S6.9).

Each process is a BO sequence, a task-producing constraint, and an execution mechanism (Table~\ref{tab:process_composition}). S6 gives the generators and their parameters.
\begin{table}[p]
\centering
\caption{\textbf{Process graph composition in the Teachable Robot.}}
\label{tab:process_composition}
\scriptsize
 
\begin{tabular}{
>{\raggedright\arraybackslash}p{0.16\linewidth}
>{\raggedright\arraybackslash}p{0.34\linewidth}
>{\raggedright\arraybackslash}p{0.22\linewidth}
>{\raggedright\arraybackslash}p{0.18\linewidth}
}
\toprule
\textbf{Process} &
\textbf{Nominal BO sequence} &
\textbf{Task-producing constraint} &
\textbf{Execution mechanism}
\\
\midrule

Plugging &
Go to pose; establish contact; find socket; plug; retract &
Axial insertion with constrained lateral motion and monitored seating force &
tactile process memory transition evidence and continuous command blending
\\
\midrule
Insertion &
Go to pose; establish contact; find hole; insert; retract &
Axial force with quantized lateral and moment excitation and zero stiffness &
Spiral search, tactile boundary evidence, and torque blending
\\
\midrule
Screwing &
Go to pose; establish contact; find screw; screw; retract &
Robot axial engagement with a \SI{35}{\newton} force reference; rotation by the tool spindle &
Directed force search, tactile boundary evidence, and torque blending
\\
\midrule
Unscrewing &
Go to pose; establish contact; find screw; unscrew; retract &
Robot axial engagement with force ramped toward \SI{35}{\newton}; reverse rotation by the tool spindle &
Directed force search, tactile boundary evidence, and torque blending
\\
\midrule
Injection &
Go to pose; establish contact; localize target; inject; retract &
Robot axial engagement with force ramped toward \SI{3}{\newton}; the arm advances the needle &
Directed target alignment, tactile boundary evidence, and torque blending
\\
\midrule
Wiping &
Go to pose; establish contact; alternate follow contour and follow path; finish at planner completion &
Tangential path motion with regulated normal force and path-relative repeatability &
Stain-belief grid planning, tactile alignment, and completion on coverage and cleanliness
\\
\bottomrule
\end{tabular}
\end{table}
\subsection*{Stage 3: A common physical execution interface}
\label{sec:ufic_execution}

Each BO sends a pose reference, a stiffness vector, and a desired wrench to one unified force--impedance controller. The controller runs at \SI{1}{\kilo\hertz} on the measured pose, the joint velocity, the external wrench, the Jacobian, and the joint inertia. The control wrench of BO $B_i$ is the sum of an impedance wrench and a force-control wrench
\begin{align}
\bm{f}_{\mathrm{ctrl},i}
=
\bm{f}_{\mathrm{imp},i}
+
a_{i}\kappa_{\mathrm{tank}}
\bm{f}_{\mathrm{frc},i},
\label{eq:ufic_BO_wrench}
\end{align}
where $\bm{f}_{\mathrm{imp},i},\bm{f}_{\mathrm{frc},i}\in\mathbb{R}^{6}$ are the impedance and force-control wrenches, $a_{i}\in[0,1]$ is the force contribution set by the BO, and $\kappa_{\mathrm{tank}}\in\{0,1\}$ is the tank gate of the energy-regulated model below, which is 1 while the energy tank is above its lower limit. Contact BOs use $a_i=1$; free-motion and contact-advance phases set $a_i=0$. The BO torque of Eq.~\ref{eq:BO_output} is $\bm{\tau}_{B_i}=\bm{J}^{\mathrm{T}}\bm{f}_{\mathrm{ctrl},i}$. Force control and impedance act on different axes. Along a force-controlled axis the stiffness entry is zero, and along a stiff axis the desired wrench is zero (S4).

The impedance wrench tracks the pose reference $\bm{x}_{d,i}$ of the BO
\begin{align}
\bm{f}_{\mathrm{imp},i}
=
\bm{K}_{\mathrm{C},i}
\widetilde{\bm{x}}_{i}
+
\bm{D}_{\mathrm{C},i}
\dot{\widetilde{\bm{x}}}_{i}
+
\bm{M}_{\mathrm{C}}
\ddot{\bm{x}}_{d,i}
+
\bm{C}_{\mathrm{C}}
\dot{\bm{x}}_{d,i},
\qquad
\widetilde{\bm{x}}_{i}
=
\bm{x}_{d,i}
-
\bm{x},
\qquad
{\dot{\widetilde{\bm{x}}}_{i}
=
\dot{\bm{x}}_{d,i}
-
\dot{\bm{x}}},
\label{eq:impedance_law}
\end{align}
where $\widetilde{\bm{x}}_{i}\in\mathbb{R}^{6}$ is the pose error, $\bm{K}_{\mathrm{C},i},\bm{D}_{\mathrm{C},i}$ are the stiffness and damping matrices of Assumption~\ref{as:references}, and $\dot{\bm{x}}_{d,i},\ddot{\bm{x}}_{d,i}\in\mathbb{R}^{6}$ are the desired velocity and acceleration. The damping matrix is set from the stiffness and the damping ratios supplied by the BO. The force-control wrench regulates the external wrench to the desired wrench $\bm{f}_{d,i}$ of Eq.~\ref{eq:BO_policy} with a feedforward term and proportional-integral feedback
\begin{align}
\bm{f}_{\mathrm{frc},i}
=
\bm{f}_{d,i}
+
\bm{K}_{p}
\widetilde{\bm{f}}_{\mathrm{ext},i}
+
\bm{K}_{I}
\int_{0}^{t}
\widetilde{\bm{f}}_{\mathrm{ext},i}(t')\,\mathrm{d}t',
\qquad
\widetilde{\bm{f}}_{\mathrm{ext},i}
=
\bm{f}_{d,i}
-
\bm{f}_{\mathrm{ext}},
\label{eq:force_law}
\end{align}
where $\widetilde{\bm{f}}_{\mathrm{ext},i}\in\mathbb{R}^{6}$ is the wrench error and $\bm{K}_{p},\bm{K}_{I}\in\mathbb{R}^{6\times6}$ are diagonal proportional and integral gain matrices. The law is bounded by wrench magnitude and rate limits, displacement limits, and joint-torque limits (S5).

The stiffness matrix $\bm{K}_{\mathrm{C},i}$ supplied by a BO is the diagonal matrix of its stiffness vector
\begin{align}
\bm{K}_{\mathrm{C},i}
=\operatorname{diag}(\bm{k}_{\mathrm{cmd},i}).
\label{eq:BO_stiffness_main}
\end{align}

Approach follows a quintic pose reference, and Establish contact advances that reference until the contact detector gives admissible evidence. Find hole and find socket run different spirals: insertion holds a constant normal force on a spiral in the base frame, and plugging runs a spiral in the tool orientation with a modulated normal force and moment feedback. Screw-head search and injection target alignment push with a bounded lateral force toward the target. The critical phase then applies the wrench of its process: an oscillating wrench for insertion, an axial force that drops when a moment appears for plugging, and an axial engagement force for screwing, unscrewing, and injection (references and parameters in S6).

Wiping alternates between alignment in place and lateral motion from the planner. During alignment the robot holds its position, takes the orientation reference from the measured orientation, and sets the tilt stiffness to zero, so that the contact moments turn the tool onto the surface. The detector of follow contour confirms from the tactile stream when the tool is aligned. During path motion the same detector reports a lost alignment and calls for a new one.

During a transition the scheduler blends the torques of the two neighboring BOs through this common interface, while each BO keeps its own reference generator, controller state, and completion condition.

\subsubsection*{Energy-regulated model and conditional passivity}
\label{sec:ufic_stability}
 
The robot wrench of Eq.~\ref{eq:robot_wrench} is commanded as joint torque through the Jacobian, with a secondary command projected into the null space,
\begin{align}
\bm{\tau}_{\mathrm{robot}}
=
\bm{J}^{\mathrm{T}}(\bm{q})
\bm{f}_{\mathrm{robot}}
+
{\bm{\tau}_{\mathrm{null}}},
\qquad
{\bm{\tau}_{\mathrm{null}}=\bm{N}\bm{\tau}_{0},
\qquad
\bm{N}=\bm{I}-\bm{J}^{\mathrm{T}}\bar{\bm{J}}^{\mathrm{T}},
\qquad
\bar{\bm{J}}^{\mathrm{T}}=\bm{M}_{\mathrm{C}}\bm{J}\bm{M}^{-1}},
\label{eq:commanded_torque}
\end{align}
where $\bm{\tau}_{\mathrm{null}}\in\mathbb{R}^{n}$ is the null-space torque, $\bm{N}\in\mathbb{R}^{n\times n}$ the null-space projector, $\bm{I}\in\mathbb{R}^{n\times n}$ the identity matrix, $\bar{\bm{J}}=\bm{M}^{-1}\bm{J}^{\mathrm{T}}\bm{M}_{\mathrm{C}}\in\mathbb{R}^{n\times6}$ the dynamically consistent generalized inverse of $\bm{J}$ \cite{khatib1987operational}, and $\bm{\tau}_{0}\in\mathbb{R}^{n}$ the secondary joint command. The projector satisfies $\bm{J}\bm{M}^{-1}\bm{N}=\bm{0}$, so the null-space torque produces no acceleration of the end effector. The secondary command holds the joints near a rest configuration, $\bm{\tau}_{0}=-\bm{K}_{0}(\bm{q}-\bm{q}_{0})-\bm{D}_{0}\dot{\bm{q}}$, with $\bm{K}_{0},\bm{D}_{0}\in\mathbb{R}^{n\times n}$ diagonal and positive definite and $\bm{q}_{0}\in\mathbb{R}^{n}$ the rest configuration. This command dissipates energy in the null space and does not enter Eq.~\ref{eq:cartesian_dynamics}. The control wrench is the transition-flow wrench $\bm{f}_{\mathrm{ctrl}}=\bm{f}_{\mathrm{tf}}$ of Stage~5, which equals $\bm{f}_{\mathrm{ctrl},i}$ while $B_i$ alone is active. Inserting Eq.~\ref{eq:robot_wrench} into Eq.~\ref{eq:cartesian_dynamics} cancels gravity, and the closed loop under BO $B_i$ is
\begin{align}
\bm{M}_{\mathrm{C}}(\bm{q})
\ddot{\bm{x}}
+
\bm{C}_{\mathrm{C}}(\bm{q},\dot{\bm{q}})
\dot{\bm{x}}
-
\bm{f}_{\mathrm{ctrl},i}
-
\bm{f}_{\mathrm{ext}}
=
\bm{0},
\label{eq:closed_loop}
\end{align}
with $\bm{f}_{\mathrm{ctrl},i}$ given by Eqs.~\ref{eq:ufic_BO_wrench}--\ref{eq:force_law}. With the impedance law inserted, this is a second-order impedance around the reference $\bm{x}_{d,i}$, driven by the force command and the environment. Three terms in this loop can inject energy: a changing stiffness ($\dot{\bm{K}}_{\mathrm{C},i}\neq\bm{0}$), the gated force command ($a_i\kappa_{\mathrm{tank}}\bm{f}_{\mathrm{frc},i}$), and a moving reference ($\dot{\bm{x}}_{d,i}\neq\bm{0}$, with the feedforward terms of Eq.~\ref{eq:impedance_law}). None of them has a fixed sign, so the elastic energy of a fixed-reference impedance is not enough to show passivity. The energy tank closes this gap. We follow the tank construction of \cite{haddadin2024ijrr} with one tank for the force and the impedance port, and add the stiffness-variation term. Let $E_{\mathrm{tank}}\geq0$ be the tank energy, which evolves as in Eq.~\ref{eq:supp_tank_dynamics} and whose valve, Eq.~\ref{eq:supp_tank_valve}, sets the gate $\kappa_{\mathrm{tank}}$. The total energy of the loop is then
\begin{align}
W_{i}
=
\underbrace{
\frac{1}{2}
\dot{\bm{x}}^{\mathrm{T}}
\bm{M}_{\mathrm{C}}
\dot{\bm{x}}
}_{\text{kinetic}}
+
\underbrace{
\frac{1}{2}
\widetilde{\bm{x}}_{i}^{\mathrm{T}}
\bm{K}_{\mathrm{C},i}
\widetilde{\bm{x}}_{i}
}_{\text{elastic}}
+
\underbrace{
E_{\mathrm{tank}}
}_{\text{budget}}
\;\geq\;
0.
\label{eq:augmented_storage}
\end{align}
 
\begin{proposition}[Passivity of a single Basic Operation]
\label{prop:single_bo}
Under Assumptions~\ref{as:plant}--\ref{as:references}, the closed loop of Eq.~\ref{eq:closed_loop} (Eq.~\ref{eq:runtime_closed_loop} with $\bm{w}_t=\bm{e}_i$) and the tank of Eq.~\ref{eq:supp_tank_dynamics}
satisfies
\begin{align}
\dot{W}_{i}
\leq
\dot{\bm{x}}^{\mathrm{T}}
\bm{f}_{\mathrm{ext}}
-
(1-\varrho)\dot{\bm{x}}^{\mathrm{T}}
\bm{D}_{\mathrm{C},i}
\dot{\bm{x}},
\label{eq:passivity_inequality}
\end{align}
so the map $\bm{f}_{\mathrm{ext}}\mapsto\dot{\bm{x}}$ is passive with storage
$W_{i}$, and its interconnection with an environment satisfying Assumption~\ref{as:environment} remains passive. Here $\varrho\in[0,1]$ is the share of the dissipated power that refills the tank (S5). With $\varrho<1$ the damping still dissipates part of the energy.
\end{proposition}
 
\noindent\emph{Proof sketch.} Differentiating the kinetic term and using the
skew-symmetry of $\dot{\bm{M}}_{\mathrm{C}}-2\bm{C}_{\mathrm{C}}$ gives
$\frac{\mathrm{d}}{\mathrm{d}t}\bigl(\tfrac{1}{2}\dot{\bm{x}}^{\mathrm{T}}\bm{M}_{\mathrm{C}}\dot{\bm{x}}\bigr)
=\dot{\bm{x}}^{\mathrm{T}}\bm{f}_{\mathrm{ctrl},i}+\dot{\bm{x}}^{\mathrm{T}}\bm{f}_{\mathrm{ext}}$.
Inserting Eqs.~\ref{eq:ufic_BO_wrench} and \ref{eq:impedance_law} and differentiating the elastic term
cancels the elastic cross terms. What remains is the non-dissipative power
\begin{align}
\Delta_{i}
=
\tfrac{1}{2}
\widetilde{\bm{x}}_{i}^{\mathrm{T}}
\dot{\bm{K}}_{\mathrm{C},i}
\widetilde{\bm{x}}_{i}
+
\widetilde{\bm{x}}_{i}^{\mathrm{T}}
\bm{K}_{\mathrm{C},i}
\dot{\bm{x}}_{d,i}
+
\dot{\bm{x}}^{\mathrm{T}}
\left(
\bm{D}_{\mathrm{C},i}
\dot{\bm{x}}_{d,i}
+
\bm{M}_{\mathrm{C}}
\ddot{\bm{x}}_{d,i}
+
\bm{C}_{\mathrm{C}}
\dot{\bm{x}}_{d,i}
\right)
+
a_i\kappa_{\mathrm{tank}}
\dot{\bm{x}}^{\mathrm{T}}
\bm{f}_{\mathrm{frc},i},
\label{eq:active_residual}
\end{align}
which collects the three sources above and has no fixed sign. The tank is drained by $\Delta_{i}$ and refilled by the dissipated power, $\dot{E}_{\mathrm{tank}}=-\Delta_{i}+\varrho\dot{\bm{x}}^{\mathrm{T}}\bm{D}_{\mathrm{C},i}\dot{\bm{x}}$, so $\Delta_{i}$ cancels in $\dot{W}_{i}$ and Eq.~\ref{eq:passivity_inequality} follows. When the tank reaches its lower limit, the valve sets $\kappa_{\mathrm{tank}}=0$ and freezes $\dot{\bm{K}}_{\mathrm{C},i}$, $\dot{\bm{x}}_{d,i}$, and $\ddot{\bm{x}}_{d,i}$. Then $\Delta_{i}=0$ and the inequality holds without the tank. $\square$
 
The tank update and the gating run at \SI{1}{\kilo\hertz} as the discrete update of Eq.~\ref{eq:supp_tank_discrete}.

\subsection*{Stage 4: Teaching basic operations to recognize their own completion}
\label{sec:stage_teaching}
 
Stage~4 lets each basic operation recognize when it has ended. A single sample $\bm{s}_t$ does not reliably show the end of a regime (S15 compares single-sample and windowed detectors offline). The robot therefore reads the recent history of the measured stream, stores it as tactile process memory, and turns it into evidence that the boundary has been breached.

Every event that a process must notice (contact made, feature found, part seated, critical phase complete) has its own binary detector with its own encoder and readout. The expert marks the time of the event on the recorded demonstrations, at the sudden change in force, potential energy, or kinetic energy that ends the BO: the force spike along the tool axis when contact is made, or the moment spike and the drop in kinetic energy when a screw stops turning. Each window of the stream takes the label of its last sample. The acceptance level of each detector is chosen on whole executions held out for validation (S8). The benchmark trials of Stage~5 are the independent test. At run time a detector is evaluated only in the process states in which its event can occur. The BO definition ties its readout to the policy it ends and the entry condition it opens.

\subsubsection*{Tactile process memory}
\label{sec:tactile_memory}
 
For the active BO $B_i$, the encoder $\Phi_i$ of Eq.~\ref{eq:tactile_memory_overview} maps the window $\bm{S}_t$ of Eq.~\ref{eq:state_history_window} to the tactile process memory state $\bm{h}_{i,t}=\Phi_i(\bm{S}_t)$. Every detector reads the full 36-channel interaction sample over the horizon $L=500$ of Eq.~\ref{eq:state_history_window} (Table~S2).
 
The encoder $\Phi_i$ is a bidirectional long short-term memory network over the window $\bm{S}_t$. Both directions run over the samples already in the window, so nothing measured after $t$ enters $\bm{h}_{i,t}$. At window position $\nu$ the top layer outputs $\bm{o}_{i,\nu}=[\overrightarrow{\bm{h}}_{i,\nu};\overleftarrow{\bm{h}}_{i,\nu}]\in\mathbb{R}^{2n_{\mathrm{h}}}$, the forward and backward hidden states $\overrightarrow{\bm{h}}_{i,\nu},\overleftarrow{\bm{h}}_{i,\nu}\in\mathbb{R}^{n_{\mathrm{h}}}$ side by side. The readout takes the output at the last position (recurrence and training objective in S8),
\begin{align}
\bm{h}_{i,t}=\bm{o}_{i,L}
=[\overrightarrow{\bm{h}}_{i,L};\overleftarrow{\bm{h}}_{i,L}].
\label{eq:bilstm_window_readout}
\end{align}

\subsubsection*{Interaction-boundary inference}
\label{sec:boundary_inference}
 
For each admissible outgoing transition $(B_i,B_j)\in E_p$, an edge-specific readout maps the tactile process memory state to completion evidence,
\begin{align}
\beta_{ij,t}
=
\sigma
\left(
\bm{\theta}^{\mathrm{ro}}_{ij}
\bm{h}_{i,t}
+
b_{ij}
\right),
\label{eq:boundary_probability}
\end{align}
 
where $\bm{\theta}^{\mathrm{ro}}_{ij}\in\mathbb{R}^{1\times2n_{\mathrm{h}}}$ and $b_{ij}\in\mathbb{R}$ are learned readout parameters, $\sigma(\cdot)$ denotes the logistic function, and $\beta_{ij,t}\in(0,1)$ is the evidence that the transition from $B_i$ to $B_j$ is complete.
 
Let $m_t$ be the current process state, blend states included, and $\mathcal{Q}_{ij}$ the set of states in which detector $(i,j)$ is active. The integer $n_{ij}(t)$ counts the samples the detector has received since its last reset. The detector gives evidence when
\begin{align}
\beta_{ij,t}\;\;\text{defined}
\iff m_t\in\mathcal{Q}_{ij}
\;\wedge\; n_{ij}(t)\geq L
\;\wedge\; n_{ij}(t)\bmod N_{\mathrm{s}}=0,
\label{eq:evidence_availability}
\end{align}
where $L$ is the horizon of Eq.~\ref{eq:state_history_window} and the positive integer $N_{\mathrm{s}}$ the evaluation stride in samples (Table~S2). The contact detector, for example, is active during the blend from approach into contact and during contact itself, so its window fills during the blend and the BO does not wait another $L$ samples after it has taken over.
 
A plain moving average over the last $N_{ij}$ evaluations, $N_{ij}$ a positive integer, smooths the evidence
\begin{align}
\bar{\beta}_{ij,t}
=
\frac{1}{N_{ij}}
\sum_{c=0}^{N_{ij}-1}
\beta_{ij,t^{(c)}_{ij}},
\label{eq:smoothed_boundary}
\end{align}
where $t^{(c)}_{ij}$ is the time of the $c$th most recent evaluation since the last reset, and the mean exists only once $N_{ij}$ outputs have accumulated. $N_{ij}$ and $\delta_{ij}$ are set per transition (Table~S3).
 
The acceptance event $\chi_{ij,t}\in\{0,1\}$ is
\begin{align}
\chi_{ij,t}
=\mathbb{I}\left[
m_t\in\mathcal{Q}_{ij}
\wedge R^{\mathrm{avg}}_{ij,t}
\wedge\bar{\beta}_{ij,t}\geq\delta_{ij}
\right],
\label{eq:transition_event}
\end{align}
where the Boolean $R^{\mathrm{avg}}_{ij,t}$ is true once the average is formed from $N_{ij}$ outputs, and $\delta_{ij}$ is the acceptance level of the detector.
 
Once $\chi_{ij,t}=1$, the detector has confirmed completion. If the controller is in a permitted state and the guards hold, the transition starts. A later drop in evidence does not undo the confirmation (reset rules in S9).

\subsection*{Stage 5: Executing as continuous interaction flow}
\label{sec:stage_execution}
 
Stage~5 hands command authority from one BO to the next. Once completion is detected, the torques of the two BOs are blended over a fixed interval. During that interval both BOs run on the current robot state with their own generator and controller states.
 
\subsubsection*{Transition-flow scheduling}
\label{sec:continuous_execution}
 
A completion event starts the handover from the outgoing BO $B_i$ to the incoming BO $B_j$. For the transition $(i,j)$, which begins at $t_{ij}^{0}$ and lasts $T_{ij}$ seconds, the normalized transition time $u_{ij}(t)\in[0,1]$ is
(with $\Delta t=\SI{1}{\milli\second}$ the control period)
\begin{align}
u_{ij}(t)
=
\operatorname{clip}
\left(
\frac{
(t-t_{ij}^{0})\Delta t
}{
T_{ij}
},
0,
1
\right).
\label{eq:normalized_transition_time}
\end{align}
 
The scalar transition coefficient $\alpha_{ij}(t)\in(0,1)$ is the logistic
\begin{align}
\alpha_{ij}(t)
=
\sigma
\left(
\ell
\left[
u_{ij}(t)
-
\frac{1}{2}
\right]
\right)
=
\frac{
1
}{
1
+
\exp
\left(
-\ell
\left[
u_{ij}(t)
-
\frac{1}{2}
\right]
\right)
},
\label{eq:transition_coefficient}
\end{align}
with
\begin{align}
\sigma
\left(
-\frac{\ell}{2}
\right)
\leq
\alpha_{ij}(t)
\leq
\sigma
\left(
\frac{\ell}{2}
\right),
\label{eq:transition_coefficient_bounds}
\end{align}
where $\ell>0$ sets the steepness of the transition. We use $\ell=12$, so the incoming BO starts with the small weight $\alpha_{ij}=\sigma(-6)\approx2.5\times10^{-3}$, and at the end of the interval the scheduler gives it the full weight.
 
For transition $(i,j)$, the neighboring BO weights are
\begin{align}
w_{i,t}
&=
1-\alpha_{ij}(t),
&
w_{j,t}
&=
\alpha_{ij}(t),
&
w_{k,t}
&=
0
\quad
\forall
k\notin\{i,j\}.
\label{eq:neighbor_weights}
\end{align}
 
Consequently,
\begin{align}
\sum_{k=1}^{N_p}
w_{k,t}
=
1.
\label{eq:transition_weight_sum}
\end{align}
 
The transition command is
\begin{align}
\bm{\tau}_{\mathrm{tf}}
=
\sum_{k=1}^{N_p}
w_{k,t}
\bm{\tau}_{B_k}.
\label{eq:transition_flow_torque}
\end{align}
Each BO commands the torque $\bm{\tau}_{B_k}$ of Eq.~\ref{eq:BO_output}. The Jacobian is the same for every BO, so the blended torque is the image of one transition-flow wrench
{
\begin{align}
\bm{f}_{\mathrm{tf}}=\sum_{k=1}^{N_p} w_{k,t}\,\bm{f}_{\mathrm{ctrl},k},
\qquad
\bm{\tau}_{\mathrm{tf}}=\bm{J}^{\mathrm{T}}\bm{f}_{\mathrm{tf}}.
\label{eq:transition_flow_wrench}
\end{align}} The robot receives $\bm{\tau}_{\mathrm{robot}}=\bm{J}^{\mathrm{T}}(\bm{f}_{\mathrm{tf}}+\bm{f}_{\mathrm{g}})+\bm{\tau}_{\mathrm{null}}$ (Eq.~\ref{eq:commanded_torque}). The closed loop of the process controller follows from Eqs.~\ref{eq:cartesian_dynamics}, \ref{eq:robot_wrench}, \ref{eq:ufic_BO_wrench}, \ref{eq:commanded_torque}, and \ref{eq:transition_flow_wrench} with $\bm{f}_{\mathrm{ctrl}}=\bm{f}_{\mathrm{tf}}$
{
\begin{align}
\bm{M}_{\mathrm{C}}(\bm{q})\ddot{\bm{x}}
+\bm{C}_{\mathrm{C}}(\bm{q},\dot{\bm{q}})\dot{\bm{x}}
=\sum_{k=1}^{N_p} w_{k,t}\left[\bm{f}_{\mathrm{imp},k}+a_k\kappa_{\mathrm{tank}}\bm{f}_{\mathrm{frc},k}\right]
+\bm{f}_{\mathrm{ext}}.
\label{eq:runtime_closed_loop}
\end{align}
}
While one basic operation $B_i$ is active, $\bm{w}_t=\bm{e}_i$ and the equation reduces to Eq.~\ref{eq:closed_loop}. During a transition, the weighted sum is the equivalent impedance of Proposition~\ref{prop:equivalent_impedance}.
 
Both BOs are evaluated on the same sample $\bm{s}_t$. The detector starts the handover, and the weights then follow $\alpha_{ij}(t)$ independently of the detector evidence. The detectors of the incoming BO keep collecting evidence during the blend, so in the endpoint-directed processes a later completion event can start the next transition before the incoming BO has the full weight.
 
The transition window ends when $u_{ij}(t)=1$. Let $i_t\in\{1,\ldots,N_p\}$ be the index of the active BO. The scheduler then advances it and assigns the weights exactly
\begin{align}
i_t
&=
j,
&
w_{j,t}
&=
1,
&
w_{k,t}
&=
0
\quad
\forall
k\neq j,
\label{eq:transition_completion}
\end{align}
unless a later event has already moved the process on. A controller-side completion event is consumed when its transition starts. Detector confirmations follow the reset rules in S9. The assignment removes the remainder $1-\sigma(\ell/2)$ of Eq.~\ref{eq:transition_coefficient} in one step, at the moment the outgoing BO drops out, instead of spreading it over the transition. The start of the interval adds $\sigma(-\ell/2)$ in the same way. Both finite steps are charged to the tank through Eq.~\ref{eq:supp_tank_jump}.
 
The duration is set per transition and takes one of two values, $T_{ij}\in\{0.1,1.0\}\,\mathrm{s}$, with \SI{1.0}{\second} as the default. The shorter value is used only for a few transitions between regimes that are both in sustained contact, where the contact state does not change at the boundary and the weight can move faster.

\subsubsection*{Well-posedness of transition flow}
\label{sec:blending_theory}
 
The transition-flow wrench $\bm{f}_{\mathrm{tf}}$ of Eq.~\ref{eq:transition_flow_wrench} blends the control wrenches of Eq.~\ref{eq:ufic_BO_wrench}. When the participating BOs obey the same impedance law, their weighted sum has the form of a single impedance controller with blended stiffness, damping, and equilibrium.
 
\begin{proposition}[Blended execution is an equivalent unified force--impedance controller]
\label{prop:equivalent_impedance}
Let $w_{k,t}\geq0$ with $\sum_k w_{k,t}=1$ and let each participating BO obey
Eqs.~\ref{eq:ufic_BO_wrench}--\ref{eq:force_law}. Then the Cartesian transition-flow wrench satisfies
\begin{align}
\bm{f}_{\mathrm{tf}}
=
\bar{\bm{K}}
\left(
\bar{\bm{x}}_{d}
-
\bm{x}
\right)
-
\bar{\bm{D}}
\dot{\bm{x}}
+
\bar{\bm{f}}_{\mathrm{ff}}
+
\bar{\bm{f}}_{\mathrm{frc}},
\label{eq:equivalent_impedance}
\end{align}
with
\begin{align}
\bar{\bm{K}}
&=
\sum_{k}
w_{k,t}
\bm{K}_{\mathrm{C},k},
&
\bar{\bm{D}}
&=
\sum_{k}
w_{k,t}
\bm{D}_{\mathrm{C},k},
&
\bar{\bm{f}}_{\mathrm{frc}}
&=
\sum_{k}
w_{k,t}
a_{k}\kappa_{\mathrm{tank}}
\bm{f}_{\mathrm{frc},k},
\label{eq:blended_gains}
\end{align}
where $\bar{\bm{K}},\bar{\bm{D}}\in\mathbb{R}^{6\times6}$ are the blended stiffness and damping matrices, $\bar{\bm{f}}_{\mathrm{frc}}\in\mathbb{R}^{6}$ the blended force-control wrench with the tank gate $\kappa_{\mathrm{tank}}$ of Stage~3, and $\bar{\bm{f}}_{\mathrm{ff}}=\sum_k w_{k,t}\,(\bm{D}_{\mathrm{C},k}\dot{\bm{x}}_{d,k}+\bm{M}_{\mathrm{C}}\ddot{\bm{x}}_{d,k}+\bm{C}_{\mathrm{C}}\dot{\bm{x}}_{d,k})\in\mathbb{R}^{6}$ the blended feedforward wrench, and the equilibrium pose $\bar{\bm{x}}_{d}\in\mathbb{R}^{6}$ is
\begin{align}
\bar{\bm{x}}_{d}
=
\bar{\bm{K}}^{\#}
\sum_{k}
w_{k,t}
\bm{K}_{\mathrm{C},k}
\bm{x}_{d,k}
\label{eq:blended_equilibrium}
\end{align}
on $\operatorname{range}(\bar{\bm{K}})$, with $\bar{\bm{K}}^{\#}$ the pseudoinverse of $\bar{\bm{K}}$. Where $\bar{\bm{K}}$ is singular, that is, in the directions in which every participating BO has zero stiffness, there is no elastic term, while damping and force control can still act.
\end{proposition}
 
\noindent\emph{Proof.} Insert Eq.~\ref{eq:impedance_law} into the sum and collect the terms in $\bm{x}$ and $\dot{\bm{x}}$. The coefficient of $\bm{x}$ is $-\sum_k w_k\bm{K}_{\mathrm{C},k}=-\bar{\bm{K}}$, and the constant term $\sum_k w_k\bm{K}_{\mathrm{C},k}\bm{x}_{d,k}$ equals $\bar{\bm{K}}\bar{\bm{x}}_{d}$ on $\operatorname{range}(\bar{\bm{K}})$ by Eq.~\ref{eq:blended_equilibrium}. $\square$
 
The blended equilibrium lies between the BO references, closer to the reference of the stiffer BO. The proposition holds for the impedance law of Eq.~\ref{eq:impedance_law} at the wrench level. The torque limits, the controller shaping, and the reference updates of the individual BOs in S2 are outside it.

\begin{proposition}[Passivity is preserved across transitions]
\label{prop:blended_passivity}
Under the conditions of Proposition~\ref{prop:equivalent_impedance} and
Assumptions~\ref{as:plant}--\ref{as:references}, the closed loop with the tank and the gate of S5 has the total energy
\begin{align}
\bar{W}
=
\frac{1}{2}
\dot{\bm{x}}^{\mathrm{T}}
\bm{M}_{\mathrm{C}}
\dot{\bm{x}}
+
\frac{1}{2}
\left(
\bar{\bm{x}}_{d}
-
\bm{x}
\right)^{\mathrm{T}}
\bar{\bm{K}}
\left(
\bar{\bm{x}}_{d}
-
\bm{x}
\right)
+
E_{\mathrm{tank}}
\label{eq:blended_storage}
\end{align}
and satisfies $\dot{\bar{W}}\leq\dot{\bm{x}}^{\mathrm{T}}\bm{f}_{\mathrm{ext}}-(1-\varrho)\dot{\bm{x}}^{\mathrm{T}}\bar{\bm{D}}\dot{\bm{x}}$
inside every transition interval. At a step change of the scheduler, the jump condition of Eq.~\ref{eq:supp_tank_jump} must hold as well.
\end{proposition}
 
\noindent\emph{Proof sketch.} The weights are non-negative and sum to one, so $\bar{\bm{K}}$ is a convex combination of positive-semidefinite matrices and is itself positive semidefinite; $\bar{\bm{D}}$ is positive definite for the same reason. Eq.~\ref{eq:blended_storage} is therefore a valid energy. A transition adds two sources to the loop, the changing blended stiffness $\dot{\bar{\bm{K}}}$ and the moving blended reference $\dot{\bar{\bm{x}}}_{d}$. Both are driven by $\dot{w}_k$ and by the reference rates $\dot{\bm{x}}_{d,k}$ of Assumption~\ref{as:references}; $\operatorname{rank}\bar{\bm{K}}$ is constant inside the interval, as $w_i,w_j>0$ by Eq.~\ref{eq:transition_coefficient_bounds}, so $\bar{\bm{K}}^{\#}$ is differentiable there. Both sources are bounded as $\alpha_{ij}$ of Eq.~\ref{eq:transition_coefficient} is $C^{1}$ with $\lvert\dot{\alpha}_{ij}\rvert\leq\ell/(4T_{ij})$. They enter $\Delta_i$ of Eq.~\ref{eq:active_residual} in place of the single-BO terms and are paid from the same tank, so the argument of Proposition~\ref{prop:single_bo} goes through unchanged. $\square$
 
The bound $\lvert\dot{\alpha}_{ij}\rvert\leq\ell/(4T_{ij})$ holds inside the transition interval. The finite endpoint assignments of the logistic schedule are charged to the tank through Eq.~\ref{eq:supp_tank_jump}.

\subsection*{Stage 6: Abstracting interaction into reusable structure}
\label{sec:stage_abstraction}
 
Stage~6 turns the recorded interaction histories into descriptors that can be compared across trials. The analysis covers two phases of each trial, target search and the critical phase.

\subsubsection*{Tactile process descriptor}

For each phase, eight interaction channels are resampled to 120 points each and stacked into a 960-entry descriptor. Standardization and a two-component PCA, fitted separately for target search and the critical phase, map it to the coordinates $\bm{z}^{(r)}\in\mathbb{R}^{2}$ of Eq.~\ref{eq:process_descriptor}. Process and specimen labels are used only afterwards, for display and statistical comparison (S10).

\subsubsection*{Stored interaction histories}
\label{sec:process_memory}

The successful interaction histories of process $p$ form the set
\begin{align}
\mathcal{H}_p
=
\left\{
\left(
\bm{z}^{(r)},
Q^{(r)}
\right)
\right\}_{r=1}^{N^{\mathrm{mem}}_p},
\label{eq:process_memory}
\end{align}
where $N^{\mathrm{mem}}_p$ is the number of stored successful executions. Each stored coordinate $\bm{z}^{(r)}\in\mathbb{R}^{2}$ stays linked to the history $Q^{(r)}$ it was computed from. For a regime $\varphi$, the set restricted to that regime is
\begin{align}
\mathcal{H}_p^{(\varphi)}
=
\left\{
\left(
\bm{z}^{(r,\varphi)},
Q^{(r,\varphi)}
\right)
\right\}_{r=1}^{N^{\mathrm{mem}}_{p,\varphi}},
\label{eq:regime_memory}
\end{align}
where $N^{\mathrm{mem}}_{p,\varphi}$ is the number of stored executions that contain regime $\varphi$, $Q^{(r,\varphi)}\subseteq Q^{(r)}$ the part of execution $r$ spent in regime $\varphi$, and $\bm{z}^{(r,\varphi)}=\Psi(Q^{(r,\varphi)})\in\mathbb{R}^{2}$ its descriptor. The stored histories, the process graph, and the BOs with their encoders and completion readouts, which hold the tactile process memory $\mathcal{M}_p$, are what the Results call the model of a process. The robot executes a new specimen with this model unchanged.

\subsection*{Execution on the robot}
\label{sec:robot_implementation}
 
The Teachable Robot runs on a torque-controlled Franka Research Robot with seven joints \cite{haddadin2024franka}. All processes except wiping, including the search for holes, sockets, screw heads, and target regions, use only proprioceptive and force--torque measurements and no camera.
 
Each process combines reusable BOs with its own force--motion references: tool frames, desired forces, stiffness vectors, contact guards, detector parameters, and transition-flow parameters (Supplementary Methods).
 
Control and inference run at different rates. The force--impedance controller and the transition-flow scheduler run in the \SI{1}{\kilo\hertz} torque loop on the measured robot state, the Jacobian, and the inertia. Boundary inference costs $O(Ln_{\mathrm{h}}^{2})$ per evaluation, which does not reliably fit into \SI{1}{\milli\second}. It therefore runs asynchronously at the stride $S$ of Eq.~\ref{eq:evidence_availability}. The control loop takes only the confirmed Boolean event of Eq.~\ref{eq:transition_event}, not the readout.
 
Inference timing can therefore shift the moment a transition begins. Once the event is accepted, the scheduled weights alone move the torque from one BO to the other. The energy tank and its valve (S5) are updated in the same \SI{1}{\kilo\hertz} loop, so the energy conditions of Stage~3 hold throughout.

\subsection*{Benchmark design}
\label{sec:benchmark}

The benchmark had six processes on 16 specimens (S13). Within a process the specimens differed in screw head and size (screwing and unscrewing), peg length and diameter (insertion), connector type (plugging), target tissue (injection), and surface geometry and disturbance (wiping). Both pegs and the hole block were aluminum. The short peg had a diameter of \SI{5}{\milli\metre} and a height of \SI{20}{\milli\metre} (clearance below \SI{0.03}{\milli\metre}), whereas the thin peg had a diameter of \SI{3}{\milli\metre} and a height of \SI{30.85}{\milli\metre} (clearance below \SI{0.07}{\milli\metre}). The screws were two M6 socket head cap screws of \SI{12}{\milli\metre} and \SI{20}{\milli\metre} length (hex~6.12 and hex~6.20) and a wood screw of \SI{2}{\milli\metre} thread diameter and \SI{12}{\milli\metre} length with a Torx T10 drive (wood TX10.12). One model was taught per process and run on every specimen of that process without changing parameters, thresholds, or memory. A trial was one complete execution of the process graph, from approach to the terminal completion condition, retraction included where the graph has it. Each trial started from a random pose and approached a random pose in the vicinity of the region of interest. The specimen itself was not moved between trials, and no human intervention, retry, or reset was allowed within a trial.

\paragraph{Factory-level success criterion.}
A trial counted as a success only if four conditions held: (i) the robot ran the whole process from approach to its terminal condition autonomously; (ii) the process ended on the robot's own completion detection and not on an operator signal, which was the case in all 120 endpoint-directed trials; (iii) there was no human intervention, retry, or reset; and (iv) the completion criterion of the process was met. For plugging the connector had to seat in the socket, for insertion the peg had to reach its full depth, for screwing the screw had to be driven to its seat, and for unscrewing it had to come free of the thread. For injection the needle had to reach the target and the injection had to be completed. For wiping the coverage threshold had to be met with no stain belief above the cleanliness threshold, as judged by the robot (S6.9). Wiping has no terminal configuration, so its output is reported as the recorded path length (S11).

\paragraph{What was taught.}
Each BO was taught once, from recordings guided by hand or run by the robot program, and its encoder and completion readouts were fitted to these recordings (Stage~4; S8). Go to pose, establish contact, and retract were taught once, since every process shares them. The search and critical-phase basic operations were taught per process, except the screw-head search, which screwing and unscrewing share. S6 lists the reference and completion settings of each process. A person supplied the process graph and so acted as the planner. The motion and wrench generators, the stiffness vectors, and the force setpoints were not taught. They are skill templates set once per basic operation from the physics of the regime (S4). The demonstrations added only the sequence and the completion signatures. Demonstrations were recorded on one specimen per process, which was one of the benchmark specimens (Table~S5): the USB-A socket for plugging, the short peg for insertion, the hex 6.20 screw for screwing and unscrewing, the vein phantom for injection, and the planar surface for wiping. The trials on the other specimens, the Ethernet socket, the thin peg, the hex 6.12 screw and the wood screw, the muscle phantom, and the curved, inclined, and disturbed surfaces, are the transfer trials.

\subsection*{Baselines}
\label{sec:baselines}

\paragraph{End-to-end VLA benchmarks.}
We fine-tuned $\pi_0$ \cite{black2024pi0}, $\pi_{0.5}$ \cite{intelligence2025pi05}, and SmolVLA \cite{shukor2025smolvla}, each with LoRA \cite{hu2022lora}, for 30\,000 steps on 50 demonstrations per task. We collected the demonstrations by bilateral teleoperation on the same robot with two RGB-D cameras. The four tasks were pressing a pump bottle, cleaning a whiteboard, inserting a plug, and flipping a rocker switch. We evaluated each policy in 20 trials per task. As the policies do not detect task completion, each trial ended when the strict criterion was met or at a \SI{90}{\second} time limit, without human intervention, retry, or reset. We scored each trial afterwards against two criteria. The loose criterion was, per task: pump head pressed; more than 80\% of the area cleaned; plug beyond 80\% of its insertion depth; switch contacted. The strict criterion was: pump fully pressed; area completely cleaned; plug fully inserted; switch triggered. We took the results for $\pi_{0.6}$ from \cite{xu2026pi06} and did not reproduce them. In that work, a human operator signaled the end of each episode and labeled it as success or failure, so its reported completion times end at this signal.

\paragraph{Sequential (hard) switching based on physical cues.}
The sequential baseline executed the same BOs through the same force--impedance interface, but it passed command authority to the next BO as soon as a position threshold was crossed, with no tactile memory and no transition flow \cite{Karacan2026TactileMemory}. We tuned the thresholds for each process until one execution succeeded. We scored screwing as full screw-driving. Under the relaxed criterion of the original study, a screw within \SI{2}{\milli\metre} of its goal, 5 of the 10 sequential trials succeeded \cite{Karacan2026TactileMemory}. We evaluated the baseline in 30 trials, 10 each on screwing, insertion, and plugging, which ran on the same specimens and from the same start poses as the Teachable Robot.

\subsection*{Data cost, training work, and throughput}
\label{sec:cost_metrics}

\paragraph{Robot time and coverage.}
For each process, training robot time $T^{\mathrm{train}}_p$ is the summed duration, in minutes, of the recordings we used to train the detectors of its search and critical-phase basic operations. The shared basic operations are counted once in the total. Coverage is the number of specimens the robot executed with nothing retrained, and the per-specimen cost of the full benchmark is $\sum_p T^{\mathrm{train}}_p$ divided by the number of specimens.

\paragraph{Training work.}
Training work is $N^{\mathrm{work}}=N_{\mathrm{step}}N_{\mathrm{par}}$, the number of gradient steps $N_{\mathrm{step}}$ multiplied by the number of parameters $N_{\mathrm{par}}$ each step evaluates. Training compute scales with the number of parameters multiplied by the number of training tokens processed \cite{hoffmann2022compute}, so at a fixed batch size it is proportional to $N^{\mathrm{work}}$. For a fine-tuned $\pi_0$ or $\pi_{0.5}$ with $N_{\mathrm{par}}=3.3\times10^{9}$, $N^{\mathrm{work}}_{\mathrm{VLA}}=3\times10^{4}\times3.3\times10^{9}=9.9\times10^{13}$. For one tactile process memory model, $N_{\mathrm{par}}=1.5\times10^{5}$ and $N_{\mathrm{step}}$ between $5\times10^{2}$ and $4\times10^{3}$, giving $N^{\mathrm{work}}_{\mathrm{memory}}$ between $7.5\times10^{7}$ and $6\times10^{8}$, where the memory step count is an estimate. Low-rank adaptation \cite{hu2022lora} trains a subset of VLA parameters, but each step still evaluates all of them, so $N_{\mathrm{par}}$ is the full parameter count.

\paragraph{Throughput.}
Throughput is the number of successful pieces per minute of execution time
\begin{align}
H_p
=
\frac{N^{\mathrm{succ}}_p}{T^{\mathrm{exec}}_p},
\label{eq:throughput}
\end{align}
where $N^{\mathrm{succ}}_p$ is the number of successful trials and $T^{\mathrm{exec}}_p$ the summed execution time in minutes. For the whole process, $T^{\mathrm{exec}}_p$ sums the execution time of all trials, from approach to completion detection or to the end of a failed trial, without retraction. The rate therefore equals the success fraction divided by the mean execution time. Critical-phase throughput instead uses the critical-phase BO durations of all attempts, including failures (S11). For screwing and plugging the mean critical-phase times were \SI{3.3}{\second} and \SI{5.2}{\second}. The wiping rate is the toolpath length accumulated during the critical phase, \SI{39.9}{\metre}, divided by the recorded wiping time, \SI{24.3}{\minute} (S11). Neither measure includes retraction, setup, or turnaround time.

\subsection*{Statistical analysis}
\label{sec:statistics}

We report success rates with 95\% Wilson score intervals computed from the trial counts. The process-grouping analysis used the critical-phase regime descriptor of Stage~6 for all 125 benchmark trials, including unsuccessful attempts. We fitted standardization and a two-component principal-component projection on this set and tested grouping by process with PERMANOVA on the Euclidean distances between the projected coordinates, with 999 label permutations (S14). The reported $P=0.001$ is the smallest attainable value and means that no permutation reached the observed statistic. We report effect size as $R^2$, the between-group fraction of the total sum of squares. The nested analysis used the full standardized descriptor (8 channels, 120 samples each) of the 120 trials of the five endpoint-directed processes and partitioned the total sum of squares into process, specimen within process, and residual. We tested specimen within process against the residual by permuting specimen labels within each process. We tested process against specimen within process by permuting whole specimens between processes. Each test used 9999 permutations. As each of its surface conditions was executed once or twice, we excluded wiping from this analysis. We took the values for $\pi_{0.6}$ from \cite{xu2026pi06} and did not test them statistically.

\clearpage

\bibliographystyle{sciencemag}
\bibliography{science_template}

\section*{Acknowledgments}
\paragraph*{Funding:}
The authors gratefully acknowledge the funding of this work by the Deutsche Forschungsgemeinschaft through the Gottfried Wilhelm Leibniz Programme (award to S. Haddadin; grant no. HA7372/3-1).
\paragraph*{Author contributions:}
K.K. and S.H. conceived the study, developed the method, designed the experiments, and wrote the manuscript. K.K. performed the experiments, and K.K. and S.H. analyzed the data. L.C. contributed to the experimental setup, performed experiments, and revised the manuscript. S.H. supervised the research and acquired funding. All authors read and approved the manuscript.
\paragraph*{Competing interests:}
S. Haddadin has a potential conflict of interest as the inventor of the Franka Emika robot technology.

\paragraph*{Data and materials availability:}
The code repository, analysis scripts, core data, and representative videos supporting the findings of this work are available on our website (\url{https://kubrakaracan.github.io/teachable-robot/}).

\section*{AI-Assisted Editing and Visualization}
OpenAI ChatGPT was used during manuscript preparation as an editorial assistant. Its use was limited to English-language refinement, formulation, stylistic editing, restructuring, and streamlining of author-developed text, as well as assistance in the iterative graphical realization of selected author-created schematic figures. All scientific concepts, technical content, figure concepts and information content, data, analyses, interpretations, and conclusions were developed by the authors. AI-assisted graphical outputs were based on author-defined scientific content and were subsequently reviewed and revised by the authors. No AI-based tool was used to generate scientific results or determine the scientific conclusions of this work. The authors take full responsibility for the final manuscript.
\section*{Supplementary Materials}
Supplementary Materials and Methods\\
Table S1: Basic Operation library\\
Table S2: Tactile process memory and scheduler parameters\\
Table S3: Teaching-data inventories and completion-detector settings\\
Table S4: Benchmark processes, specimens, and outcomes\\
Table S5: Benchmark and teaching specimens\\
Table S6: The ten failed trials\\
Table S7: Temporal-history comparator\\
Figures S1 and S2


\newpage
\renewcommand{\thefigure}{S\arabic{figure}}
\renewcommand{\thetable}{S\arabic{table}}
\renewcommand{\theequation}{S\arabic{equation}}
\renewcommand{\thepage}{S\arabic{page}}

\setcounter{figure}{0}
\setcounter{table}{0}
\setcounter{equation}{0}
\setcounter{page}{1}

\begin{center}

\section*{Supplementary Materials for\\ \scititle}

K\"ubra Karacan$^{1,2,3}$, Lingyun Chen$^{1,2,3}$, and Sami Haddadin$^{3,\ast}$

\small
$^\ast$Corresponding author.
Email:sami.haddadin@mbzuai.ac.ae
\end{center}

\subsubsection*{This PDF file includes:}

{
\noindent Supplementary Materials and Methods
\begin{itemize}\setlength{\itemsep}{0pt}
\item S1. BO references and coordinate frames
\item S2. Impedance and force-controller composition
\item S3. Local adaptation to contact geometry
\item S4. Stiffness settings and force references
\item S5. Energy-regulated execution and passivity conditions
\item S6. Basic Operation library: generator definitions
\item S7. Robot measurements and model-based quantities
\item S8. Tactile process memory training and boundary inference
\item S9. Continuous transition scheduler
\item S10. Descriptor construction and visualization diagnostics
\item S11. Throughput and success-rate definitions
\item S12. Experimental platform
\item S13. Experimental objects, processes, and data division
\item S14. Statistical-analysis details
\item S15. Temporal-history comparator
\end{itemize}}

\newpage

\section*{Supplementary Materials and Methods}
 
\subsection*{S1. BO references and coordinate frames}
\label{sec:supp_physical_constraints}

The execution policy $\bm{\theta}_{i}$ of Eq.~\ref{eq:BO_policy} is held as a pose, a stiffness vector, and a tool-frame wrench. The pose is stored as a homogeneous transform $\bm{T}_{d,i}\in SE(3)$ in the robot base frame, whose vector form is $\bm{x}_{d,i}$, position and orientation coordinates stacked. The wrench is supplied in the tool frame $K$ as $\bm{f}^{K}_{d,i}$ (Eq.~\ref{eq:BO_generators}); its base-frame image $\bm{f}_{d,i}$ enters the force law of Stage~3.\label{eq:supp_BO_policy} Wrench components are ordered as $(f_x,f_y,f_z,\mu_x,\mu_y,\mu_z)$.

A change of orientation maps a local displacement into the base frame as $\Delta\bm{p}=\bm{R}\Delta\bm{p}^{K}$, where $\Delta\bm{p}^{K}\in\mathbb{R}^{3}$ is the displacement in the tool frame, $\Delta\bm{p}\in\mathbb{R}^{3}$ its base-frame image, and $\bm{R}\in SO(3)$ the measured tool orientation. The generators specify when this mapping is used: plugging search rotates the planar offset using the measured orientation, insertion search adds the planar offset directly in base coordinates, and wiping uses the planner's base-frame grid coordinates (stiffness rotations in S4).

\subsection*{S2. Impedance and force-controller composition}
\label{sec:supp_ufic}

Each active BO evaluates the impedance controller and, where force regulation is required, the force controller of unified force--impedance control \cite{Schindlbeck2015,haddadin2024ijrr}. Denote their stateful mappings $\mathcal{G}_{\mathrm{imp},i}$ and $\mathcal{G}_{\mathrm{frc},i}$ by
\begin{align}
\bm{\tau}_{\mathrm{imp},i}
&=\mathcal{G}_{\mathrm{imp},i}
\left(\bm{T}_{d,i},\bm{T},\bm{k}_{\mathrm{cmd},i},
\bm{\xi}_{i},\bm{M},\bm{J},\dot{\bm{q}},\bm{f}_{\mathrm{ext}}\right),\\
\left(\bm{\tau}_{\mathrm{frc},i},\bm{\phi}_{\mathrm{frc},i}\right)
&=\mathcal{G}_{\mathrm{frc},i}
\left(\bm{f}_{d,i},\bm{f}_{\mathrm{ext}},
\widetilde{\bm{x}}_{i},\bm{J}\right).
\label{eq:supp_controller_maps}
\end{align}
Here $\bm{\tau}_{\mathrm{imp},i},\bm{\tau}_{\mathrm{frc},i}\in\mathbb{R}^{n}$ are the impedance and force-controller joint torques, $\bm{T}\in SE(3)$ the measured pose, $\bm{\xi}_{i}\in\mathbb{R}^{6}$ the damping ratios supplied to the impedance controller, $\bm{M}=\bm{M}(\bm{q})$ the joint inertia matrix and $\bm{J}=\bm{J}(\bm{q})$ the Jacobian of Eq.~\ref{eq:joint_dynamics}, $\widetilde{\bm{x}}_{i}$ the pose error of Eq.~\ref{eq:impedance_law}.

The BO returns
\begin{align}
\bm{\tau}_{B_i}
=\bm{\tau}_{\mathrm{imp},i}
+a_{i}\kappa_{\mathrm{tank}}\bm{\tau}_{\mathrm{frc},i}.
\label{eq:supp_BO_torque}
\end{align}
where $\bm{\tau}_{B_i}$ is the joint-torque command of BO $B_i$ (Eq.~\ref{eq:BO_output}), with $a_i$ and $\kappa_{\mathrm{tank}}$ as in Eq.~\ref{eq:ufic_BO_wrench}. The joint torques are the wrenches of Eqs.~\ref{eq:impedance_law} and \ref{eq:force_law} mapped through the Jacobian, $\bm{\tau}_{\mathrm{imp},i}=\bm{J}^{\mathrm{T}}\bm{f}_{\mathrm{imp},i}$ and $\bm{\tau}_{\mathrm{frc},i}=\bm{J}^{\mathrm{T}}\bm{f}_{\mathrm{frc},i}$, so $\bm{\tau}_{B_i}=\bm{J}^{\mathrm{T}}\bm{f}_{\mathrm{ctrl},i}$. The null-space torque $\bm{\tau}_{\mathrm{null}}$ of Eq.~\ref{eq:commanded_torque} and the gravity torque are not part of any BO. They are added once to the blended torque (Stage~5).

For the energy analysis of Stage~3, the control wrench of BO $B_i$ is that of Eqs.~\ref{eq:ufic_BO_wrench}--\ref{eq:force_law}. The commanded torque while $B_i$ alone is active is $\bm{\tau}_{\mathrm{robot}}=\bm{J}^{\mathrm{T}}(\bm{f}_{\mathrm{ctrl},i}+\bm{f}_{\mathrm{g}})+\bm{\tau}_{\mathrm{null}}$, where the robot's own gravity compensation supplies $\bm{f}_{\mathrm{g}}$.

\subsection*{S3. Local adaptation to contact geometry}
\label{sec:supp_local_adaptation}
 
Some BOs adapt locally to the contact geometry. For wiping, the physical quantity that expresses tilt between the tool and the surface is the effective contact lever arm computed from the transverse moments and normal force
\begin{align}
\ell_{\mathrm{c}}
=
\frac{
\sqrt{
(\mu^{K}_x)^2+(\mu^{K}_y)^2
}
}{
\max\left( |f^{K}_z|, \epsilon_{\mathrm{c}} \right)
},
\label{eq:supp_tactile_lever_arm}
\end{align}
 
where \(\ell_{\mathrm{c}}\) is the scalar lever arm, \(f^{K}_z\), \(\mu^{K}_x\), and \(\mu^{K}_y\) are the normal force and transverse moments, the components of $\bm{f}^{K}$ and $\bm{\mu}^{K}$ in the tool frame, and the scalar \(\epsilon_{\mathrm{c}}=\SI{1e-6}{\newton}\) bounds the denominator. This ratio has units of length. Whether the tool is aligned is decided by the boundary detector of follow contour (Stage~4), not by a threshold on $\ell_{\mathrm{c}}$ (S6.5).

\subsection*{S4. Stiffness settings and force references}
\label{sec:supp_shaping}

Stiffness and wrench settings are selected by process and phase (S6). Each generator is a skill template whose setpoints were fixed once per basic operation before the benchmark and were not tuned per specimen or per trial. The force references follow the physics of each regime. Wiping presses with \SI{55}{\newton} so that the pad removes the stain under sliding friction. Screwing and unscrewing hold \SI{35}{\newton}, the trigger force of the push-to-trigger screwdriver. This force also keeps the bit seated in the head while it turns. Plugging pushes with \SI{30}{\newton} to overcome the seating resistance of the connector and drops to \SI{6}{\newton} once a transverse moment reports misalignment. Insertion applies \SI{15}{\newton} while a small oscillatory wrench frees the peg from jamming. Hole search presses with \SI{9}{\newton} and socket search with \SIrange{3}{6}{\newton}, so that the tool rides the surface and drops into the feature without scratching it. Injection advances with \SI{3}{\newton} so that the needle penetrates the phantom without deflecting it. The stiffness vectors follow the same logic. Directions in which the regime must yield, such as the tilt axes during alignment or all axes during insertion, get zero stiffness. Directions in which the pose must be held get high stiffness. Along a force-regulated axis the stiffness is zero, so that the force controller governs it, and along a stiff axis the desired wrench entry is zero. The width of the admissible range around each setpoint was not measured. For camera-assisted wiping, stiffness depends on the active BO. The approach and contact controllers use the stiffness vectors $\bm{k}_{\mathrm{approach}},\bm{k}_{\mathrm{contact}}\in\mathbb{R}^{6}_{\geq0}$
\begin{align}
\bm{k}_{\mathrm{approach}}
=\bm{k}_{\mathrm{contact}}
=(700,700,700,70,70,70)^{\mathrm{T}}.
\label{eq:supp_wiping_pose_stiffness}
\end{align}
The two surface BOs use the stiffness vectors $\bm{k}_{\mathrm{contour}},\bm{k}_{\mathrm{path}}\in\mathbb{R}^{6}_{\geq0}$
\begin{align}
\bm{k}_{\mathrm{contour}}
&=(1000,1000,0,0,0,150)^{\mathrm{T}},\\
\bm{k}_{\mathrm{path}}
&=(1000,1000,0,150,150,150)^{\mathrm{T}}.
\label{eq:supp_wiping_surface_stiffness}
\end{align}
In each of these four vectors, the first three entries have units of $\mathrm{N\,m^{-1}}$ and the last three of $\mathrm{N\,m\,rad^{-1}}$.

During follow path, the stiffness vector supplied to the impedance controller is obtained from the diagonal entries of the rotated matrix
\begin{align}
\bm{\Upsilon}&=\operatorname{blockdiag}(\bm{R},\bm{R}),\\
[\bm{k}_{\mathrm{cmd},i}]_j
&=\left[\bm{\Upsilon}\operatorname{diag}(\bm{k}_{\mathrm{path}})
\bm{\Upsilon}^{\mathrm{T}}\right]_{jj},
\qquad j=1,\ldots,6,
\label{eq:supp_wiping_stiffness_rotation}
\end{align}
where $\bm{\Upsilon}\in\mathbb{R}^{6\times6}$ is the block-diagonal form of the measured tool orientation $\bm{R}$ of S1 and $[\bm{k}_{\mathrm{cmd},i}]_j$ the $j$-th entry of the commanded stiffness vector, $i=\mathrm{path}$. Follow contour applies $\bm{k}_{\mathrm{contour}}$ directly at each step. Its zero tilt entries allow reorientation under contact moments.

Both surface BOs receive the prescribed wrench reference
\begin{align}
\bm{f}^{K}_{d,i}
=(0,0,F_z^{\mathrm{des}},0,0,0)^{\mathrm{T}},
\qquad i\in\{\mathrm{contour},\mathrm{path}\}.
\label{eq:supp_wiping_force_reference}
\end{align}
where $F_z^{\mathrm{des}}=\SI{55}{\newton}$ is the normal-force reference.

Contact establishment and surface motion for wiping follow S6.2 and S6.5.

\subsection*{S5. Energy-regulated execution and passivity conditions}
\label{sec:supp_energy_tank}

We start from the energy of the closed loop under one BO (Stage~3). It has three parts: the robot kinetic energy $E_{\mathrm{KE}}$ of Eq.~\ref{eq:kinetic_energy}, the elastic energy stored in the impedance, and the energy held in the tank
\begin{align}
E_{\mathrm{el},i}&=\tfrac12\widetilde{\bm{x}}_i^{\mathrm{T}}\bm{K}_{\mathrm{C},i}\widetilde{\bm{x}}_i,
\label{eq:supp_robot_storage}
\end{align}
where $E_{\mathrm{el},i}$ is the elastic energy and $\widetilde{\bm{x}}_i$ the pose error of Eq.~\ref{eq:impedance_law}. With gravity compensated and the impedance law of Stage~3 in place, the energy changes at the rate
\begin{align}
\dot{E}_{\mathrm{KE}}+\dot E_{\mathrm{el},i}
&=\dot{\bm{x}}^{\mathrm{T}}\bm{f}_{\mathrm{ext}}-P_{\mathrm{d},i}+\Delta_i,\\
P_{\mathrm{d},i}&=\dot{\bm{x}}^{\mathrm{T}}\bm{D}_{\mathrm{C},i}\dot{\bm{x}}.
\label{eq:supp_robot_power}
\end{align}
Here $P_{\mathrm{d},i}$ is the power the damping dissipates, and $\Delta_i$ is the non-dissipative power of Eq.~\ref{eq:active_residual}: the power that the changing stiffness, the moving reference, and the force command deliver to the loop, with no fixed sign. The tank pays for this power. It is drained by $\Delta_i$ and refilled by the share $\varrho$ of Proposition~\ref{prop:single_bo} of the dissipated power
\begin{align}
\dot E_{\mathrm{tank}}=-\Delta_i+\varrho P_{\mathrm{d},i},
\qquad 0\leq\varrho\leq1.
\label{eq:supp_tank_dynamics}
\end{align}
When the tank is full, further refill is discarded. When it is empty, the valve closes the gate $\kappa_{\mathrm{tank}}$ on the force command and freezes stiffness and reference
\begin{align}
E_{\mathrm{tank}}=E_{\min}
\quad\Longrightarrow\quad
 \kappa_{\mathrm{tank}}=0,\qquad\dot{\bm{K}}_{\mathrm{C},i}=\bm0,
\qquad\dot{\bm{x}}_{d,i}=\ddot{\bm{x}}_{d,i}=\bm0.
\label{eq:supp_tank_valve}
\end{align}
where the scalar $E_{\min}$ is the lower limit and $\kappa_{\mathrm{tank}}$ the tank gate of Eq.~\ref{eq:ufic_BO_wrench}, 1 while $E_{\mathrm{tank}}>E_{\min}$. The gate switches at the limit, with no fading band above it. The resulting augmented storage, the scalar $W_i=E_{\mathrm{KE}}+E_{\mathrm{el},i}+E_{\mathrm{tank}}$, satisfies
\begin{align}
\dot W_i\leq\dot{\bm{x}}^{\mathrm{T}}\bm{f}_{\mathrm{ext}}
-(1-\varrho)P_{\mathrm{d},i}.
\label{eq:supp_energy_bound}
\end{align}
The bound holds only as every non-dissipative term passes through the tank and is gated when the tank is empty. Scaling the force command alone would not be enough, since the moving reference and the changing stiffness inject energy as well.

During transition flow, the same accounting applies to the equivalent gains and equilibrium in Eqs.~\ref{eq:blended_gains} and~\ref{eq:blended_equilibrium}, whose derivatives include the changing BO weights. A discrete change of reference, stiffness, or weight also changes elastic storage. For such a change, the positive increment
\begin{align}
\Delta E_{\mathrm{el}}^{+}=\max(0,E_{\mathrm{el}}^{\mathrm{after}}-E_{\mathrm{el}}^{\mathrm{before}})
\label{eq:supp_tank_jump}
\end{align}
is charged to the tank, where $E_{\mathrm{el}}^{\mathrm{before}}$ and $E_{\mathrm{el}}^{\mathrm{after}}$ are the elastic energies before and after the step. The step is allowed only if $E_{\mathrm{tank}}-\Delta E_{\mathrm{el}}^{+}\geq E_{\min}$. The start and end values of the logistic blend pass the same check.

One tank serves the whole process and is updated once per control step $\Delta t$
\begin{align}
E_{\mathrm{tank},t+1}
=\min\!\left\{E_{\max},\;
\max\!\left\{E_{\min},\;
E_{\mathrm{tank},t}+\Delta t\left(-\Delta_{i,t}+\varrho P_{\mathrm{d},i,t}\right)-\Delta E^{+}_{\mathrm{el},t}\right\}\right\},
\label{eq:supp_tank_discrete}
\end{align}
where $E_{\mathrm{tank},t}$, $\Delta_{i,t}$, and $P_{\mathrm{d},i,t}$ are the tank energy, the non-dissipative power, and the dissipated power at step $t$, $\Delta E^{+}_{\mathrm{el},t}$ the step charge of Eq.~\ref{eq:supp_tank_jump}, zero when no step occurs, and $E_{\max}$ is the upper limit. The non-dissipative power is computed from the commanded stiffness rate, the reference velocity and acceleration, the force command, and the measured velocity, for the active BO or for the blended command during a transition. If the update empties the tank, the valve of Eq.~\ref{eq:supp_tank_valve} acts in the same step. Any step change of reference, stiffness, or weight is first checked against Eq.~\ref{eq:supp_tank_jump}. Torque and wrench limits, the force ramps and travel limits of the BOs, and an interaction-power stop complete the safeguards.

\begin{figure}[t]
\centering
\includegraphics[width=\textwidth]{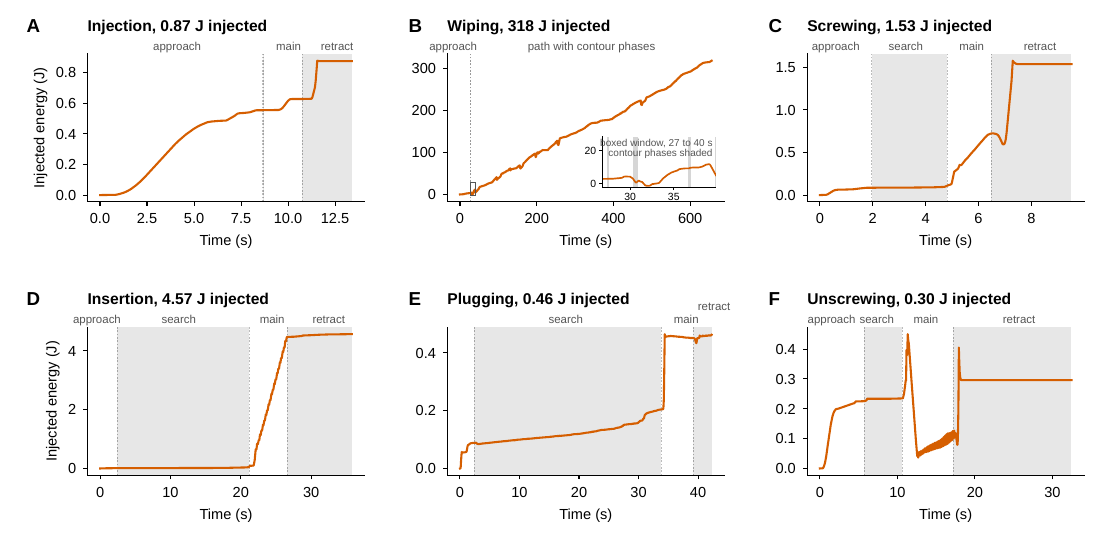}
\caption{\textbf{Energy drawn from the tank during one execution of each process.} $E_{\mathrm{tank},0}-E_{\mathrm{tank},t}$ of Eq.~\ref{eq:supp_tank_discrete} for one successful trial of injection (A), wiping (B), screwing (C), insertion (D), plugging (E), and unscrewing (F). The active BO is marked above each panel, and search and retract are shaded. The inset in (B) is a \SI{13}{\second} segment of the wiping path with the contour phases shaded.}
\label{fig:supp_tank}
\end{figure}

The energy drawn from the tank is $E_{\mathrm{tank},0}-E_{\mathrm{tank},t}\geq\int_{0}^{t\Delta t}\left(\Delta_{i}-\varrho P_{\mathrm{d},i}\right)\mathrm{d}t'$, with equality while the tank is neither full nor charged by a step, where $E_{\mathrm{tank},0}$ is the initial tank energy, set from the expected task energy of the process as in \cite{haddadin2024ijrr}. It is the energy the controller has injected: the non-dissipative power of the moving references, the changing stiffness, and the force command, less the refilled share of the dissipated power. In one successful execution of each process (Fig.~\ref{fig:supp_tank}), it stays below \SI{5}{\joule} in the five endpoint-directed processes, where the references move only briefly between contacts. It reaches \SI{318}{\joule} over the \SI{656}{\second} of wiping, where the reference slides along the path in continuous contact.

\subsection*{S6. Basic Operation library: generator definitions}
\label{sec:supp_BO_library}
 
The six processes are built from the BOs of Table~\ref{tab:BO_library} (Fig.~\ref{fig:supp_bo_library}).

{
\begin{figure}[t]
\centering
\includegraphics[width=\textwidth]{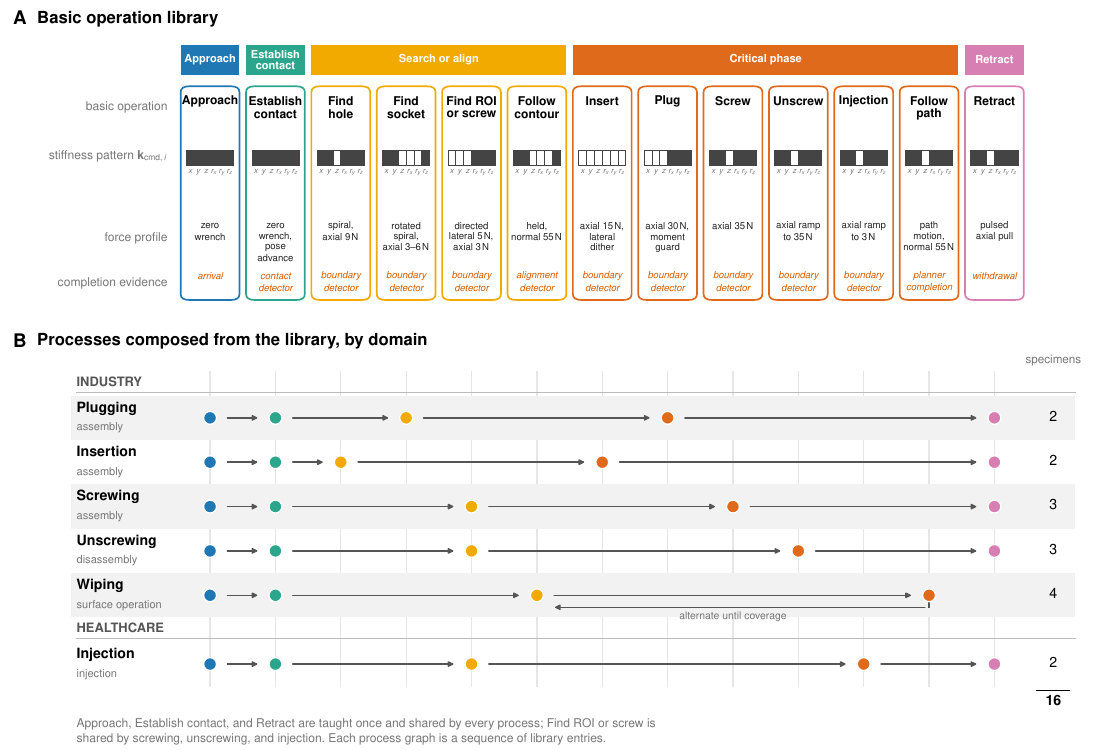}
\caption{\textbf{Basic Operation library and process composition.} Each BO of Table~\ref{tab:BO_library} is shown with its stiffness pattern, force profile, and completion evidence, grouped by phase (A). The six processes are sequences of library BOs, grouped by domain, with the number of specimens per process (B).}
\label{fig:supp_bo_library}
\end{figure}}

All generators are evaluated at the control period $\Delta t$.
The symbols are those of Stage~1 and S1; $\bm{R}$ is the measured tool orientation of S1, and $t-t_{i}^{0}$ the elapsed time within the active BO (Stage~2). Subscripts $x$, $y$, and $z$ denote single components of these vectors, for example $f^{K}_{z}$ for the axial force. The quintic time-scaling used throughout is the scalar map
\begin{align}
\varsigma
\left(
s
\right)
=
6s^{5}
-
15s^{4}
+
10s^{3},
\qquad
s
\in
[0,1],
\label{eq:supp_quintic}
\end{align}
whose first and second derivatives vanish at $s=0$ and $s=1$.

\begin{table}
\centering
\renewcommand{\thetable}{S1}
\caption{\textbf{Basic Operation library.} The stiffness pattern marks the nonzero entries of $\bm{k}_{\mathrm{cmd},i}$ (Eq.~\ref{eq:BO_policy}) in the order $(x,y,z,r_x,r_y,r_z)$, with $1$ denoting nonzero stiffness and $0$ zero stiffness, and $\Gamma_i$ is the motion generator that returns the pose reference of BO $B_i$. The force profile summarizes the commanded wrench, including moment references where applicable (generators in S6.1 to S6.8).}
\label{tab:BO_library}
\addtocounter{table}{-1}
\footnotesize
\setlength{\tabcolsep}{3pt}
\begin{tabular}{>{\raggedright\arraybackslash}p{0.12\linewidth}>{\raggedright\arraybackslash}p{0.18\linewidth}>{\raggedright\arraybackslash}p{0.19\linewidth}>{\raggedright\arraybackslash}p{0.25\linewidth}>{\raggedright\arraybackslash}p{0.17\linewidth}}
\hline
BO & Stiffness pattern & Motion generator $\Gamma_i$ & Force profile & Boundary evidence \\
\hline
Approach            & $(1,1,1,1,1,1)$ & quintic pose interpolation & zero wrench reference & arrival evidence \\
Establish contact   & $(1,1,1,1,1,1)$ & rate-limited quintic advance & zero wrench reference; contact by pose advance & trained contact detector \\
Find hole           & $(1,1,0,1,1,1)$ & base-frame spiral & constant axial force, \SI{9}{\newton} & trained boundary detector \\
Find socket         & $(1,1,0,0,0,1)$ & rotated spiral & axial modulation, \SIrange{3}{6}{\newton}; moment feedback & trained boundary detector \\
Find ROI or screw   & $(0,0,0,1,1,1)$ & measured pose each step & directed lateral force toward the stored goal, \SI{5}{\newton}; axial \SI{3}{\newton}; slew limited & trained boundary detector \\
Follow path         & $(1,1,0,1,1,1)$ & planned lateral reference & constant normal force, \SI{55}{\newton} & planner completion evidence \\
Follow contour      & $(1,1,0,0,0,1)$ & held position & constant normal force, \SI{55}{\newton} & tactile alignment evidence \\
Insert              & $(0,0,0,0,0,0)$ & held & axial \SI{15}{\newton}; quantized oscillatory lateral forces and moments & trained boundary detector \\
Plug                & $(0,0,0,1,1,1)$ & held & axial \SI{30}{\newton}, reduced to \SI{6}{\newton} by moment guard; lateral dither & trained boundary detector \\
Screw               & $(1,1,0,1,1,1)$ & measured pose each step & constant axial force, \SI{35}{\newton} & trained boundary detector \\
Unscrew             & $(1,1,0,1,1,1)$ & measured pose each step & axial ramp to \SI{35}{\newton} at \SI{30}{\newton\per\second} & trained boundary detector \\
Injection           & $(1,1,0,1,1,1)$ & measured pose each step & axial ramp to \SI{3}{\newton} at \SI{3}{\newton\per\second} & trained boundary detector \\
Retract             & $(1,1,0,1,1,1)$ & held & pulsed axial pull, \SI{-9}{\newton}/\SI{-3}{\newton} & withdrawal evidence \\
\hline
\end{tabular}
\end{table}

\subsubsection*{S6.1 Free-motion transport: Approach}
\label{sec:supp_BO_approach}
 
Approach interpolates between the initial and target poses before contact establishment. With the initial position $\bm{p}_{0}\in\mathbb{R}^{3}$ and orientation $\bm{\eta}_{0}\in\mathbb{R}^{4}$, measured at $t_{i}^{0}$, and the goal pose
$(\bm{p}_{g},\bm{\eta}_{g})$, $\bm{p}_{g}\in\mathbb{R}^{3}$, $\bm{\eta}_{g}\in\mathbb{R}^{4}$, the scalar path parameter $\rho_t\in[0,1]$ advances at a rate set by the path length,
\begin{align}
\rho_{t+1}
=
\min
\left(
1,
\;
\rho_{t}
+
\frac{
v_{\max}
\Delta t
}{
\left\|
\bm{p}_{g}
-
\bm{p}_{0}
\right\|_{2}
}
\right),
\label{eq:supp_approach_s}
\end{align}
where $v_{\max}$ is the scalar maximum path speed, and the reference position $\bm{p}_{d}\in\mathbb{R}^{3}$ and unit quaternion $\bm{\eta}_{d}\in\mathbb{R}^{4}$ are generated by interpolating position linearly and
orientation on the unit sphere
\begin{align}
\bm{p}_{d}
&=
\bm{p}_{0}
+
\varsigma
\left(
\rho_{t}
\right)
\left(
\bm{p}_{g}
-
\bm{p}_{0}
\right),
&
\bm{\eta}_{d}
&=
\operatorname{slerp}
\left(
\bm{\eta}_{0},
\bm{\eta}_{g},
\varsigma
\left(
\rho_{t}
\right)
\right),
\label{eq:supp_approach_reference}
\end{align}
Arrival evidence is evaluated from the kinematic residual
\begin{align}
\mathcal{C}_{i}^{+}
:
\quad
\left\|
\bm{p}_{g}
-
\bm{p}
\right\|_{2}
<
\varepsilon_{\mathrm{app}},
\label{eq:supp_approach_completion}
\end{align}
where $\varepsilon_{\mathrm{app}}$ is the scalar arrival tolerance. The endpoint-directed processes use $v_{\max}=\SI{0.05}{\metre\per\second}$ and a \SI{10}{\milli\metre} arrival tolerance. Camera-assisted wiping uses $v_{\max}=\SI{0.03}{\metre\per\second}$ and a \SI{1}{\milli\metre} arrival tolerance. After its path parameter reaches one, wiping adds a bounded integral position correction $k_{\mathrm{int}}\bm{e}^{\mathrm{int}}$, where $\bm{e}^{\mathrm{int}}\in\mathbb{R}^{3}$ is the integral term and $k_{\mathrm{int}}=\SI{2}{\per\second}$ its scalar gain, with each entry of $\bm{e}^{\mathrm{int}}$ clipped to $\pm$\SI{0.010}{\metre\second}. Camera target updates restart interpolation from the last commanded pose.

\subsubsection*{S6.2 Guarded transport: Establish contact}
\label{sec:supp_BO_contact}
 
Establish contact advances toward a surface whose location is uncertain. It
differs from approach in two respects: the path parameter is rate limited in
both velocity and acceleration, and the target is placed beyond the expected
surface so that contact, rather than the end of the reference, interrupts the
motion. The target and direction are confirmed once at
activation,
\begin{align}
\bm{p}_{\mathrm{tgt}}
&=
\bm{p}_{g}
-
\bm{e}_{z}
z_{\mathrm{off}},
&
\bm{e}_{\mathrm{dir},i}
&=
\bm{p}_{\mathrm{tgt}}
-
\bm{p}_{0},
&
d_{\mathrm{dir},i}
&=
\left\|
\bm{e}_{\mathrm{dir},i}
\right\|_{2},
\label{eq:supp_contact_target}
\end{align}
where $\bm{p}_{\mathrm{tgt}}\in\mathbb{R}^{3}$ is the target position, $\bm{e}_{z}\in\mathbb{R}^{3}$ the base-frame vertical unit vector, $z_{\mathrm{off}}$ the scalar process-specific base-frame downward offset given below, $\bm{e}_{\mathrm{dir},i}\in\mathbb{R}^{3}$ the direction vector, and $d_{\mathrm{dir},i}$ its length. The scalar path rate $\dot{\rho}_{t}$ is driven toward its nominal value $\dot{\rho}_{\mathrm{des}}$ in $\rho$
\begin{align}
\dot{\rho}_{t+1}
=
\begin{cases}
\min
\left(
\dot{\rho}_{t}
+
a_{\rho}
\Delta t,
\;
\dot{\rho}_{\mathrm{des}}
\right),
&
\dot{\rho}_{t}
<
\dot{\rho}_{\mathrm{des}},
\\[4pt]
\max
\left(
\dot{\rho}_{t}
-
a_{\rho}
\Delta t,
\;
\dot{\rho}_{\mathrm{des}}
\right),
&
\text{otherwise},
\end{cases}
\label{eq:supp_contact_rate}
\end{align}
where the scalar rate limit $a_{\rho}$, the nominal rate, and the clipped parameter update follow from the scalar maximum linear speed $v_{\mathrm{lin}}^{\max}$ and acceleration $\dot{v}_{\mathrm{lin}}^{\max}$ along the direction $\bm{e}_{\mathrm{dir},i}$
\begin{align}
\dot{\rho}_{\mathrm{des}}
&=
\frac{
v_{\mathrm{lin}}^{\max}
}{
d_{\mathrm{dir},i}
},
&
a_{\rho}
&=
\frac{
\dot{v}_{\mathrm{lin}}^{\max}
}{
d_{\mathrm{dir},i}
},
&
\rho_{t+1}
&=
\operatorname{clip}
\left(
\rho_{t}
+
\dot{\rho}_{t+1}
\Delta t,
0,
1
\right),
\label{eq:supp_contact_sparams}
\end{align}
and the reference is
\begin{align}
\bm{p}_{d}
=
\bm{p}_{0}
+
\varsigma
\left(
\rho_{t}
\right)
\bm{e}_{\mathrm{dir},i}.
\label{eq:supp_contact_reference}
\end{align}
The trained contact detector supplies boundary evidence from the recent interaction history. Once this evidence is accepted, reference advance is suspended. The local normal-force guard in Eq.~\ref{eq:BO_completion_gated} is
\begin{align}
\mathcal{P}_{i}
\left(
\bm{s}_{t}
\right)
=
\left|
f^{K}_{z}
\right|,
\qquad
\gamma_{i}
=
f_{\mathrm{thr}},
\label{eq:supp_contact_completion}
\end{align}
where $f_{\mathrm{thr}}$ is the scalar normal-force threshold. This guard admits contact evidence only after normal engagement, with $f_{\mathrm{thr}}$ equal to \SI{4}{\newton} for insertion and \SI{2}{\newton} for the other processes. The completion event itself comes from the trained detector.
Insertion uses a \SI{30}{\milli\metre} downward target offset and $v_{\mathrm{lin}}^{\max}=\SI{0.02}{\metre\per\second}$. Plugging, screwing, unscrewing, injection, and camera-assisted wiping use a \SI{10}{\milli\metre} offset and $v_{\mathrm{lin}}^{\max}=\SI{0.01}{\metre\per\second}$. All use $\dot{v}_{\mathrm{lin}}^{\max}=\SI{0.20}{\metre\per\square\second}$.

\subsubsection*{S6.3 Search: Find hole and Find socket}
\label{sec:supp_BO_spiral}

Find hole uses a base-frame spiral around the contact position $\bm{p}_c\in\mathbb{R}^{3}$
\begin{align}
\vartheta_t&=\varpi_0(t-t_{i}^{0}),
\qquad r_{\mathrm{sp}}=\min(r_{\mathrm{sp},0}+k_{\mathrm{sp}}\vartheta_t,r_{\mathrm{sp},\max}),\\
\bm{p}_{d}&=\bm{p}_c+(r_{\mathrm{sp}}\cos\vartheta_t,r_{\mathrm{sp}}\sin\vartheta_t,0)^{\mathrm{T}}.
\label{eq:supp_hole_spiral}
\end{align}
Here $\vartheta_t$ is the scalar spiral angle in radians, $r_{\mathrm{sp}}$ the scalar spiral radius, $r_{\mathrm{sp},0}$ and $r_{\mathrm{sp},\max}$ the scalar initial and maximum radii, $\varpi_0$ the scalar nominal angular rate, and $k_{\mathrm{sp}}$ the scalar radial gain that converts angle into radius. Parameters are $r_{\mathrm{sp},0}=\SI{1}{\milli\metre}$, $k_{\mathrm{sp}}=0.001/(2\pi)\,\mathrm{m\,rad^{-1}}$, $r_{\mathrm{sp},\max}=\SI{20}{\milli\metre}$, and $\varpi_0=\SI{1.5}{\radian\per\second}$. Axial stiffness is set to zero and the commanded normal force is \SI{9}{\newton}. Search ends on trained boundary evidence.

Find socket limits the tangential speed of the spiral
\begin{align}
\widehat r_{\mathrm{sp}}&=\min(r_{\mathrm{sp},0}+k_{\mathrm{sp}}\varpi_0(t-t_{i}^{0}),r_{\mathrm{sp},\max}),\\
\varpi&=\min\left(\varpi_0,\frac{v_{\mathrm{tan}}^{\max}}{\widehat r_{\mathrm{sp}}}\right),\\
\vartheta_{t+1}&=\vartheta_t+\varpi\Delta t,\qquad\vartheta_{t_{i}^{0}}=0,\qquad
r_{\mathrm{sp}}=\min(r_{\mathrm{sp},0}+k_{\mathrm{sp}}\vartheta_t,r_{\mathrm{sp},\max}),
\label{eq:supp_spiral_geometry}
\end{align}
where $\widehat r_{\mathrm{sp}}$ is the scalar predicted radius, $\varpi$ the scalar speed-limited angular rate, and $v_{\mathrm{tan}}^{\max}$ the scalar maximum tangential speed, and transforms the offset using the measured orientation $\bm{R}$
\begin{align}
\bm{p}_{d}&=\bm{p}_c+\bm{R}(r_{\mathrm{sp}}\cos\vartheta_t,r_{\mathrm{sp}}\sin\vartheta_t,0)^{\mathrm{T}},\\
p_{d,z}&=p_{z}.
\label{eq:supp_spiral_reference}
\end{align}
where the axial component $p_{d,z}$ of the position reference follows the measured height $p_{z}$ at each control step. The normal-force reference is
\begin{align}
f^{K}_{d,z}
=\operatorname{clip}\left(F_{\mathrm{mid}}+
\varsigma\left(\min(1,(t-t_{i}^{0})/T_{\mathrm{ramp}})\right)
F_{\mathrm{amp}}\sin(2\pi f_{\mathrm{tap}}(t-t_{i}^{0})),F_{\mathrm{low}},F_{\mathrm{high}}\right),
\label{eq:supp_spiral_force}
\end{align}
where $f^{K}_{d,z}$ is the axial component of the desired tool-frame wrench, $F_{\mathrm{mid}}=\SI{4.5}{\newton}$ the scalar mean axial force, $F_{\mathrm{amp}}=\SI{1.5}{\newton}$ the scalar tapping amplitude, $F_{\mathrm{low}}=\SI{3}{\newton}$ and $F_{\mathrm{high}}=\SI{6}{\newton}$ the scalar lower and upper force bounds, $f_{\mathrm{tap}}=\SI{4}{\hertz}$ the scalar tapping frequency, and $T_{\mathrm{ramp}}=\SI{0.2}{\second}$ the scalar ramp duration. The two transverse moment references are
\begin{align}
\mu^{K}_{d,j}=\operatorname{clip}(-k_M\mu^{K}_{j},-\mu_{\lim},\mu_{\lim}),
\qquad j\in\{x,y\},
\label{eq:supp_spiral_moment}
\end{align}
where $\mu^{K}_{j}$ is component $j$ of $\bm{\mu}^{K}$, $\mu^{K}_{d,j}$ its reference, $k_M=0.30$ a scalar gain, and $\mu_{\lim}=\SI{1.5}{\newton\metre}$ the moment limit. Plugging search uses $r_{\mathrm{sp},\max}=\SI{10}{\milli\metre}$, $v_{\mathrm{tan}}^{\max}=\SI{0.10}{\metre\per\second}$, and stiffness entries $(450,450,0,0,0,8)$. The trained socket detector supplies boundary evidence for search completion.

\subsubsection*{S6.4 Directed search: Find screw and align to ROI}
\label{sec:supp_BO_roi}

Screw-head search and injection target alignment slide the tool across the surface toward the stored goal while the axial force keeps it in contact. The search direction and the completion evidence are separate: the planar force is always directed at the goal pose $\bm{T}_g\in SE(3)$ stored in the process definition, and the end of the search is read from the interaction by the trained boundary detector, not from the residual. Both use stiffness entries $(0,0,0,10,10,8)$ and refresh the pose reference from measurement. Screwing computes the planar residual from the translation of $\bm{T}_g^{-1}\bm{T}$. Unscrewing and injection first form the base-frame residual with its base $z$ component set to zero, then rotate it into the measured tool frame
\begin{align}
\bm{e}_{xy}&=(p_{g,x}-p_{x},p_{g,y}-p_{y},0)^{\mathrm{T}},\\
\bm{e}^{K}_{xy}&=\left[\bm{R}^{\mathrm{T}}\bm{e}_{xy}\right]_{xy}.
\label{eq:supp_roi_error}
\end{align}
where $\bm{e}_{xy}\in\mathbb{R}^{3}$ is the base-frame planar residual, $\bm{e}^{K}_{xy}\in\mathbb{R}^{2}$ its tool-frame counterpart, $[\cdot]_{xy}$ takes the first two components, and $p_{g,x}$, $p_{g,y}$ are the components of $\bm{p}_{g}$. The raw planar force command $\bm{f}^{K,\mathrm{raw}}_{d,xy}\in\mathbb{R}^{2}$ is
\begin{align}
\bm{f}^{K,\mathrm{raw}}_{d,xy}
&=\begin{cases}
F_{xy}\bm{e}^{K}_{xy}/\|\bm{e}^{K}_{xy}\|_2,
&\|\bm{e}^{K}_{xy}\|_2>\varepsilon_{\mathrm{dead}},\\
\bm0,&\text{otherwise},
\end{cases}\\
f^{K,\mathrm{raw}}_{d,z}&=\SI{3}{\newton}.
\label{eq:supp_roi_force}
\end{align}
Here $F_{xy}=\SI{5}{\newton}$ is the scalar planar force magnitude, $\varepsilon_{\mathrm{dead}}=\SI{0.5}{\milli\metre}$ the scalar dead band below which no planar force is commanded, and $f^{K,\mathrm{raw}}_{d,z}$ the scalar raw axial force command. Each force component $f^{K}_{d,j,t}$, $j\in\{x,y,z\}$, is updated by
\begin{align}
f^{K}_{d,j,t}=f^{K}_{d,j,t-1}
+\operatorname{clip}(f^{K,\mathrm{raw}}_{d,j}-f^{K}_{d,j,t-1},-r_F\Delta t,r_F\Delta t),
\label{eq:supp_roi_rate_limit}
\end{align}
where $r_F$ is the scalar slew rate of the force command, \SI{10}{\newton\per\second} in the directed search. As the translational stiffness entries are zero, the tool does not track the coordinate $\bm{p}_g$; the surface carries it while the planar force pushes it toward the goal. The search ends where the feature engages: the trained boundary detector reads from the interaction that the bit tip has dropped into the screw head or that the needle has met the target site. A planar tolerance on $\|\bm{e}^{K}_{xy}\|_2$ is not used as an exit condition in any of the three processes. In the benchmark, the hex-screw trials ran with one stored goal per specimen, and the position at which the directed search began varied by up to \SI{15}{\milli\metre} from its mean (S13). The search thus engaged the screw head from different starting offsets without a change of goal. A prescribed goal error was not tested.

\subsubsection*{S6.5 Constrained surface motion: Follow path and Follow contour}
\label{sec:supp_BO_surface}
 
Wiping alternates between lateral path motion and local alignment. Both BOs regulate the prescribed normal force $F_z^{\mathrm{des}}$. Follow path uses planner-generated lateral displacements in base-frame $x$ and $y$, bounded by the surface limits. Cell-to-cell commands pass through a second-order filter with natural frequency \SI{4}{\hertz}, damping ratio 1, speed limit \SI{0.035}{\metre\per\second}, and acceleration limit \SI{0.15}{\metre\per\square\second}. Local cleaning motions use a smooth periodic reference.

Follow contour pauses lateral motion and holds the position reference at the pose recorded on entry. Its stiffness is $\bm{K}_{\mathrm{C},i}=\operatorname{diag}(\bm{k}_{\mathrm{contour}})$ (Eqs.~\ref{eq:BO_stiffness_main}, \ref{eq:supp_wiping_surface_stiffness}).\label{eq:supp_contour_stiffness} The orientation reference is refreshed from the measured pose at each control step. Zero stiffness about the two tilt axes allows contact moments to reorient the tool.

The boundary detector of follow contour (Stage~4) confirms alignment and reports its loss. Follow-path motion resumes when the detector confirms alignment. The measured pose then initializes the path reference and motion filter. During follow path, renewed alignment is requested when the detector reports loss of alignment. After alignment, recovery checks are inhibited for \SI{0.4}{\second}. A check then requires a further dwell of \SI{0.25}{\second} and at least 90\% of the current action duration to have elapsed. These guards reject transient contact loads during alignment and recovery. On recovery entry, the position reference is reset to the measured pose and the current planner action is cleared. After alignment, the planner selects the next path action from the updated pose.

When the planner reports completion (S6.9), the commanded torque is set to zero.

\subsubsection*{S6.6 Engagement: Insert and Plug}
\label{sec:supp_BO_insertion}

Insert sets all six stiffness entries to zero and applies a quantized oscillatory wrench with a \SI{15}{\newton} axial component
\begin{align}
\bm{f}^{K}_{d}
=\bigl(&\operatorname{trunc}(A_f\sin(2\pi(t-t_{i}^{0})/T_f)),
\operatorname{trunc}(A_f\sin(2\pi(t-t_{i}^{0})/T_f)),15,\nonumber\\
&\operatorname{trunc}(A_m\sin(2\pi(t-t_{i}^{0})/T_m)),
\operatorname{trunc}(A_m\sin(2\pi(t-t_{i}^{0})/T_m)),
\operatorname{trunc}(A_z\sin(2\pi(t-t_{i}^{0})/T_m))\bigr)^{\mathrm{T}},
\label{eq:supp_peg_insert_force}
\end{align}
where $\bm{f}^{K}_{d}$ is the desired tool-frame wrench of Eq.~\ref{eq:supp_BO_policy} with the BO index dropped, $\operatorname{trunc}(\cdot)$ rounds its argument toward zero, $T_f=\SI{2.0}{\second}$ and $T_m=\SI{0.4}{\second}$ are the scalar periods of the lateral force and of the moment oscillations, $A_f=\SI{1.1}{\newton}$ is the scalar lateral force amplitude, and $A_m=\SI{1.1}{\newton\metre}$ and $A_z=\SI{2.0}{\newton\metre}$ are the scalar transverse and axial moment amplitudes. The truncation turns the lateral forces and transverse moments into stepped commands with the values $-1$, $0$, and $1$, and the axial moment into one that ranges over $-2$ to $2$. The peg thus receives a sequence of small impulses rather than a smooth oscillation. The trained insertion detector supplies boundary evidence for the engagement endpoint.

Plug retains a held pose reference and stiffness entries $(0,0,0,10,10,8)$. Its force reference is
\begin{align}
\bm{f}^{K}_{d}
=(A_{\mathrm{dith}}\sin(2\pi(t-t_{i}^{0})/T_{\mathrm{dith}}),A_{\mathrm{dith}}\cos(2\pi(t-t_{i}^{0})/T_{\mathrm{dith}}),f^{K}_{d,z},0,0,0)^{\mathrm{T}},
\label{eq:supp_insert_force}
\end{align}
with $A_{\mathrm{dith}}=\SI{0.1}{\newton}$ the scalar lateral dither amplitude and $T_{\mathrm{dith}}=\SI{2.4}{\second}$ its scalar period. The axial command is reduced according to measured transverse moment
\begin{align}
f^{K}_{d,z}=\begin{cases}
\SI{30}{\newton},&\sqrt{(\mu^{K}_{x})^2+(\mu^{K}_{y})^2}\leq\SI{0.8}{\newton\metre},\\
\SI{6}{\newton},&\text{otherwise}.
\end{cases}
\label{eq:supp_insert_guard}
\end{align}
The reduction is internal to the plugging BO. The trained plug detector supplies boundary evidence for the transition to retraction.

\subsubsection*{S6.7 Axial engagement: Screw, Unscrew, and Injection}
\label{sec:supp_BO_screw}

These BOs use stiffness entries $(600,600,0,20,20,12)$ and refresh the desired pose from the measured pose at each control step
\begin{align}
\bm{T}_{d,i}=\bm{T}.
\label{eq:supp_screw_latch}
\end{align}
The wrench reference is axial, with zero moments. Screw commands \SI{35}{\newton} directly. Unscrew ramps from the preceding force command toward \SI{35}{\newton} at \SI{30}{\newton\per\second}. Injection initializes the axial command at zero and ramps toward \SI{3}{\newton} at \SI{3}{\newton\per\second}
\begin{align}
f^{K}_{d,z,t}=f^{K}_{d,z,t-1}
+\operatorname{clip}\left(F_z^{\star}-f^{K}_{d,z,t-1},
-r_F\Delta t,r_F\Delta t\right),
\label{eq:supp_screw_ramp}
\end{align}
where $F_z^{\star}$ is the target axial force and $r_F$ the slew rate of Eq.~\ref{eq:supp_roi_rate_limit}, \SI{30}{\newton\per\second} for unscrewing and \SI{3}{\newton\per\second} for injection. These BOs regulate only the arm's axial engagement and lateral compliance. In screwing and unscrewing, spindle rotation starts when the axial push reaches the screwdriver's trigger force of \SI{35}{\newton} and is not regulated by the BO's force law. In injection, the arm's axial engagement itself advances the needle. The trained process-specific detector supplies boundary evidence marking the end of engagement and admitting retraction.

\subsubsection*{S6.8 Retract}
\label{sec:supp_BO_retract}
 
Retract withdraws the tool from an engaged feature using a pulsed axial reference
\begin{align}
f^{K}_{d,z}
=
\begin{cases}
F^{\uparrow}_{\mathrm{high}},
&
\operatorname{mod}
\left(
(t-t_{i}^{0}),
T_{\mathrm{pulse}}
\right)
<
D
\,
T_{\mathrm{pulse}},
\\
F^{\uparrow}_{\mathrm{low}},
&
\text{otherwise},
\end{cases}
\label{eq:supp_retract_force}
\end{align}
with $F^{\uparrow}_{\mathrm{high}}=\SI{-9}{\newton}$ and $F^{\uparrow}_{\mathrm{low}}=\SI{-3}{\newton}$ the scalar strong and weak pull forces, $T_{\mathrm{pulse}}=\SI{0.5}{\second}$ the scalar pulse period, $c_{\mathrm{duty}}=0.15$ the scalar duty fraction with $c_{\mathrm{duty}}\in[0,1]$, and $\bm{K}_{\mathrm{C},i}=\operatorname{diag}(50,50,0,10,10,8)$ the stiffness matrix, in the units of S6.5. Withdrawal evidence is evaluated from travel relative to the confirmed entry height
\begin{align}
\mathcal{C}_{i}^{+}
:
\quad
\left|
p_{z}
-
p_{z,t_{i}^{0}}
\right|
\geq
\Delta z_{\lim},
\label{eq:supp_retract_completion}
\end{align}
where $p_{z,t_{i}^{0}}$ is the measured height at BO entry and $\Delta z_{\lim}$ the scalar travel limit. The travel limit is \SI{30}{\milli\metre} for plugging, screwing, and unscrewing, \SI{10}{\milli\metre} for injection, and \SI{45}{\milli\metre} for insertion. At completion, the wrench reference is cleared and the commanded torque is set to zero. Wiping ends at the planner completion condition (S6.9) and has no retract.

\subsubsection*{S6.9 Stain perception and stain-guided coverage planning}
\label{sec:supp_wiping_planner}

\paragraph{Surface geometry.}
A wrist-mounted RGB-D camera calibrated to the robot base observes the surface. Depth frames are aligned with the color frames and filtered spatially and temporally. For a local point-cloud patch $\{\bm{m}_k\}_{k=1}^{N_{\mathrm{pt}}}$ around the tool, with $\bm{m}_k\in\mathbb{R}^{3}$, $N_{\mathrm{pt}}\in\mathbb{N}$ the number of points, and $\bar{\bm{m}}\in\mathbb{R}^{3}$ their mean, the covariance $\bm{P}\in\mathbb{R}^{3\times3}$ is
\begin{align}
\bm{P}
=
\frac{1}{N_{\mathrm{pt}}}
\sum_{k=1}^{N_{\mathrm{pt}}}
\left(\bm{m}_k-\bar{\bm{m}}\right)
\left(\bm{m}_k-\bar{\bm{m}}\right)^{\mathrm{T}}.
\label{eq:supp_surface_covariance}
\end{align}
The eigenvector of the smallest eigenvalue of $\bm{P}$ gives the local surface normal. The eigenvalue spread gives a local curvature estimate. Follow contour (S6.5) aligns the tool to these local estimates.

\paragraph{Stain evidence.}
The surface is divided into a grid $\mathcal{H}$ of cells in base-frame $x$ and $y$, shared with the planner. Each visible cell is projected into the color image using the camera calibration and the estimated surface height. Within each projected cell, a dark-pixel mask obtained after smoothing and morphological filtering yields stain intensity, area, and detection confidence. A candidate cell is accepted only if its pixel count, darkness, saturation, area, and confidence pass fixed gates. Candidates are confirmed by accumulating votes over successive valid observations. Only the largest 4-connected cluster above a minimum size is retained, which rejects isolated cells. A stain is located at the cell center in $x$ and $y$ and at the estimated surface height, which approximates its position at cell resolution. Observations for which the visible part of the grid cannot be established are discarded.

\paragraph{Stain belief.}
Each cell $c\in\mathcal{H}$ carries a belief $\bm{b}_c=(I_c,\upsilon_c,A_c,n_c,n^{\star}_c)\in\mathbb{R}^{5}$, where the scalars $I_c$, $\upsilon_c$, and $A_c$ are the stain intensity, detection confidence, and stain area, and the integers $n_c,n^{\star}_c\in\mathbb{N}_0$ the completed and target cleaning passes. The target number of passes increases with intensity up to a fixed per-attempt maximum. Confirmed detections update the belief. A missing detection during a cleaning action, when the tool occludes the stain, preserves the belief. Repeated valid observations without the stain decay the belief and eventually remove it. A cell is marked visited when the measured tool position enters it. A stain is active when $I_c$ exceeds the cleanliness threshold and $n_c<n^{\star}_c$.

\paragraph{Action priority.}
At each decision, the planner selects, in order: (i) a circular cleaning motion if the current cell holds an active stain; (ii) a step toward the best active stain elsewhere, ranked by intensity, confidence, remaining passes, and distance; (iii) at a dead end, a step toward the nearest unvisited cell; and (iv) otherwise, the coverage move of highest reward. The selected action is held and passed to follow path as a lateral reference in the base frame, while follow contour maintains local alignment.

\paragraph{Attempts and revisits.}
After each circular cleaning motion, a cleaning-effectiveness estimate is computed from the contact force, its variance, and the motion duration. The pass count is incremented and the belief is updated. While the stain remains active below its attempt limit, cleaning continues. When the attempt limit is reached, the stain is deferred with its belief retained. It is not marked clean, and the planner moves on. If the camera observes a deferred stain again while the tool is in another cell, its attempt counter is reset and the stain is reactivated.

\paragraph{Completion.}
With $\mathcal{H}_{\mathrm{vis}}\subseteq\mathcal{H}$ the visited cells and $\mathcal{H}_{\mathrm{st}}\subseteq\mathcal{H}$ the cells holding an active or deferred stain, the planner reports completion when
\begin{align}
\frac{|\mathcal{H}_{\mathrm{vis}}|}{|\mathcal{H}|}
\geq
\kappa_{\mathrm{cov}}
\;\wedge\;
\max_{c\in\mathcal{H}_{\mathrm{st}}}
I_c
<
I_{\mathrm{clean}},
\label{eq:supp_wiping_completion}
\end{align}
with the maximum over an empty set taken as zero, $|\cdot|$ the number of cells in a set, the scalar coverage threshold $\kappa_{\mathrm{cov}}\in[0,1]$ set to $\kappa_{\mathrm{cov}}=1$ in the reported trials, and the scalar cleanliness threshold $I_{\mathrm{clean}}=0.15$ on the same scale as $I_c$. Deferred stains therefore also block completion. The process additionally requires that no circular cleaning motion is in progress and that no strong detection has occurred during the preceding \SI{1.5}{\second}. Visiting a cell does not count it as clean. Wiping ends through the camera's assessment of coverage and cleanliness.

\subsection*{S7. Robot measurements and model-based quantities}
\label{sec:supp_pqm_definitions}
 
Ten scalar quantities are computed from the 36-channel interaction stream; nine are functions of the sample $\bm{s}_t$, and $\dot{v}_{\mathrm{lin}}$ of Eq.~\ref{eq:acceleration_magnitude} is obtained offline from consecutive samples of $\bm{v}$,
 
\begin{align}
\bm{y}^{\mathrm{scal}}
=
\left[
\left\|
\bm{f}^{K}
\right\|_2,
\left\|
\bm{\mu}^{K}
\right\|_2,
\left\|
\bm{v}
\right\|_2,
\left\|
\bm{\omega}
\right\|_2,
\dot{v}_{\mathrm{lin}},
E_{\mathrm{KE}},
E_{\mathrm{PE}},
P_{\mathrm{react}},
P_{\mathrm{ext}},
P_{\mathrm{robot}}
\right].
\label{eq:supp_pqm_vector}
\end{align}
 
The ten entries of $\bm{y}^{\mathrm{scal}}\in\mathbb{R}^{10}$ are the norms of the tool-frame force and moment and of the linear and angular velocity, the acceleration magnitude of Eq.~\ref{eq:acceleration_magnitude}, and the energy and power channels of Eq.~\ref{eq:interaction_state}, computed as in Stage~1. The descriptor of S10 uses eight of them (S10.1).
 
The descriptor contains no regime labels, process identifiers, detector confirmations, BO states, scheduler states, or transition weights. These serve only annotation and detector training.
 
\subsection*{S8. Tactile process memory training and boundary inference}
\label{sec:supp_boundary_training}
 
We recorded successful executions of the BOs of Table~S1 on the teaching specimen of each process (Table~S5), with different starting poses and hole, socket, and screw locations. The recordings per detector (Table~S3) cover the variability of the interaction stream, for example force spikes and the course of the potential and kinetic energy. Each recording holds the interaction sample at \SI{1}{\kilo\hertz}. Windows of $L=500$ samples (Table~S2) form the BiLSTM input.

Each detector is trained for one event of one process. For every demonstration, the expert marked the event time on the recorded force, velocity, energy, and joint-torque signals, looking for the sudden change in force, potential energy, or kinetic energy that marks the end of a BO. When contact is established, for instance, the force along the tool $z$ axis spikes while $E_{\mathrm{KE}}$ and $E_{\mathrm{PE}}$ stop changing. At the end of screwing, the screw stops rotating and the torque of the electric screwdriver is transferred to the end effector. The moments then spike, and the kinetic energy drops since the screw is no longer driven. Samples within a fixed positive segment beginning at the marked time were labeled $1$, earlier samples $0$, and samples after the segment were discarded. Complete executions were assigned to training (about 80\%) and validation (about 20\%) sets before window extraction, so that overlapping windows from one execution could not appear in both sets.
 
For execution \(r\), overlapping windows were extracted at the training stride as
 
\begin{align}
\bm{S}^{(r)}_{t}
=
\left[
\bm{s}^{(r)}_{t-L+1},
\ldots,
\bm{s}^{(r)}_{t}
\right],
\end{align}
where $\bm{S}^{(r)}_{t}$ is the window of Eq.~\ref{eq:state_history_window} formed from the samples $\bm{s}^{(r)}_{t}$ of execution $r$ (Eq.~\ref{eq:execution_record}), ending at sample $t$.
 
Missing values were filled before windowing. A window is labeled by the annotation at its final sample, $\beta^{\star}_{\varkappa}=\mathrm{label}(t_\varkappa)\in\{0,1\}$, where $t_\varkappa$ is the index of the final sample of window $\varkappa$. The window length is independent of the length of the positive segment.

For each layer and direction, the LSTM recurrence is
\begin{align}
\bm{\zeta}^{\mathrm{in}}_\nu&=\sigma(\bm{W}^{\mathrm{in}}\bm{c}^{\mathrm{in}}_\nu+\bm{V}^{\mathrm{in}}\bm{h}_{\mathrm{prev}}+\bm{b}^{\mathrm{in}}),\\
\bm{\zeta}^{\mathrm{fg}}_\nu&=\sigma(\bm{W}^{\mathrm{fg}}\bm{c}^{\mathrm{in}}_\nu+\bm{V}^{\mathrm{fg}}\bm{h}_{\mathrm{prev}}+\bm{b}^{\mathrm{fg}}),\\
\bm{\zeta}^{\mathrm{cd}}_\nu&=\tanh(\bm{W}^{\mathrm{cd}}\bm{c}^{\mathrm{in}}_\nu+\bm{V}^{\mathrm{cd}}\bm{h}_{\mathrm{prev}}+\bm{b}^{\mathrm{cd}}),\\
\bm{\zeta}^{\mathrm{out}}_\nu&=\sigma(\bm{W}^{\mathrm{out}}\bm{c}^{\mathrm{in}}_\nu+\bm{V}^{\mathrm{out}}\bm{h}_{\mathrm{prev}}+\bm{b}^{\mathrm{out}}),\\
\bm{\psi}_\nu&=\bm{\zeta}^{\mathrm{fg}}_\nu\odot\bm{\psi}_{\mathrm{prev}}+\bm{\zeta}^{\mathrm{in}}_\nu\odot\bm{\zeta}^{\mathrm{cd}}_\nu,\\
\bm{h}_\nu&=\bm{\zeta}^{\mathrm{out}}_\nu\odot\tanh(\bm{\psi}_\nu),
\label{eq:supp_bilstm_recurrence}
\end{align}
where $\nu$ is the window position, $\bm{c}^{\mathrm{in}}_\nu\in\mathbb{R}^{n_{\mathrm{in}}}$ is the layer input at that position, $\bm{\zeta}^{\mathrm{in}}_\nu,\bm{\zeta}^{\mathrm{fg}}_\nu,\bm{\zeta}^{\mathrm{cd}}_\nu,\bm{\zeta}^{\mathrm{out}}_\nu\in\mathbb{R}^{n_{\mathrm{h}}}$ are the input gate, forget gate, candidate cell, and output gate, $\bm{\psi}_\nu,\bm{h}_\nu\in\mathbb{R}^{n_{\mathrm{h}}}$ are the cell and hidden states, $\bm{\psi}_{\mathrm{prev}},\bm{h}_{\mathrm{prev}}\in\mathbb{R}^{n_{\mathrm{h}}}$ are their values at the predecessor position, $\bm{W}^{\mathrm{in}},\bm{W}^{\mathrm{fg}},\bm{W}^{\mathrm{cd}},\bm{W}^{\mathrm{out}}\in\mathbb{R}^{n_{\mathrm{h}}\times n_{\mathrm{in}}}$ and $\bm{V}^{\mathrm{in}},\bm{V}^{\mathrm{fg}},\bm{V}^{\mathrm{cd}},\bm{V}^{\mathrm{out}}\in\mathbb{R}^{n_{\mathrm{h}}\times n_{\mathrm{h}}}$ are the learned input and recurrent weight matrices, $\bm{b}^{\mathrm{in}},\bm{b}^{\mathrm{fg}},\bm{b}^{\mathrm{cd}},\bm{b}^{\mathrm{out}}\in\mathbb{R}^{n_{\mathrm{h}}}$ are the learned bias vectors, and $\odot$ is the elementwise product. Here the logistic function $\sigma(\cdot)$ of Eq.~\ref{eq:boundary_probability} acts elementwise, and the integers $n_{\mathrm{in}}$ and $n_{\mathrm{h}}$ are the layer input width and the number of hidden units per direction. Parameters are separate for each layer and direction. The predecessor is $\nu-1$ in the forward direction and $\nu+1$ in the backward direction, with zero initial hidden and cell states. The first layer receives the 36-channel interaction sample, so $n_{\mathrm{in}}=36$. Subsequent layers receive the concatenated directional outputs of the preceding layer, so $n_{\mathrm{in}}=2n_{\mathrm{h}}$.

The final-position output of the top layer supplies the linear readout
\begin{align}
\iota_{ij,\varkappa}&=\bm{\theta}^{\mathrm{ro}}_{ij}[\overrightarrow{\bm{h}}^{(\varkappa)}_{i,L};\overleftarrow{\bm{h}}^{(\varkappa)}_{i,L}]+b_{ij},
&\beta_{ij,\varkappa}&=\sigma(\iota_{ij,\varkappa}),
\label{eq:supp_bilstm_logit}
\end{align}
where $\overrightarrow{\bm{h}}^{(\varkappa)}_{i,L},\overleftarrow{\bm{h}}^{(\varkappa)}_{i,L}$ are the directional hidden states of Eq.~\ref{eq:bilstm_window_readout} computed on window $\varkappa$, stacked by $[\cdot;\cdot]$. The readout weight $\bm{\theta}^{\mathrm{ro}}_{ij}$ and bias $b_{ij}$ of Eq.~\ref{eq:boundary_probability} give the logit $\iota_{ij,\varkappa}\in\mathbb{R}$ of window $\varkappa$ and its evidence $\beta_{ij,\varkappa}$. Hidden and cell states are not carried between windows.

The training objective is positive-class-weighted binary cross-entropy
\begin{align}
\mathcal{L}_{ij}
&=-\frac{1}{N_{\mathrm{b}}}\sum_{\varkappa=1}^{N_{\mathrm{b}}}
\left[c^{\mathrm{cls}}_{ij}\beta^{\star}_{\varkappa}\log\beta_{ij,\varkappa}
+(1-\beta^{\star}_{\varkappa})\log(1-\beta_{ij,\varkappa})\right],
&c^{\mathrm{cls}}_{ij}&=\frac{Z_{ij}^{-}}{Z_{ij}^{+}},
\label{eq:supp_binary_cross_entropy}
\end{align}
where $\mathcal{L}_{ij}$ is the scalar loss, $N_{\mathrm{b}}\in\mathbb{N}$ is the number of windows in a minibatch, indexed by $\varkappa$, $c^{\mathrm{cls}}_{ij}>0$ is the positive-class weight, and the integers $Z_{ij}^{-}$ and $Z_{ij}^{+}$ count negative and positive training windows. Each model consists of an input layer, two BiLSTM layers with $n_{\mathrm{h}}=64$ hidden units per direction, and the linear output layer of Eq.~\ref{eq:supp_bilstm_logit}. Parameters are optimized with Adam at a learning rate of $0.001$ for up to 100 epochs, with gradient norm clipped to 1, using training windows only. At run time the evidence is smoothed by the moving average of Eq.~\ref{eq:smoothed_boundary} and compared with the acceptance level $\delta_{ij}$ (Table~S3). The validation executions served model selection, not independent testing. Precision, recall, and $F_1$ were computed on them over a range of decision thresholds, and the acceptance level $\delta_{ij}$ of each transition was set with this evaluation in hand. The independent evaluation is the robot benchmark of S13. None of its 125 trials entered training or validation. Every detector, threshold, and scheduler setting was fixed beforehand, and no outcome was fed back into any setting. The trials on the teaching specimen of a process ran on an object seen in teaching, the others on specimens not used for teaching (Table~S5).
 
Each monitored event has its own encoder and readout. A readout is evaluated only while the process state lies in $\mathcal{Q}_{ij}$ (Eq.~\ref{eq:evidence_availability}). Detector windows and counters follow the reset rules of S9.
 
A low acceptance level makes an admissible transition fire earlier. It cannot open a transition that the process state does not allow.
 
\begin{center}
\small
\textbf{Table S2. Tactile process memory and scheduler parameters.}\\[0.4em]
 
\begin{longtable}{
>{\raggedright\arraybackslash}p{0.28\linewidth}
>{\raggedright\arraybackslash}p{0.20\linewidth}
>{\raggedright\arraybackslash}p{0.42\linewidth}
}
\hline
\textbf{Parameter} &
\textbf{Value or range} &
\textbf{Function}
\\
\hline
\endfirsthead
 
\hline
\textbf{Parameter} &
\textbf{Value or range} &
\textbf{Function}
\\
\hline
\endhead
 
Window length \(L\) &
\(500\) samples &
Observed tactile history supplied to the temporal encoder
\\
 
Window stride &
\(10\) samples &
Spacing between consecutive training windows
\\
 
BiLSTM depth &
\(2\) layers &
Temporal encoder depth
\\
 
Hidden units &
\(64\) per direction &
Recurrent model capacity
\\
 
Dropout &
\(0.1\)--\(0.3\) &
Training regularization
\\
 
Optimizer &
Adam &
Parameter optimization
\\
 
Learning rate &
\(10^{-3}\) &
Gradient step size
\\
 
Epochs &
up to \(100\) &
Training length per detector
\\
 
Batch size &
\(16\)--\(64\) windows &
Number of windows per update
\\
 
Evaluation stride \(N_{\mathrm{s}}\) &
\(10\) samples &
Spacing between successive evidence evaluations at run time
\\
 
Acceptance level \(\delta_{ij}\) &
Per detector (Table~S3) &
Converts smoothed evidence into a completion event; set per transition and per process
\\
 
Moving-average length \(N_{ij}\) &
Per detector, \(2\)--\(10\) (Table~S3) &
Number of successive evaluations averaged in Eq.~\eqref{eq:smoothed_boundary}
\\
 
Blend duration \(T_{ij}\) &
\(0.1\) or \SI{1.0}{\second} &
Duration of command transfer between neighboring BOs; the shorter value is used only for contact-preserving transitions
\\
 
Transition steepness \(\ell\) &
\(12\) &
Slope of the logistic transition coefficient in Eq.~\eqref{eq:transition_coefficient}
\\
 
\hline
\end{longtable}
\end{center}

\begin{center}
\small
\textbf{Table S3. Teaching-data inventories and completion-detector settings.}\\[0.4em]
\begin{minipage}{0.96\linewidth}
\footnotesize
Every detector reads the full 36-channel interaction sample with $L=500$ and evaluates every $N_{\mathrm{s}}=10$ samples. Whole recordings were divided into fitting and validation sets near 80/20. The listed $\delta_{ij}$ and $N_{ij}$ were in force during the benchmark of S13. $N_{ij}$ counts successive detector evaluations, and $T_{ij}$ is the blend duration of the outgoing transition, not the input-history duration.
\end{minipage}\\[0.4em]

\begin{longtable}{
>{\raggedright\arraybackslash}p{0.19\linewidth}
>{\raggedright\arraybackslash}p{0.11\linewidth}
>{\raggedright\arraybackslash}p{0.22\linewidth}
>{\raggedright\arraybackslash}p{0.15\linewidth}
>{\raggedright\arraybackslash}p{0.10\linewidth}
>{\raggedright\arraybackslash}p{0.08\linewidth}
}
\hline
\textbf{Detector (use)} & \textbf{Recordings, minutes} & \textbf{Annotated event} & \textbf{Teaching specimen} & \textbf{$\delta_{ij}$, $N_{ij}$} & \textbf{$T_{ij}$ (s)} \\
\hline
\endfirsthead
\hline
\textbf{Detector (use)} & \textbf{Recordings, minutes} & \textbf{Annotated event} & \textbf{Teaching specimen} & \textbf{$\delta_{ij}$, $N_{ij}$} & \textbf{$T_{ij}$ (s)} \\
\hline
\endhead
Establish contact (shared) & 31, 0.7 & Contact completion & aluminum surface & 0.20, 2 & 0.1 or 1.0 (a) \\
Find hole (insertion) & 29, 2.9 & Hole found & short peg and hole block & 0.030, 2 & 1.0 \\
Insert (insertion) & 77, 31.2 & Peg seated & short peg and hole block & 0.30, 5 & 1.0 \\
Find socket (plugging) & 26, 9.9 & Socket engagement & USB-A socket & 0.95, 2 & 1.0 \\
Plug (plugging) & 74, 7.9 & Plugging completion & USB-A socket & 0.999, 5 & 1.0 \\
Target search (screwing and unscrewing, shared) & 8, 3.9 & Target-search completion & hex 6.20 screw & 0.05, 2 & 0.1 \\
Screw (screwing) & 22, 4.7 & Screwing completion & hex 6.20 screw & 0.60, 10 & 1.0 \\
Unscrew (unscrewing) & 38, 4.0 & Unscrewing completion & hex 6.20 screw & 0.39, 4 & 1.0 \\
Inject (injection) & 11, 1.1 & Injection completion & vein phantom & 0.10, 2 & 1.0 \\
Follow-contour alignment (wiping) & 10, 7.4 & Tool aligned with the surface & planar surface & 0.90, 5 & 1.0 \\
\hline
\end{longtable}
\begin{minipage}{0.96\linewidth}
\footnotesize
(a) The blend from contact into search lasts \SI{1.0}{\second} for plugging and insertion and \SI{0.1}{\second} for screwing, unscrewing, injection, and wiping. The blend from approach into contact is a different transition.
Each event time was marked where the expert judged the basic operation complete.
\end{minipage}
\end{center}
 
\subsection*{S9. Continuous transition scheduler}
\label{sec:supp_scheduler}
 
For each admissible transition $(i,j)$, the scheduler keeps one transition state from the set $\mathcal{V}_{ij}$
\begin{align}
\mathcal{V}_{ij}
=
\left\{
\mathrm{inactive},
\mathrm{monitoring},
\mathrm{blending},
\mathrm{completed}
\right\}.
\end{align}
 
A detector is evaluated in the states $\mathcal{Q}_{ij}$ of Eq.~\eqref{eq:evidence_availability}, incoming blend states included. A confirmed completion starts the blend once the process state admits it and the guards of Eq.~\eqref{eq:BO_completion_gated} hold.
 
During the blend, the scheduler updates $u_{ij}$, $\alpha_{ij}$, and the weights $w_i$, $w_j$ of Eqs.~\eqref{eq:normalized_transition_time} to \eqref{eq:neighbor_weights} at every control cycle. Once a transition has begun, the evidence no longer affects the weights, so a drop in evidence does not reverse the blend. A later completion event can start the next transition.
 
At each control cycle, the scheduler produces the active BO index $i_t$, the weights $\bm{w}_t$, and the event set $\mathcal{F}_t$, updated recursively from $\mathcal{F}_{t-1}$, which holds the confirmed completions and the transition start times. It reads the smoothed evidence $\bar{\beta}_{ij,t}$ of Eq.~\eqref{eq:smoothed_boundary} for every transition in $E_p$ and the event set $\mathcal{F}_{t-1}$ of the previous cycle. If no further transition starts before the blend ends, the incoming BO runs alone. Its detector may already hold samples from the blend.

The evidence windows, running averages, and confirmed completions of every detector are reset at the start of each execution. The plugging detectors are also reset on entry to each monitored phase. A confirmed completion stays confirmed until this reset.
 
\subsection*{S10. Descriptor construction and visualization diagnostics}
\label{sec:supp_descriptor_details}

\subsubsection*{S10.1 Tactile process descriptor}
\label{sec:descriptor_construction}

The phase analysis uses eight of the ten interaction scalars of Eq.~\ref{eq:supp_pqm_vector}, in the order
\begin{align}
\bm{y}^{\mathrm{desc}}=\bigl[
\|\bm{f}^{K}\|_2,\|\bm{\mu}^{K}\|_2,
\|\bm{v}\|_2,\|\bm{\omega}\|_2,
\dot{v}_{\mathrm{lin}},E_{\mathrm{KE}},E_{\mathrm{PE}},P_{\mathrm{react}}
\bigr]^{\mathrm{T}}\in\mathbb{R}^{8},
\label{eq:pqm_vector}
\end{align}
with the symbols of Eq.~\ref{eq:supp_pqm_vector}. Position, orientation, the task-relative error, and the single force and moment components are left out, so the descriptor does not encode where a specimen sits. $P_{\mathrm{ext}}$, $P_{\mathrm{robot}}$, and the joint torques are left out as well. Missing values are replaced by zero.

Target search and the critical phase are analyzed separately. The recorded BO state identifies the samples of each phase. For trial $r$ and phase $\varphi\in\{\text{search},\text{critical}\}$, the selected channel sequence is
\begin{align}
\bm{Y}^{(r,\varphi)}
=\left[\bm{y}^{(r,\varphi)}_1,\ldots,\bm{y}^{(r,\varphi)}_{T_{r,\varphi}}\right]^{\mathrm{T}}
\in\mathbb{R}^{T_{r,\varphi}\times8},
\label{eq:regime_trajectory}
\end{align}
where $T_{r,\varphi}\in\mathbb{N}$ is the number of samples of phase $\varphi$ in trial $r$ and $\bm{y}^{(r,\varphi)}_j\in\mathbb{R}^{8}$ is its $j$th sample. Each phase is resampled on a normalized sample index
\begin{align}
\xi_j^{(r,\varphi)}&=\frac{j-1}{T_{r,\varphi}-1},\qquad j=1,\ldots,T_{r,\varphi},
\label{eq:normalized_regime_time}\\
\xi_k&=\frac{k-1}{n_{\mathrm{g}}-1},\qquad k=1,\ldots,n_{\mathrm{g}},\qquad n_{\mathrm{g}}=120,
\label{eq:normalized_grid}
\end{align}
where $\xi_j^{(r,\varphi)}\in[0,1]$ is the normalized index of sample $j$, $\xi_k\in[0,1]$ is the $k$th grid point, and $n_{\mathrm{g}}\in\mathbb{N}$ is the number of grid points. Each channel is linearly interpolated onto this grid. A phase containing one sample is repeated across the grid. A phase with no samples is excluded from that phase analysis. The resulting array and flattened descriptor are
\begin{align}
\widetilde{\bm{Y}}^{(r,\varphi)}&=\mathcal{I}_{120}(\bm{Y}^{(r,\varphi)})\in\mathbb{R}^{120\times8},
\label{eq:interpolated_regime}\\
\bm{d}^{(r,\varphi)}&=\operatorname{vec}_{\mathrm{row}}(\widetilde{\bm{Y}}^{(r,\varphi)})\in\mathbb{R}^{960},
\label{eq:descriptor_vectorization}
\end{align}
where $\mathcal{I}_{120}$ interpolates each channel linearly onto the $n_{\mathrm{g}}=120$ grid points and $\operatorname{vec}_{\mathrm{row}}$ flattens the array row by row, so the eight channels of each grid point are consecutive in the descriptor $\bm{d}^{(r,\varphi)}$.

Standardization is fitted separately to the analyzed trials of each phase. For coordinate $l=1,\ldots,960$
\begin{align}
\bar{d}_{\varphi,l}&=\frac{1}{N^{\mathrm{trial}}_{\varphi}}\sum_{r=1}^{N^{\mathrm{trial}}_{\varphi}}d_l^{(r,\varphi)},\\
d^{\mathrm{sd}}_{\varphi,l}&=\sqrt{\frac{1}{N^{\mathrm{trial}}_{\varphi}}\sum_{r=1}^{N^{\mathrm{trial}}_{\varphi}}(d_l^{(r,\varphi)}-\bar{d}_{\varphi,l})^2},\\
c^{\mathrm{sc}}_{\varphi,l}&=\begin{cases}1,&d^{\mathrm{sd}}_{\varphi,l}<10^{-12},\\d^{\mathrm{sd}}_{\varphi,l},&\text{otherwise},\end{cases}
\label{eq:descriptor_scaling_parameters}\\
\widehat d_l^{(r,\varphi)}&=(d_l^{(r,\varphi)}-\bar{d}_{\varphi,l})/c^{\mathrm{sc}}_{\varphi,l},
\label{eq:descriptor_standardization}
\end{align}
where $N^{\mathrm{trial}}_{\varphi}\in\mathbb{N}$ is the number of analyzed trials of phase $\varphi$, $d_l^{(r,\varphi)}\in\mathbb{R}$ is coordinate $l$ of $\bm{d}^{(r,\varphi)}$, $\bar{d}_{\varphi,l}\in\mathbb{R}$ and $d^{\mathrm{sd}}_{\varphi,l}\geq0$ are its mean and standard deviation across those trials, $c^{\mathrm{sc}}_{\varphi,l}>0$ is the clipped scale, and $\widehat d_l^{(r,\varphi)}$ is the standardized coordinate. The phase-specific standardized descriptor matrix is centered and decomposed by singular value decomposition. Its first two right singular vectors define the plotted coordinates
\begin{align}
\bm{U}_{\varphi,2}&=[\bm{u}_{\varphi,1},\bm{u}_{\varphi,2}]\in\mathbb{R}^{960\times2},
\label{eq:pca_basis}\\
\bm{z}^{(r,\varphi)}&=\bm{U}_{\varphi,2}^{\mathrm{T}}
(\widehat{\bm{d}}^{(r,\varphi)}-\overline{\widehat{\bm{d}}}_{\varphi})\in\mathbb{R}^{2},
\label{eq:pca_phase_descriptor}
\end{align}
where $\bm{u}_{\varphi,1},\bm{u}_{\varphi,2}\in\mathbb{R}^{960}$ are the first two right singular vectors, $\bm{U}_{\varphi,2}$ is the basis matrix, $\widehat{\bm{d}}^{(r,\varphi)}\in\mathbb{R}^{960}$ is the standardized descriptor with entries $\widehat d_l^{(r,\varphi)}$, $\overline{\widehat{\bm{d}}}_{\varphi}\in\mathbb{R}^{960}$ is its mean over the analyzed trials of phase $\varphi$, and $\bm{z}^{(r,\varphi)}$ holds the plotted coordinates. The search and critical-phase panels have independently fitted standardization and PCA bases. Process and specimen labels enter only afterwards, for display and for the statistical comparison.

\subsubsection*{S10.2 Normalization and coordinate dependence}
\label{sec:descriptor_invariance}

Resampling gives every phase the same number of grid points on a normalized sample index, not on absolute duration. The channel values themselves are kept. A change in execution speed or in the relative dwell within a phase therefore changes the resampled sequence.

Position and orientation are not descriptor channels, but the potential energy depends on the recorded height. The force, moment, velocity, and acceleration norms do not change under a rotation of the frame. The descriptor is therefore not invariant to workpiece placement or to how the operation was executed.

Standardization uses the mean and standard deviation across trials at each coordinate. Single trials are not normalized to unit force or unit energy.

\subsubsection*{S10.3 Cohort, projection, and statistical comparison}

The cohort contains the ten trials of each of the twelve endpoint-directed specimens and the five wiping trials, giving 125 critical-phase descriptors. Trials are not filtered by success. Target-search analysis includes 119 trials. Six lack recorded samples for that phase.

The variance fraction associated with principal component $j$ is
\begin{align}
\bar{\lambda}_{\varphi,j}=\frac{\lambda_{\varphi,j}^{2}}{\sum_l\lambda_{\varphi,l}^{2}},
\label{eq:supp_pca_variance}
\end{align}
where $\bar{\lambda}_{\varphi,j}\in[0,1]$ is the variance fraction of component $j$ and $\lambda_{\varphi,l}\geq0$ are the singular values of the centered standardized matrix. Critical-phase PC1 and PC2 explain 20\% and 18\%, respectively (38\% together). Search PC1 and PC2 explain 31\% and 19\% (50\% together).

The PERMANOVA statistics for these panels use Euclidean distances between their two-dimensional PCA coordinates
\begin{align}
\Delta^{(\varphi)}_{rs}=\|\bm{z}^{(r,\varphi)}-\bm{z}^{(s,\varphi)}\|_2,
\label{eq:supp_pca_distance}
\end{align}
where $\Delta^{(\varphi)}_{rs}\geq0$ is the distance between trials $r$ and $s$ of phase $\varphi$. With 999 process-label permutations, the critical phase gives $R^2=0.94$ and $P=0.001$. Target search gives $R^2=0.72$ and $P=0.001$. 

\subsection*{S11. Throughput and success-rate definitions}
 
For each specimen--process group $g$, the statistics are computed on the critical-phase interval $[t^{\mathrm{crit},0}_r,t^{\mathrm{crit},1}_r]$ of each attempt $r$, where $t^{\mathrm{crit},0}_r$ and $t^{\mathrm{crit},1}_r$ are the start and end times of the critical-phase BO. Let $\mathcal{S}_g$ be the set of successful attempts, $N^{\mathrm{succ}}_g=|\mathcal{S}_g|$, and $\mathcal{T}_g$ the set of all recorded attempts, with $N^{\mathrm{att}}_g=|\mathcal{T}_g|$. Cycle time, throughput, and success rate are
\begin{equation}
\begin{aligned}
C_r
&=
t^{\mathrm{crit},1}_r-t^{\mathrm{crit},0}_r
\quad[\mathrm{s}],
&
H^{\mathrm{crit}}_g
&=
\frac{N^{\mathrm{succ}}_g}{\sum_{r\in\mathcal{T}_g}C_r}
\quad[\mathrm{s}^{-1}],
&
\mathcal{J}_g
&=
\frac{N^{\mathrm{succ}}_g}{N^{\mathrm{att}}_g}
\quad[-].
\end{aligned}
\label{eq:kpi_action_time_success}
\end{equation}
Here $C_r$ is the critical-phase time of attempt $r$, $H^{\mathrm{crit}}_g$ the throughput in successful pieces per second of critical-phase time, and $\mathcal{J}_g$ the success rate of the group, as $\mathcal{J}$ of Eq.~\ref{eq:objective}. The denominator of $H^{\mathrm{crit}}_g$ sums the critical-phase times of successful and failed attempts. Approach, contact, search, and retract are not counted. Multiplication by 60 gives the per-minute value compared with $H_p$ of Eq.~\ref{eq:throughput}.

Wiping is reported as tool path executed in contact, since a trial count would weight a short and a long path equally. For wiping recording $r$, the tool-path length $\ell^{\mathrm{wipe}}_r$ of the critical phase and the recording duration $T^{\mathrm{wipe}}_r$ are
\begin{equation}
\ell^{\mathrm{wipe}}_r
=
\sum_{k}
\left\|\bm{p}_{r,k+1}-\bm{p}_{r,k}\right\|_2
\quad[\mathrm{m}],
\qquad
T^{\mathrm{wipe}}_r
=
t_{\mathrm{last},r}-t_{\mathrm{first},r}
\quad[\mathrm{s}],
\label{eq:kpi_wiping_length}
\end{equation}
where $\bm{p}_{r,k}\in\mathbb{R}^{3}$ is the $k$th position sample of the critical phase of recording $r$, $t_{\mathrm{first},r}$ and $t_{\mathrm{last},r}$ are the times of its first and last recorded samples, and the sum runs over consecutive samples of the critical phase. $\ell^{\mathrm{wipe}}_r$ is thus the travelled distance, not the displacement between start and end. The recorded wiping-path throughput is
\begin{equation}
H_{\mathrm{wipe}}
=
60\,
\frac{\sum_r \ell^{\mathrm{wipe}}_r}{\sum_r T^{\mathrm{wipe}}_r}
\quad[\mathrm{m\,min^{-1}}],
\label{eq:kpi_wiping_throughput}
\end{equation}
with both sums over the wiping recordings. The time includes approach, contact, alignment, and pauses. Repeated passes count repeatedly, and no correction is made for tool width or overlap.

\subsection*{S12. Experimental platform}
\label{sec:supp_platform}
 
The robot is a torque-controlled Franka Research Robot with seven joints. The controller runs at \SI{1}{\kilo\hertz}, and all measurements are recorded synchronously.
 
Each trial records the interaction sample of Eq.~\ref{eq:interaction_state} together with the quantities listed in Stage~1.

The tool frame and the tool mass were calibrated before data collection. Only wiping uses the wrist-mounted RGB-D camera (Intel RealSense D435), calibrated to the robot base. The process-structure analysis uses the interaction histories, not images.
 
\subsection*{S13. Experimental objects, processes, and data division}
\label{sec:supp_dataset}
 
The six processes are screwing, unscrewing, plugging, insertion, injection, and wiping. Within each process, the benchmark specimens differ in geometry, connector or fastener type, material, tolerance, or surface geometry (Table~S5).
Each benchmark trial started from a random pose and approached a random pose in the vicinity of the region of interest. For all specimens except the wood-screw block, the specimen itself stayed in one placement. The wood-screw trials of screwing and unscrewing used a different screw position on the block in each trial, drawn from six pilot holes spread over the block, with the stored goal pose updated to the chosen hole before each trial. In plugging and insertion, the contact position from which the spiral search started lay at a different lateral offset from the socket or hole in each trial, within the search radius of \SI{10}{\milli\metre} for plugging and \SI{20}{\milli\metre} for insertion (S6.3). These trials thus cover offset targets as well as different specimens. The measured pose at which search began varied within each specimen group with a root-mean-square position deviation of \SIrange{3}{5}{\milli\metre} for plugging and insertion, \SIrange{6}{7}{\milli\metre} for injection, \SIrange{2}{7}{\milli\metre} for the hex screws, and \SIrange{63}{68}{\milli\metre} for the wood screw across its six holes. In wiping, follow contour (search) and follow path (critical phase) alternate within one execution. Its transition poses were therefore taken at every transition between the two and centered per recording and direction. The disturbed-surface recording contained 47 search-to-critical-phase and 46 critical-phase-to-search transitions with root-mean-square position deviations of \SI{65.1}{\milli\metre} and \SI{59.2}{\milli\metre} and orientation deviations of \SI{19.3}{\degree} and \SI{19.1}{\degree}. The curved-surface recording contained three and four transitions with \SI{19.7}{\milli\metre} and \SI{33.5}{\milli\metre} and \SI{0.8}{\degree}. The two planar recordings contained one transition each. These repetitions are correlated samples of one execution, not independent trials. Their spread includes the planned motion across the surface. All deviations were measured from the recordings. No perturbation range was prescribed. The hole, socket, and screw locations were otherwise varied only in the recordings used to train the boundary detectors (S8).
 
Process graphs and BO parameters were fixed before the benchmark and not tuned to any specimen or trial (S8). The benchmark outcomes per process, the specimens, and the failed trials are given in Tables~\ref{tab:benchmark}, \ref{tab:specimens}, and \ref{tab:failures}.

\begin{table}
\centering
\renewcommand{\thetable}{S4}
\small
\caption{\textbf{Benchmark processes, specimens, and outcomes.} Factory-level success counts of the Teachable Robot. One model was used per process, without retraining between specimens.}
\label{tab:benchmark}
\vspace{3pt}
\begin{tabular}{@{}llrr@{}}
\toprule
\textbf{Process} & \textbf{Specimens} & \textbf{Success} & \textbf{Rate} \\
\midrule
Injection & muscle, vein & 20/20 & 100\% \\
Wiping & planar, curved, inclined, disturbed surface & 5/5 & 100\% \\
Screwing & hex 6.12, hex 6.20, wood TX10.12 & 29/30 & 97\% \\
Insertion & short peg, thin peg & 19/20 & 95\% \\
Plugging & USB, Ethernet & 18/20 & 90\% \\
Unscrewing & hex 6.12, hex 6.20, wood TX10.12 & 24/30 & 80\% \\
\midrule
All & 16 specimens & 115/125 & 92\% \\
\bottomrule
\end{tabular}
\addtocounter{table}{-1}
\end{table}
 
\begin{table}
\centering
\renewcommand{\thetable}{S5}
\small
\caption{\textbf{Benchmark and teaching specimens.} Geometry, material, and tolerance of each specimen.}
\label{tab:specimens}
\vspace{3pt}
\scriptsize
\begin{tabular}{@{}>{\raggedright\arraybackslash}p{0.17\linewidth}>{\raggedright\arraybackslash}p{0.13\linewidth}>{\raggedright\arraybackslash}p{0.38\linewidth}>{\raggedright\arraybackslash}p{0.24\linewidth}@{}}
\toprule
\textbf{Process} & \textbf{Specimen} & \textbf{Geometry and material} & \textbf{Tolerance or condition} \\
\midrule
Plugging & USB-A & commercial USB-A plug and socket & force settings in S6 \\
Plugging & Ethernet & commercial RJ45 plug and socket & force settings in S6 \\
Insertion & short peg & \SI{5}{\milli\metre} diameter, \SI{20}{\milli\metre} height, aluminum peg and hole block & clearance $<$\SI{0.03}{\milli\metre} \\
Insertion & thin peg & \SI{3}{\milli\metre} diameter, \SI{30.85}{\milli\metre} height, aluminum peg and hole block & clearance $<$\SI{0.07}{\milli\metre} \\
Screwing, unscrewing & hex 6.12 & M6 socket head cap screw (ISO 4762~\cite{iso4762}), coarse thread with \SI{1}{\milli\metre} pitch~\cite{iso261}, \SI{10}{\milli\metre} head with \SI{5}{\milli\metre} hexagon socket, \SI{12}{\milli\metre} length & \SI{35}{\newton} axial push triggers the screwdriver \\
Screwing, unscrewing & hex 6.20 & M6 socket head cap screw (ISO 4762), coarse thread with \SI{1}{\milli\metre} pitch, \SI{10}{\milli\metre} head with \SI{5}{\milli\metre} hexagon socket, \SI{20}{\milli\metre} length & \SI{35}{\newton} axial push triggers the screwdriver \\
Screwing, unscrewing & wood TX10.12 & wood screw with hexalobular T10 drive (ISO 10664~\cite{iso10664}), \SI{2}{\milli\metre} thread diameter, \SI{12}{\milli\metre} length; six screw positions on one wood block, one per trial & \SI{35}{\newton} axial push triggers the screwdriver \\
Injection & muscle & single-layer silicone tissue phantom & force settings in S6 \\
Injection & vein & three-layer silicone phantom (skin, fat, muscle) with four embedded vessels of two diameters & force settings in S6 \\
Wiping & planar & flat surface & horizontal \\
Wiping & curved & convex surface & convex \\
Wiping & inclined & flat surface & inclined by hand at a random angle \\
Wiping & disturbed & flat surface & a person touched the surface during the trial \\
\midrule
Teaching & one per process & plugging: USB-A socket; insertion: short peg and hole block; screwing and unscrewing: hex 6.20; contact: aluminum surface; injection: vein phantom; wiping: planar surface & each teaching specimen is a benchmark specimen; the other benchmark specimens were not used in teaching \\
\bottomrule
\end{tabular}
\addtocounter{table}{-1}
\end{table}

\begin{table}
\centering
\renewcommand{\thetable}{S6}
\small
\caption{\textbf{The ten failed trials.} Failures under the factory-level criterion, by process and specimen, with the physical cause observed in the recorded interaction.}
\label{tab:failures}
\vspace{3pt}
\begin{tabular}{@{}llcl@{}}
\toprule
\textbf{Process} & \textbf{Specimen} & \textbf{Failed / trials} & \textbf{Physical cause} \\
\midrule
Unscrewing & hex 6.12 & 2 / 10 & end of unscrewing not recognized \\
Unscrewing & hex 6.20 & 2 / 10 & end of unscrewing not recognized \\
Unscrewing & wood TX10.12 & 2 / 10 & end of unscrewing not recognized \\
Plugging & Ethernet & 2 / 10 & end of plugging not recognized \\
Screwing & hex 6.20 & 1 / 10 & screw head not found \\
Insertion & thin peg & 1 / 10 & peg stuck in the hole while advancing \\
\midrule
All & & 10 / 125 & \\
\bottomrule
\end{tabular}
\addtocounter{table}{-1}
\end{table}

\subsection*{S14. Statistical-analysis details}
\label{sec:supp_statistics}
 
For the process-grouping analysis of S10, PERMANOVA \cite{anderson2001permanova,anderson2017permanova} used the distances of Eq.~\ref{eq:supp_pca_distance} with 999 process-label permutations. The pseudo-\(F\) statistic was formed from the within- and between-group sums of squared distances, and significance was reported as
 \begin{align}
P=\frac{1+\left|\left\{u:F^{\mathrm{perm}}_u\geq F^{\mathrm{perm}}_{\mathrm{obs}}\right\}\right|}{1+N_{\mathrm{perm}}},\qquad N_{\mathrm{perm}}=999,
\label{eq:supp_permanova_pvalue}
\end{align}
where $P\in(0,1]$ is the permutation significance, $F^{\mathrm{perm}}_{\mathrm{obs}}\geq0$ is the observed pseudo-$F$ statistic, $F^{\mathrm{perm}}_u$ its value under permutation $u$, and $N_{\mathrm{perm}}\in\mathbb{N}$ the number of permutations. The smallest attainable value is $P=10^{-3}$, reached when no permutation attains the observed statistic. The effect size $R^2$ is the between-group fraction of the total sum of squares.

The nested analysis used the full standardized descriptor of the 120 trials of the five endpoint-directed processes and partitioned the total sum of squares into process, specimen within process, and residual \cite{anderson2001permanova,mcardle2001variance}. Specimen within process was tested against the residual by permuting specimen labels within each process. Process was tested against specimen within process by permuting whole specimens between processes. Each test used 9999 permutations. Wiping was excluded as each of its surface conditions was executed once or twice. Neither analysis establishes specimen invariance.

\subsection*{S15. Temporal-history comparator}
\label{sec:supp_history_comparator}

We tested offline whether the window of $L$ samples adds information beyond the current sample $\bm{s}_t$. Instantaneous and windowed detectors were fitted on the same labelled teaching recordings of establish contact, find socket, and plug and scored on the same held-out executions. Every model was fitted anew. The deployed detectors were not used.

\paragraph{Data and division.} Recordings with incomplete channels, nonfinite values, or too few samples for the longest window and the moving-average warm-up were excluded for all comparators alike. For each basic operation, \SI{20}{\percent} of the executions, rounded up, formed a held-out test set, \SI{20}{\percent} of the remainder a calibration set, and the rest the fitting set. The fitting set also set the normalization. Test labels entered only the final scoring.

\paragraph{Models.} All learned models of one basic operation received the same channels, a subset of 28 to 33 interaction channels chosen per basic operation. This comparator is a separate offline refit on the recordings, so its channel subsets and window lengths differ from those of the deployed detectors of S8, which read all 36 channels over $L=500$ samples. The instantaneous comparators were a class-balanced logistic regression and a multilayer perceptron (MLP) with two hidden layers of 64 and 32 rectified units, both reading the current sample only. The windowed comparator used the architecture of S8, two bidirectional LSTM layers of width 64 with a final-position linear readout, over $L=100$ samples for contact and $L=500$ for the other two basic operations, evaluated every 10 samples with the hidden state reset for every window. The physical cue was one prespecified scalar signal per basic operation with a calibrated threshold: the absolute axial tool force for contact and plugging, and the negative absolute rate of potential energy for the socket search.

\paragraph{Training budget.} The learned models were fitted for ten epochs on at most 1024 fitting windows per basic operation, drawn once and shared across models, with the class weighting, optimizer, and gradient clipping of S8. The MLP was then refined for up to 100 epochs on the same windows, with the epoch chosen by the weighted loss on the calibration executions. No test score entered this choice. The BiLSTM was fitted at the same fixed budget as the other comparators. Its scores in Table~S7 are therefore those of this refit and lie below those of the deployed detectors of S8, which were trained for up to 100 epochs. For find socket, positive windows are rare, so the fitting draw kept all positive windows before sampling negatives. The partitions and held-out labels were unchanged.

\paragraph{Operating points and scoring.} Every model passed through the same causal moving average per basic operation, of 2 evaluations for contact and the socket search and 5 for plugging. A model triggered when the averaged score crossed a threshold chosen to maximize the sample $F_1$ on the calibration executions, taking the more conservative threshold on ties. Instantaneous models began scoring after their own one-sample window, the BiLSTM after its full window. Precision, recall, and $F_1$ count all held-out evaluation points. The timing error of a model is the time of its first trigger minus the annotated completion time. An early trigger gives a negative error, which is kept. An execution without a trigger contributes nothing to the timing statistics and counts as a miss. The false-trigger rate counts one run-breaking first trigger per execution, divided by the pre-event time after warm-up. The best $F_1$ attainable by sweeping the threshold on the test executions was recorded as a diagnostic and never used as an operating point. This replay tests the completion readout under a shared smoothing and threshold rule. It does not reproduce the state gating, the resets between visits, the controller guards, or the robot dynamics of the closed loop. Nine plugging recordings contain more than one completion episode, of which only the first enters the timing and false-trigger metrics.

\paragraph{Result.} The history window helps where completion is a gradual engagement and is not needed where completion is a sharp event (Table~S7). On plugging the BiLSTM triggered within \SI{74}{\milli\second} of the annotated completion against \SI{371}{\milli\second} for the MLP and raised 2.5 false first triggers per minute against 5.7, although the MLP had the higher sample $F_1$ (0.74 against 0.68). On contact, whose completion is a single force spike, the prespecified force cue with a calibrated threshold beat every learned model (sample $F_1$ 0.71, trigger error \SI{2}{\milli\second}). The cue threshold was calibrated on recordings of the same process. Such a threshold on a raw signal is reset for each new specimen, and only the taught detectors were run across specimens (S13). On find socket all four models were weak at this training budget, and the BiLSTM missed four of six events. This basic operation therefore does not discriminate between the models. The window is thus useful for engagement-type completions such as plugging, where the evidence builds up over the last part of the motion. It is not a general requirement for completion detection. A closed-loop run of the plugging process with the instantaneous model in place of the BiLSTM, gating and guards unchanged, would test necessity directly.

\begin{center}
\small
\textbf{Table S7. Temporal-history comparator on held-out teaching executions.}\\[0.4em]
\begin{minipage}{0.96\linewidth}
\footnotesize
Each basic operation lists its number of held-out executions $n$. Every model, the BiLSTM included, is a refit at a fixed budget of ten epochs on at most 1024 windows, not the deployed detector, whose benchmark performance is in Table~S4. $F_1$ is the sample $F_1$ at the calibrated operating threshold; $|\Delta t|$ is the median absolute error of the first confirmed trigger relative to the first annotated completion; Missed counts executions without a trigger; False is the rate of false first triggers per minute of pre-event time. Models scored from their own first available window. Bold marks the best value of each column within a basic operation.
\end{minipage}\\[0.4em]

\begin{tabular}{
>{\raggedright\arraybackslash}p{0.27\linewidth}
>{\raggedright\arraybackslash}p{0.21\linewidth}
>{\raggedleft\arraybackslash}p{0.08\linewidth}
>{\raggedleft\arraybackslash}p{0.12\linewidth}
>{\raggedleft\arraybackslash}p{0.09\linewidth}
>{\raggedleft\arraybackslash}p{0.09\linewidth}
}
\toprule
\textbf{Basic operation} & \textbf{Model} & \textbf{$F_1$} & \textbf{$|\Delta t|$ (ms)} & \textbf{Missed} & \textbf{False (min$^{-1}$)} \\
\midrule
Establish contact ($n=5$) & Physical cue & \textbf{0.71} & \textbf{2} & \textbf{0} & \textbf{11.1} \\
 & Logistic regression & 0.13 & 1353 & 1 & 44.4 \\
 & MLP & 0.16 & 1146 & \textbf{0} & 55.5 \\
 & BiLSTM & 0.21 & 633 & \textbf{0} & 60.5 \\
\midrule
Find socket ($n=6$) & Physical cue & 0.01 & 20522 & \textbf{0} & 3.0 \\
 & Logistic regression & \textbf{0.40} & 326 & 1 & 2.0 \\
 & MLP & 0.15 & \textbf{149} & 2 & 1.5 \\
 & BiLSTM & 0.17 & 204 & 4 & \textbf{1.0} \\
\midrule
Plug ($n=15$) & Physical cue & 0.46 & 80 & 8 & \textbf{0.6} \\
 & Logistic regression & 0.61 & 544 & 2 & 5.1 \\
 & MLP & \textbf{0.74} & 370 & \textbf{1} & 5.7 \\
 & BiLSTM & 0.68 & \textbf{74} & \textbf{1} & 2.5 \\
\bottomrule
\end{tabular}
\end{center}
\end{document}